\documentclass[letterpaper]{article} 
\PassOptionsToPackage{table}{xcolor}
\usepackage[preprint]{aaai2027}
\usepackage[hyphens]{url}  
\usepackage{graphicx} 
\usepackage{natbib}  
\usepackage{caption} 
\usepackage{booktabs}

\newcounter{count_for_proposition}

\usepackage{nccmath}
\usepackage{graphicx}
\usepackage{subcaption}
\usepackage{amsmath}
\usepackage{booktabs}   
\usepackage{multirow}   
\usepackage{graphicx}   
\usepackage[table]{xcolor} 
\usepackage{url}
\usepackage[utf8]{inputenc} 
\usepackage{url}      
\usepackage{booktabs} 
\usepackage{tabularx}
\usepackage{amsfonts}  
\usepackage{nicefrac} 
\usepackage{microtype} 
\usepackage{xcolor}    
\usepackage{graphicx}
\usepackage{array}
\usepackage{svg}
\usepackage{multirow}
\usepackage{enumitem}
\usepackage{ dsfont }
\usepackage{amsthm}
\usepackage{adjustbox}
\usepackage{ amssymb }
\usepackage{bm}
\usepackage{cleveref}
\usepackage{algorithm}
\usepackage{algorithmic}
\newtheorem{proposition}{Proposition}
\newtheorem{assumption}{Assumption}
\newtheorem{lemma}{Lemma}

\title{SAVE-CoT: Stepwise Actionable Verification for Evidence-Grounded Chain-of-Thought}
\author{Xiping Li, Jianghong Ma}
\affiliations{}

\begin{document}

\maketitle

\begin{abstract}
Visually grounded Chain-of-Thought (CoT) grounds the intermediate reasoning steps of Vision-Language Models (VLMs) in visual evidence to advance Visual Question Answering (VQA).
However, current approaches focus on either tight step-evidence binding structure or actionable evidence acquisition, failing to integrate them.
Although leveraging their complementarity is promising, we further identify two critical challenges for such integration: (i) {Evidence Insufficiency}, 
where stepwise binding could instead amplify reasoning hallucination when evidence sufficiency cannot be ensured;
and (ii) {Step Hallucination}, where the risk of hallucination accumulates despite the presence of high-quality evidence.
Accordingly, we propose {SAVE-CoT}, a training-free visually grounded CoT framework that treats each step as a pending ``claim'' that must be verified with sufficient evidence.
SAVE-CoT comprises {(1) Iterative Evidence Evaluation (IEE)} that evaluates and refines the evidence sufficiency, theoretically rejecting noisy evidence;
 {(2) Rigorous Step Verification (RSV)} 
that examines the validity of each pending step, theoretically suppressing the cumulative hallucinations;
and {(3) Stepwise Verified Binding (SVB)} that interleaves each verified step with sufficient evidence to integrate the complementary strengths.
Experiments across five VQA benchmarks, four backbones, and a variety of metrics confirm that SAVE-CoT significantly outperforms the baselines across different aspects.
\end{abstract}


\begin{figure}[t!]
    \centering

    \begin{subfigure}[b]{1.0\linewidth}
        \centering

        \includegraphics[width=\linewidth]{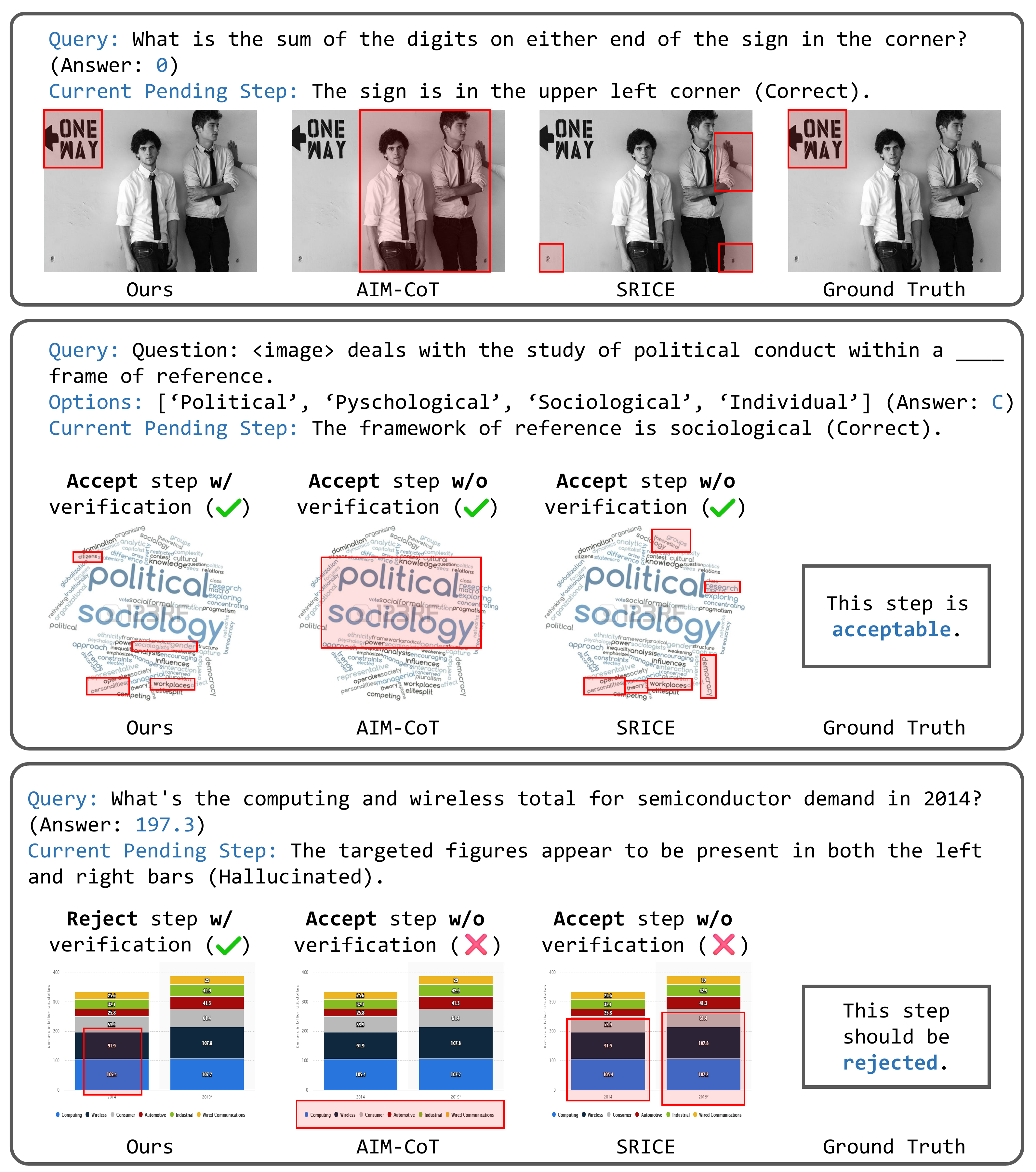}
        
        \caption{
        Compared to the leading I-MCoT and T-UCoT methods, SAVE-CoT effectively ensures evidence sufficiency via evaluation (the first instance) and step validity via verification (the latter two).
        }
        \label{fig:part_a}
    \end{subfigure}

    \begin{subfigure}[b]{1.0\linewidth}
        \centering
        \includegraphics[width=\linewidth]{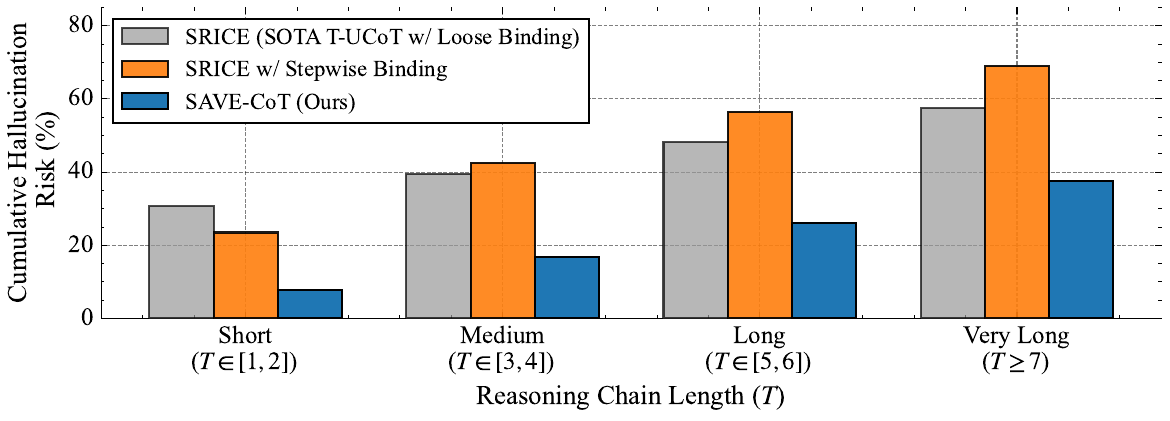}
        
        \caption{
        Without explicit sufficiency evaluation, tight binding conversely amplifies hallucinations caused by noise. Moreover, without step validity verification, this risk intensifies as the chain-of-thoughts lengthens. SAVE-CoT effectively resolves these two challenges.
        }
        \label{fig:part_b}
    \end{subfigure}

    \caption{The visualization of SAVE-CoT's advantages in promoting reliable reasoning from different aspects.}
    
    \label{fig:combined_example}
\end{figure}

\section{Introduction}
\label{sec:intro}

Visual Question Answering (VQA) has emerged as a crucial task in multimodal reasoning~\cite{vqa_new_1,vqa1,vqa2,visualthoughts}. It requires Vision-Language Models (VLMs) to attempt to respond with a correct answer to a given query by effectively utilizing the visual information from a given associated image~\cite{vqa5,vqa6,vqa7,vqa8,vqa9,vqa10}.

Visually Grounded Chain-of-Thought (VGCoT) has enhanced VLMs' ability in VQA by visual grounding~\cite{visualthoughts,icot,aimcot,sketchpad}. By introducing visual evidence acquired from the image (e.g., cropped patches~\cite{aimcot, icot}) into a VLM's reasoning, VGCoT explicitly incorporates supportive visual information into its thinking process.

Existing VGCoT works can be categorized into two paradigms. However, they struggle to bridge the gap between effective evidence binding and high-quality evidence acquisition.
The first VGCoT paradigm, \textbf{Interleaved-Modal Chain-of-Thought (I-MCoT)}~\cite{icot, aimcot}, excels in tightly binding each reasoning step with its specific evidence, thereby promoting the effectiveness of visual grounding~\cite{visualthoughts}. However, it lacks the ability to ensure that such evidence is relevant and fine-grained. Conversely, the second paradigm, \textbf{Tool-Use Chain-of-Thought (T-UCoT)}~\cite{srice, coq}, excels in acquiring evidence of higher quality with external tools, e.g., Optical Character Recognition (OCR). By incorporating fine-grained information, these methods promote the effectiveness of visual grounding. Nevertheless, they often struggle to achieve tight step-evidence binding.

Recognizing this complementarity, existing solutions attempt to close this gap by integrating advanced tools and tight step-evidence binding. However, we identify two critical challenges that remain unresolved:
(1) \textbf{Evidence Insufficiency.} Tool-acquired evidence often remains noisy (Figures~\ref{fig:part_a},~\ref{fig:comparison of selected evidence in MathVista}, and~\ref{fig:comparison of selected evidence in MMMU}). Critically, the tight stepwise binding of such noisy evidence conversely amplifies hallucinations, as the model is forced to condition its thinking on flawed premises (Figure~\ref{fig:part_b}). 
(2) \textbf{Step Hallucination.} The mere integration of tool use and stepwise binding cannot effectively bound a VLM's hallucination risk. Our empirical analysis reveals that even when reasoning steps are tightly bound to reliable ``Oracle'' evidence, VLMs still suffer from intrinsic hallucinations. This risk accumulates rapidly as the CoT length increases, escalating from 32.4\% in short chains to 83.5\% for long chains (Appendix~\ref{app:verify_prop2}).
Comprehensive validations for these integration challenges are detailed in Appendix~\ref{app:challenge validation}.

To close the paradigm gap while resolving the identified integration challenges, we propose SAVE-CoT: \textbf{S}tepwise \textbf{A}ctionable \textbf{V}erification for \textbf{E}vidence-grounded \textbf{C}hain-\textbf{o}f-\textbf{T}hought. Unlike previous VGCoT works that focus on either tight stepwise binding or actionable evidence acquisition, SAVE-CoT integrates them through a rigorous \textit{evaluate-acquire-bind} loop, where each reasoning step is treated as a pending ``claim'' requiring sufficient visual proof. SAVE-CoT operates via a three-stage pipeline:

\noindent \textbf{Iterative Evidence Evaluation (IEE),} which actively evaluates the pending evidence's sufficiency while refining any insufficient evidence using advanced tools within a given budget. This theoretically guarantees evidence sufficiency.

\noindent \textbf{Rigorous Step Verification (RSV),} which enforces a strict acceptance standard where a pending step is admitted if and only if IEE acquires sufficient supporting evidence. This theoretically bounds the risk of hallucination.

\noindent \textbf{Stepwise Verified Binding (SVB),} which interleaves the verified step and its sufficient evidence into the reasoning chain, seamlessly bridging the gap between evidence acquisition and tight binding.

Guaranteeing both evidence sufficiency and step validity, this rigorous \textit{evaluate-acquire-bind} loop strictly ensures the reliability of visual reasoning.

Our contributions are summarized as follows:

\noindent $\bullet$ We present the first systematic analysis of the complementarity between the I-MCoT and T-UCoT paradigms. Furthermore, we identify the two critical integration challenges.\\

\noindent $\bullet$ To bridge the paradigm gap and achieve reliable visual reasoning, we propose SAVE-CoT. Our framework introduces the first \textit{evaluate-acquire-bind} loop, treating each step as a pending claim that demands rigorous verification. \\

\noindent $\bullet$ We establish solid theoretical foundations for visual reasoning reliability. We (1) formulate evidence evaluation as a sequential probability ratio test to ensure evidence sufficiency, and (2) demonstrate that our rigorous step verification strongly suppresses the cumulative hallucinations. \\

\noindent $\bullet$ Experiments across five benchmarks, four backbones, and a variety of critical metrics confirm that SAVE-CoT surpasses the state-of-the-art approaches. Furthermore, we provide theoretical analyses, empirical results, and qualitative visualizations, guided by a clear appendix roadmap in Appendix~\ref{app:roadmap}.

\section{Related Work}
\label{sec:related work}

CoT~\cite{cot1, cot2, cot3, cot4} prompting has been widely adopted for VQA tasks~\cite{cotvqa1,cotvqa2,cotvqa3}. In this section, we introduce the state-of-the-art CoT approaches of different paradigms, with formal definitions deferred to Appendix~\ref{app:preliminaries}.

\noindent \textbf{Text-Only CoT methods.}
Early approaches prompt VLMs to generate intermediate text-only reasoning steps prior to the final answer.
CCoT~\cite{ccdot} structures the visual information into a scene graph for better comprehension. SCAFFOLD~\cite{scaffold} overlays coordinate grids on the image for spatially referencing visual information. However, according to existing research~\cite{visualthoughts,icot}, these approaches struggle to support multi-step vision-language reasoning since the text-only steps lack fine-grained visual information.

\noindent \textbf{I-MCoT methods.}
A pivotal advancement is the I-MCoT paradigm, which retains the input image while binding each step to its specific visual evidence (i.e., Stepwise Binding).
Specifically, ICoT~\cite{icot} injects the patches most attended by the VLM into its context window, providing visual information to support complex reasoning. AIM-CoT~\cite{aimcot} iteratively retrieves the most informative evidence, minimizing the VLM's uncertainty for next-token prediction. However, as shown in Section~\ref{sec:reliability_analysis}, their acquisition strategies often struggle to retrieve the truly salient evidence from the image (i.e., Retrieval Failure).

\noindent \textbf{T-UCoT methods.}
Complementarily, T-UCoT emphasizes Actionable Acquisition, acquiring finer-grained visual evidence with external visual tools (e.g., detector, OCR)~\cite{tucot1,tucot2,tucot3}. 
SKETCHPAD~\cite{sketchpad} iteratively calls sketching/vision tools to convert the input image into intermediate visual sketches/observations.
ReFocus~\cite{refocus} iteratively edits the input image, acquiring intermediate products that are reusable across the reasoning process.
SRICE~\cite{srice} employs external vision models to actively localize and calibrate Regions of Interest (ROI). 
Nevertheless, these approaches adopt a shared-evidence binding, failing to establish an explicit link between each step and its specific evidence.

The complementarity between I-MCoT and T-UCoT highlights the potential of integrating these two paradigms. Nevertheless, the critical challenges of Evidence Insufficiency and Step Hallucinations remain unresolved. In response to this, we introduce SAVE-CoT. Our contribution lies in bridging the gap between these complementary paradigms while addressing the integration challenges through a rigorous evaluate-acquire-bind loop.

\begin{figure*}[!t]
    \includegraphics[width=\linewidth]{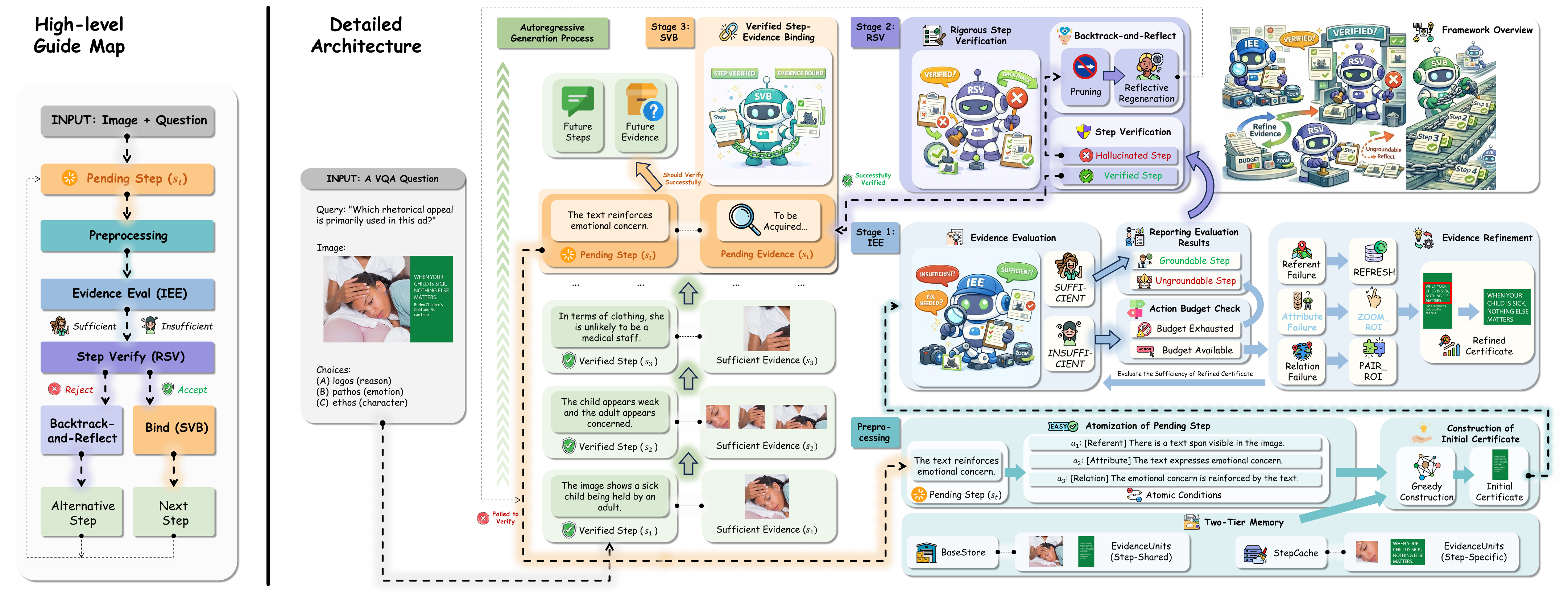}
\caption{
  The framework overview. 
  The left subfigure provides a high-level guide map, while the right one details the framework architecture.
 In the right subfigure, the main logical paths are highlighted by \textbf{bold, glowing arrows} for enhanced visibility. Specifically, for each newly generated yet pending step ($s_t$), the autoregressive generation is paused for a rigorous evaluate-acquire-bind loop as follows: 
  (1) Preprocessing: The step is atomized into atomic conditions and an Initial Certificate is constructed. 
  (2) Stage 1 (IEE): It actively evaluates the Certificate, iteratively triggers tools (e.g., \texttt{ZOOM\_ROI}) to refine Certificate, and reports the evaluation result to RSV. 
  (3) Stage 2 (RSV): It prunes an ungroundable step via Backtrack-and-Reflect for regeneration, while passing a verified step to SVB. 
  (4) Stage 3 (SVB): It binds a verified step with its evidence back into the reasoning chain to proceed with the next step.
  Consequently, each step is reliably verified by sufficient visual evidence.
}
\label{fig: framework figure}    
\end{figure*}

\section{Method}
\label{sec:method}

 We aim to develop a framework that bridges the gap between tight binding structure and actionable tool use while resolving the two integration challenges. To achieve this goal, we introduce \textbf{SAVE-CoT}, a three-stage framework consisting of:
\textbf{(1) IEE}, which enables a VLM to explicitly evaluate and refine the visual evidence's sufficiency.
\textbf{(2) RSV}, which verifies the validity of any pending step, rejecting a risky step for reflective regeneration.
\textbf{(3) SVB}, which tightly binds each verified step and evaluated evidence to extend its chain-of-thoughts reliably.

Unlike existing approaches that passively accept noisy evidence and suffer from surging hallucination risks in long-chain reasoning, SAVE-CoT directly bounds these risks with theoretical guarantees.
Figure~\ref{fig: framework figure} is an overview of SAVE-CoT, and Figure~\ref{fig:intuitive_example} qualitatively visualizes how SAVE-CoT surpasses the prior CoT paradigms.

\subsection{Stepwise Preprocessing}
\label{sec:preprocessing}

To facilitate fine-grained, formalized evidence evaluation and step verification, SAVE-CoT preprocesses the multimodal input into a structured form. This preprocessing is step-specific, i.e., occurs once each step is generated.

\noindent \textbf{1. Preprocessing of input image.}



\noindent \textbf{1) {EvidenceUnit.}} 
Unlike prior works that process images at the pixel or patch level, we introduce the \textit{EvidenceUnit} to encapsulate structured visual semantics. Formally, an EvidenceUnit is defined as a tuple $\{\text{id}, \text{bbox}, \text{src}, \text{vis}\}$, where $\text{id}$ is the unique index, $\text{bbox}$ denotes the spatial coordinates, $\text{src}$ records the acquisition source (e.g., detector, grid), and $\text{vis}$ is the concrete visual content. Consequently, the visual evidence for supporting each reasoning step is modeled as a \textit{Certificate}---a union of selected EvidenceUnits.


\noindent \textbf{2) {Two-Tier Memory.}} Each input image is initially converted into a series of EvidenceUnits. To ensure efficient management, our memory system integrates both global context and local details:

 \textbf{$\bullet$~BaseStore:} A fixed-size pool initialized before all steps. It contains regions from a general-purpose detector and grid sampling, providing a coarse ``map'' of the image. 

 \textbf{$\bullet$~StepCache:} A temporary, low-capacity buffer specific to the current step. It stores fine-grained evidence acquired dynamically by tools (e.g., zoomed-in patches). This cache is cleared after the step concludes to prevent context pollution.

Additionally, to provide the input for subsequent evidence evaluation, an initial {Certificate} is constructed from BaseStore via a greedy atom coverage strategy (formalized in Appendix~\ref{app:initial_certificate}).

\noindent \textbf{2. Preprocessing of pending step.}
SAVE-CoT treats each reasoning step $s_t$ as a pending claim demanding rigorous verification. Instead of verifying $s_t$ in a natural language format directly, we decompose $s_t$ into a set of \textit{atomic conditions} $\{a_1, a_2, \dots\}$. Each atom represents a minimal verifiable condition, categorized into three types:
\\
 \textbf{1) Referent:} An entity expected to exist and be locatable in the image (e.g., ``\textit{the cat}'').\\
 \textbf{2) Attribute:} A perceivable property of a referent, such as color, state, or text (e.g., ``\textit{is black}'').\\
 \textbf{3) Relation:} A spatial or semantic predicate linking referents or the context (e.g., ``\textit{on the chair}'').\\
This structured decomposition enables our framework to pinpoint the precise failure caused by insufficient evidence in the evaluation stage (e.g., distinguishing a missing object from a wrong attribute).







\subsection{Iterative Evidence Evaluation (IEE)}
\label{sec:IEE}

While existing approaches successfully retrieve visual information, they struggle to guarantee evidence sufficiency, often introducing noise that is amplified by tight binding. To address this gap, we design IEE, which explicitly evaluates and refines visual evidence under a theoretical guarantee.

\paragraph{Sequential Probability Ratio Test (SPRT).}
To quantify evidence sufficiency, IEE formulates the evaluation as a statistical hypothesis testing problem, testing the \textbf{Null Hypothesis} ($H_0$: $\mathcal{C}$ is insufficient to support $s_t$) against the \textbf{Alternative} ($H_1$: $\mathcal{C}$ is sufficient) given the pending step $s_t$ and Certificate $\mathcal{C}$.
Since a VLM's internal token probabilities are well-calibrated for VQA~\cite{paper2,gpt4} and reliable signals for action execution or tool triggering~\cite{paper1, paper3}, we eschew discrete text generation (e.g., \text{``Yes/No''}). Instead, IEE computes a continuous confidence score $S_C$ to ascertain which hypothesis holds, comparing it against an admission threshold $A$:
$$
    S_C = \ln \frac{P_{\text{VLM}}(\text{``Yes''} \mid \mathcal{C}, s_t)}{P_{\text{VLM}}(\text{``No''} \mid \mathcal{C}, s_t)}, \quad A = \ln \frac{1}{\alpha},
$$
where $P_{\text{VLM}}$ denotes the probability distribution over the vocabulary. The evaluation yields two outcomes:
(1) \textbf{Insufficient} ($S_C < A$): $H_0$ holds; IEE triggers the refinement process.
(2) \textbf{Sufficient} ($S_C \ge A$): $H_1$ holds; the step $s_t$ is deemed visually groundable and passed to the next stage.

Crucially, this framework tightly aligns with SPRT~\cite{sprt1, sprt2, sprt3}, providing a strict bound on false accept:

\noindent\fbox{
\parbox{0.95\linewidth}{
\refstepcounter{count_for_proposition}
\textbf{Proposition~\ref{prop:guaranteed_sufficiency} (Guaranteed Sufficiency).}
\label{prop:guaranteed_sufficiency}
Adopting the admission threshold $A = \ln \frac{1}{\alpha}$ guarantees that the probability of mistakenly admitting insufficient evidence is strictly bounded:
\begin{equation}
     P(\text{False Accept}) =  P(S_C \geq A \mid H_0) \le \alpha
\end{equation}
regardless of the quality of initial evidence. $\alpha$ represents the probability of false accept.
}
}

The proof is provided in Appendix~\ref{app:proposition1}, with empirical verifications in Appendix~\ref{app:prop1_verification}.

\paragraph{Evidence Refinement Strategy.}
Should $\mathcal{C}$ be deemed insufficient ($H_0$), IEE does not immediately discard the step $s_t$. Instead, it utilizes an action budget $B$ to proactively refine the Certificate $\mathcal{C}$. Specifically, IEE identifies a \textit{Blocking Atom}---the specific cause of insufficiency---and triggers a demand-driven refinement action:

\noindent \textbf{1) Referent Failure} (``Cannot locate object''): Implies the initial candidates in BaseStore might be insufficient. [Action]: \texttt{REFRESH}. The framework re-extracts candidates from the raw image using the blocking atom.

\noindent \textbf{2) Attribute Failure} (``Unclear feature''): Implies correct localization but a lack of resolution. [Action]: \texttt{ROI\_ZOOM}. The framework crops and resizes the parent EvidenceUnit of $\mathcal{C}$ to acquire a Certificate of higher resolution.

\noindent \textbf{3) Relation Failure} (``Connection invisible''): Implies missing spatial context between entities. [Action]: \texttt{PAIR\_ROI}. The framework extracts the intersectional region of the involved entities to explicitly visualize their spatial interaction.

This evaluation-refinement loop iterates until $H_1$ holds or the budget $B$ is exhausted. In the latter case, IEE reports the step as visually ungroundable to the subsequent decision component, RSV.

\subsection{Rigorous Step Verification (RSV)}
\label{sec:RSV}

Simply binding strong evidence to reasoning steps---even in a tight manner---still struggles to prevent a VLM from generating hallucinated steps. Without verification, the cumulative risk of a reasoning chain containing at least one hallucinated step grows linearly: $R_{\text{CoT}} \leq 1 - (1-\epsilon_{\mathrm{gen}})^T\approx T\cdot \epsilon_{\mathrm{gen}}$, where $\epsilon_{\mathrm{gen}}$ is the VLM's intrinsic hallucination rate.
To resolve this, we introduce a risk controller RSV, which explicitly validates each pending step before introducing it into the reasoning chain. This bifurcates the process into two distinct paths:

\noindent \textbf{1) Verification Success $\rightarrow$ Binding (SVB).} 
If sufficient evidence is acquired ($S_C \ge A$), the step $s_t$ is visually verified. Consequently, RSV passes $s_t$ to the final binding module, SVB, to be interleaved with its supportive Certificate, strictly grounding the reasoning in reliable visual facts. Empirically, this strict gating ensures that only $6.5\%$ and $6.2\%$ of accepted steps on MathVista and MMMU are indeed hallucinated, respectively (Section~\ref{sec:perform_comparison}).

\noindent \textbf{2) Verification Failure $\rightarrow$ Backtrack-and-Reflect.} 
If IEE fails to acquire sufficient evidence despite budget exhaustion, RSV adopts a conservative fail-safe strategy, treating the ungroundable step as a potential hallucination. We acknowledge that an inability to acquire evidence does not strictly equate to factual fabrication, since it may occasionally stem from tool limitations or severe visual ambiguity. However, admitting an unverified claim poses a critical risk of error propagation in long-chain reasoning. Consequently, RSV strictly rejects the step and triggers a \textbf{Backtrack-and-Reflect} mechanism. This prunes the unverified step and synthesizes a \textit{Reflective Instruction}, encapsulating the failed step, its atoms, and the specific reasons for rejection reported by IEE. This transforms the failure into structured experience, guiding the VLM to regenerate a valid alternative step.  
Empirically, this rigorous mechanism precisely identifies and rejects hallucinations, demonstrated by the fact that only $6.9\%$ of rejected steps are deemed acceptable by an Oracle VLM proxy (Section~\ref{sec:reliability_analysis}). At the answer level, DGMA similarly reserves repair for selected cases, using disagreement across readings of conversational memory as a trigger~\cite{shang2026dgma}.

\noindent \textbf{Theoretical Guarantee.} 
Let $\delta$ be the RSV verifier's leakage rate and $K$ be the reflection budget. RSV strictly bounds the cumulative risk:

\noindent\fbox{
\parbox{0.95\linewidth}{
\refstepcounter{count_for_proposition}
\textbf{Proposition~\ref{prop:bounded_error_propagation} (Bounded Error Propagation).}
\label{prop:bounded_error_propagation}
 For a reasoning chain of length $T$, the cumulative risk of hallucination is bounded by:
\begin{equation}
R_{\mathrm{SAVE}}
~\le~
\underbrace{T \cdot \delta}_{\text{Verifier Leakage}} + \underbrace{T \cdot (1-\delta) \cdot \epsilon_{\mathrm{gen}}^{K+1}}_{\text{Suppressed Generation Error}}
\end{equation}\label{eq:prop2}
}}
The proof is provided in Appendix~\ref{app:proposition2}. Unlike linear error accumulation in prior works, RSV applies {exponential suppression} ($\epsilon_{\mathrm{gen}}^{K+1}$) to the generator's error as $\epsilon_\mathrm{gen}<1$. Consequently, the reasoning reliability depends primarily on the strictness of RSV's verification ($\delta$) rather than the VLM's inherent hallucination tendency.

\subsection{Stepwise Verified Binding (SVB)}
\label{sec:SVB}

With the two paradigm integration challenges resolved by IEE and RSV, we introduce SVB to seamlessly synergize the stepwise binding and actionable tool use. Specifically, SVB tightly interleaves a verified step and its supportive and sufficient evidence, and adopts them into the reasoning chain.

This process synergizes the strengths effectively: (1) By incorporating the sufficient Certificate evaluated and refined by IEE, SVB inherits the benefits of IEE's actionable acquisition to counter {Retrieval Failure}. (2) Furthermore, SVB guarantees that every step is closely interleaved with its specific evidence, directly addressing {Loose Step-Evidence Binding}.

\begin{table*}[t!]
    \centering

    \setlength{\tabcolsep}{2.5pt}
    \renewcommand{\arraystretch}{0.65}
    \newcommand{\resSub}[3]{\ensuremath{#1_{\text{\textcolor{black}{ #2/#3}}}}}
    
    \newcommand{\methodgroup}[1]{%
      \addlinespace[1pt]
      \multicolumn{8}{l}{\cellcolor{black!6}\textit{#1}}\\ 
      \addlinespace[2pt]
    }

    \begin{minipage}[t]{0.49\textwidth}
        \centering
        \begin{adjustbox}{max width=\linewidth}
        \begin{tabular}{@{}l@{\hspace{1pt}}cc!{\color{gray!20}\vrule} cc !{\color{gray!20}\vrule} c !{\color{gray!20}\vrule} c !{\color{gray!20}\vrule} c}
        
            \toprule
            \multirow{2}{*}{Method} & \multicolumn{2}{c}{M3CoT} & \multicolumn{2}{c}{ScienceQA} & \multicolumn{1}{c}{MathVista}  & \multicolumn{1}{c}{MMMU} & \multicolumn{1}{c}{MMBench} \\
            \cmidrule(lr){2-3} \cmidrule(lr){4-5} \cmidrule(lr){6-6} \cmidrule(lr){7-7} \cmidrule(lr){8-8}
            & 0-shot & 1-shot & 0-shot & 1-shot & 0-shot & 0-shot & 0-shot \\
            \midrule

            \multicolumn{8}{c}{\textbf{Qwen3-VL-8B}} \\
            \midrule

            \methodgroup{(1) Text-Only CoT methods}
             No-CoT   & 57.2 & 59.5 & 74.8 & 79.0 & \resSub{81.4}{-}{-} & \resSub{69.6}{-}{-} & \resSub{85.3}{-}{-} \\
             MMCoT    & 55.4 & 57.2 & 71.5 & 76.2 & \resSub{80.8}{-}{-} & \resSub{68.8}{-}{-} & \resSub{84.5}{-}{-} \\
             DDCoT    & 56.9 & 59.8 & 74.2 & 79.4 & \resSub{81.0}{-}{-} & \resSub{69.4}{-}{-} & \resSub{85.1}{-}{-} \\
             CCoT     & 57.5 & 59.1 & 74.5 & 78.8 & \resSub{81.3}{-}{-} & \resSub{70.0}{-}{-} & \resSub{85.5}{-}{-} \\
             SCAFFOLD & 56.1 & 59.3 & 73.1 & 78.2 & \resSub{80.9}{-}{-} & \resSub{69.2}{-}{-} & \resSub{85.0}{-}{-} \\

            \methodgroup{(2) I-MCoT methods}
             ICoT     & 59.0 & 61.8 & 76.6 & 80.8 & \resSub{82.2}{30.2}{33.4} & \resSub{70.1}{25.8}{30.1} & \resSub{85.8}{20.4}{26.5} \\
             AIM-CoT  & \underline{60.5} & \underline{64.0} & \underline{78.0} & \underline{83.0} & \resSub{\underline{82.9}}{27.1}{31.0} & \resSub{71.1}{22.5}{28.4} & \resSub{86.3}{18.1}{24.2} \\

            \methodgroup{(3) T-UCoT methods}
             SKETCHPAD & 59.6 & 63.4 & 77.2 & 82.5 & \resSub{82.4}{19.8}{40.5} & \resSub{70.9}{15.2}{38.6} & \resSub{86.5}{12.5}{31.4} \\
             CoQ       & 58.1 & 61.9 & 75.4 & 80.3 & \resSub{81.7}{20.5}{41.2} & \resSub{70.5}{16.1}{39.5} & \resSub{85.7}{13.2}{32.1} \\
             ReFocus   & 58.8 & 62.8 & 76.1 & 81.2 & \resSub{82.1}{19.2}{40.1} & \resSub{70.7}{15.5}{38.2} & \resSub{86.1}{11.8}{30.9} \\
             SRICE     & 59.1 & 63.5 & 77.0 & 82.0 & \resSub{82.7}{18.4}{39.8} & \resSub{\underline{71.6}}{14.8}{37.2} & \resSub{\underline{86.8}}{10.5}{29.8} \\

            \midrule
            \methodgroup{\textbf{(4) Hybrid Method}}
            
             \textbf{SAVE-CoT}$^{\dagger}$ & 
            \textbf{65.8} & \textbf{70.1} & 
            \textbf{81.5} & \textbf{87.5} & 
            \resSub{\textbf{88.3}}{6.5}{16.9} & 
            \resSub{\textbf{78.2}}{6.2}{15.8} & 
            \resSub{\textbf{92.1}}{4.8}{14.5} \\
            
             {\textit{Improv. (\%)}} & 
            {\textit{+8.7\%}} & {\textit{+9.5\%}} & 
            {\textit{+4.5\%}} & {\textit{+5.4\%}} & 
            {\textit{+6.5\%}} & 
            {\textit{+9.2\%}} & 
            {\textit{+6.1\%}} \\

        \midrule
            \multicolumn{8}{c}{\textbf{Qwen2.5-VL-32B}} \\
            \midrule

            \methodgroup{(1) Text-Only CoT methods}
             No-CoT   & 55.2 & 56.8 & 73.5 & 77.2 & \resSub{74.7}{-}{-} & \resSub{70.0}{-}{-} & \resSub{74.8}{-}{-} \\
             MMCoT    & 53.4 & 54.7 & 69.8 & 74.5 & \resSub{74.1}{-}{-} & \resSub{69.2}{-}{-} & \resSub{74.1}{-}{-} \\
             DDCoT    & 54.8 & 57.5 & 72.9 & 77.8 & \resSub{74.3}{-}{-} & \resSub{69.8}{-}{-} & \resSub{74.9}{-}{-} \\
             CCoT     & 55.3 & 56.9 & 73.4 & 77.1 & \resSub{75.2}{-}{-} & \resSub{70.4}{-}{-} & \resSub{75.2}{-}{-} \\
             SCAFFOLD & 54.2 & 56.7 & 71.6 & 76.3 & \resSub{74.9}{-}{-} & \resSub{70.2}{-}{-} & \resSub{74.3}{-}{-} \\

            \methodgroup{(2) I-MCoT methods}
             ICoT     & 56.9 & 59.1 & 75.1 & 79.2 & \resSub{75.5}{29.5}{32.8} & \resSub{70.5}{24.8}{29.5} & \resSub{77.8}{19.2}{25.2} \\
             AIM-CoT  & \underline{58.7} & \underline{61.2} & \underline{76.8} & \underline{81.3} & \resSub{\underline{76.2}}{26.8}{30.5} & \resSub{70.9}{21.8}{27.2} & \resSub{78.7}{17.5}{23.8} \\

            \methodgroup{(3) T-UCoT methods}
             SKETCHPAD & 57.8 & 61.1 & 75.8 & 80.6 & \resSub{75.8}{18.5}{39.5} & \resSub{71.5}{14.5}{38.2} & \resSub{79.8}{11.5}{30.2} \\
             CoQ       & 55.8 & 59.5 & 73.8 & 78.5 & \resSub{74.8}{19.2}{40.2} & \resSub{70.9}{15.2}{38.8} & \resSub{79.5}{12.2}{31.5} \\
             ReFocus   & 56.6 & 60.4 & 74.7 & 79.5 & \resSub{75.4}{18.1}{39.2} & \resSub{71.3}{14.8}{37.5} & \resSub{80.2}{11.2}{29.8} \\
             SRICE     & 57.0 & 60.9 & 75.3 & 80.2 & \resSub{76.0}{17.2}{38.5} & \resSub{\underline{72.0}}{13.5}{36.2} & \resSub{\underline{80.8}}{9.8}{28.5} \\

            \midrule
            \methodgroup{\textbf{(4) Hybrid Method}}
            
             \textbf{SAVE-CoT}$^{\dagger}$ & 
            \textbf{63.5} & \textbf{67.2} & 
            \textbf{80.3} & \textbf{86.4} & 
            \resSub{\textbf{82.6}}{6.2}{15.5} & 
            \resSub{\textbf{78.8}}{5.5}{14.2} & 
            \resSub{\textbf{85.9}}{4.2}{13.8} \\
            
             {\textit{Improv. (\%)}} & 
            {\textit{+8.2\%}} & {\textit{+9.8\%}} & 
            {\textit{+4.6\%}} & {\textit{+6.3\%}} & 
            {\textit{+8.4\%}} & 
            {\textit{+9.4\%}} & 
            {\textit{+6.3\%}} \\

            \bottomrule
        \end{tabular}
        \end{adjustbox}
    \end{minipage}
    \hfill
    \begin{minipage}[t]{0.49\textwidth}
        \centering
        \begin{adjustbox}{max width=\linewidth}
        \begin{tabular}{@{}l@{\hspace{1pt}}cc!{\color{gray!20}\vrule} cc !{\color{gray!20}\vrule} c !{\color{gray!20}\vrule} c !{\color{gray!20}\vrule} c}
            \toprule
            \multirow{2}{*}{Method} & \multicolumn{2}{c}{M3CoT} & \multicolumn{2}{c}{ScienceQA} & \multicolumn{1}{c}{MathVista} & \multicolumn{1}{c}{MMMU} & \multicolumn{1}{c}{MMBench} \\
            \cmidrule(lr){2-3} \cmidrule(lr){4-5} \cmidrule(lr){6-6} \cmidrule(lr){7-7} \cmidrule(lr){8-8}
            & 0-shot & 1-shot & 0-shot & 1-shot & 0-shot & 0-shot & 0-shot \\
        \midrule

        \multicolumn{8}{c}{\textbf{InternVL3.5-8B}} \\
      \midrule

        \methodgroup{(1) Text-Only CoT methods}
         No-CoT   & 56.5 & 58.1 & 74.2 & 78.0 & \resSub{78.4}{-}{-} & \resSub{73.4}{-}{-} & \resSub{82.5}{-}{-} \\
         MMCoT    & 54.8 & 56.5 & 71.3 & 75.8 & \resSub{77.8}{-}{-} & \resSub{72.6}{-}{-} & \resSub{81.6}{-}{-} \\
         DDCoT    & 56.0 & 58.9 & 73.8 & 78.5 & \resSub{78.0}{-}{-} & \resSub{73.2}{-}{-} & \resSub{82.1}{-}{-} \\
         CCoT     & 56.9 & 58.4 & 74.0 & 77.9 & \resSub{78.9}{-}{-} & \resSub{73.8}{-}{-} & \resSub{82.6}{-}{-} \\
         SCAFFOLD & 55.4 & 58.0 & 72.5 & 77.1 & \resSub{78.6}{-}{-} & \resSub{73.6}{-}{-} & \resSub{82.4}{-}{-} \\

        \methodgroup{(2) I-MCoT methods}
         ICoT     & 58.2 & 60.5 & 76.0 & 80.1 & \resSub{79.2}{28.9}{32.2} & \resSub{73.9}{23.8}{29.2} & \resSub{82.8}{19.5}{25.8} \\
         AIM-CoT  & \underline{59.3} & \underline{61.9} & \underline{77.5} & \underline{82.0} & \resSub{\underline{80.0}}{26.5}{30.2} & \resSub{74.5}{21.2}{26.8} & \resSub{83.3}{17.5}{23.5} \\

        \methodgroup{(3) T-UCoT methods}
         SKETCHPAD & 58.6 & 61.5 & 76.8 & 81.4 & \resSub{79.6}{19.2}{40.1} & \resSub{74.8}{14.5}{38.5} & \resSub{83.5}{11.8}{30.5} \\
         CoQ       & 57.0 & 59.9 & 74.9 & 79.3 & \resSub{78.7}{20.2}{40.8} & \resSub{74.3}{15.2}{39.2} & \resSub{82.7}{12.5}{31.8} \\
         ReFocus   & 57.8 & 60.8 & 75.8 & 80.4 & \resSub{79.1}{18.8}{39.5} & \resSub{74.9}{14.9}{37.8} & \resSub{83.1}{11.5}{29.2} \\
         SRICE     & 58.1 & 61.2 & 76.3 & 81.0 & \resSub{79.8}{17.6}{38.2} & \resSub{\underline{75.4}}{13.9}{36.1} & \resSub{\underline{83.8}}{9.8}{28.5} \\

        \midrule
        \methodgroup{\textbf{(4) Hybrid Method}}

         \textbf{SAVE-CoT}$^{\dagger}$ & 
        \textbf{64.5} & \textbf{67.5} & 
        \textbf{80.9} & \textbf{86.9} & 
        \resSub{\textbf{88.1}}{6.5}{16.2} & 
        \resSub{\textbf{82.6}}{5.9}{15.5} & 
        \resSub{\textbf{90.9}}{4.5}{14.2} \\
        
         {\textit{Improv. (\%)}} & 
        {\textit{+8.8\%}} & {\textit{+9.1\%}} & 
        {\textit{+4.4\%}} & {\textit{+6.0\%}} & 
        {\textit{+10.1\%}} & 
        {\textit{+9.5\%}} & 
        {\textit{+8.5\%}} \\

            \midrule
            \multicolumn{8}{c}{\textbf{Janus-Pro-7B}} \\
            \midrule

            \methodgroup{(1) Text-Only CoT methods}
             No-CoT   & 36.5 & 37.8 & 53.9 & 61.2 & \resSub{55.3}{-}{-} & \resSub{41.0}{-}{-} & \resSub{70.6}{-}{-} \\
             MMCoT    & 35.2 & 36.6 & 50.8 & 58.0 & \resSub{54.7}{-}{-} & \resSub{40.2}{-}{-} & \resSub{69.4}{-}{-} \\
             DDCoT    & 36.8 & 38.6 & 53.2 & 61.6 & \resSub{55.0}{-}{-} & \resSub{40.8}{-}{-} & \resSub{70.5}{-}{-} \\
             CCoT     & 36.4 & 38.2 & 54.1 & 61.5 & \resSub{55.8}{-}{-} & \resSub{41.4}{-}{-} & \resSub{70.8}{-}{-} \\
             SCAFFOLD & 36.1 & 38.0 & 52.4 & 60.5 & \resSub{55.5}{-}{-} & \resSub{41.2}{-}{-} & \resSub{69.9}{-}{-} \\

            \methodgroup{(2) I-MCoT methods}
             ICoT     & 37.6 & 39.4 & 55.1 & 62.5 & \resSub{56.1}{33.5}{37.8} & \resSub{41.5}{28.5}{34.2} & \resSub{73.4}{23.8}{31.2} \\
             AIM-CoT  & \underline{39.7} & \underline{41.5} & \underline{56.9} & \underline{64.9} & \resSub{\underline{57.0}}{31.5}{35.2} & \resSub{42.1}{26.8}{32.5} & \resSub{74.6}{21.2}{28.8} \\

            \methodgroup{(3) T-UCoT methods}
             SKETCHPAD & 38.9 & 40.8 & 55.6 & 63.1 & \resSub{56.5}{23.5}{46.8} & \resSub{\underline{43.0}}{18.5}{43.2} & \resSub{75.7}{14.5}{35.2} \\
             CoQ       & 37.1 & 38.8 & 53.5 & 60.1 & \resSub{55.6}{24.2}{47.5} & \resSub{42.4}{19.2}{44.1} & \resSub{75.4}{15.2}{36.5} \\
             ReFocus   & 37.9 & 39.6 & 54.4 & 61.2 & \resSub{56.0}{22.8}{45.5} & \resSub{42.9}{17.9}{42.5} & \resSub{76.2}{14.2}{34.8} \\
             SRICE     & 38.3 & 40.0 & 55.0 & 61.9 & \resSub{56.8}{21.2}{43.8} & \resSub{42.6}{17.5}{40.2} & \resSub{\underline{76.9}}{12.8}{33.5} \\

            \midrule
            \methodgroup{\textbf{(4) Hybrid Method}}
            
             \textbf{SAVE-CoT}$^{\dagger}$ & 
            \textbf{42.7} & \textbf{44.5} & 
            \textbf{58.7} & \textbf{68.2} & 
            \resSub{\textbf{61.2}}{6.8}{17.9} & 
            \resSub{\textbf{46.9}}{6.5}{17.1} & 
            \resSub{\textbf{81.3}}{5.2}{18.5} \\
            
             {\textit{Improv. (\%)}} & 
            {\textit{+7.6\%}} & {\textit{+7.2\%}} & 
            {\textit{+3.2\%}} & {\textit{+5.1\%}} & 
            {\textit{+7.3\%}} & 
            {\textit{+9.1\%}} & 
            {\textit{+5.7\%}} \\

            \bottomrule
        \end{tabular}
        \end{adjustbox}
    \end{minipage}

    \scriptsize
    \raggedright
    \textit{$^{\dagger}$ denotes global statistical significance: SAVE-CoT outperforms the strongest non-SAVE baseline under a one-sided paired Wilcoxon signed-rank test across all 28 paired backbone--benchmark--shot Accuracy settings ($W=406$, $p=3.73\times10^{-9}$). For FFA/CHR, the same test over the 12 reported settings also shows significant reductions ($p=2.44\times10^{-4}$ for both).}

    \scriptsize
    \caption{Main results on {four} VLM backbones and five VQA benchmarks, where Accuracy (Acc.) is reported. Results report the mean over three independent runs with random seeds 42, 123, and 2024. The best and second-best performances for each setting are highlighted with bold and underline, respectively. {\textit{Improv. (\%)}} indicates the relative gains of the best performance over the second-best performance. Results are presented in the format of $\text{Acc.}_{\text{\textcolor{black}{FFA/CHR}}}$, where the subscripts report FFA $\downarrow$ and CHR $\downarrow$, respectively. Note that Text-Only methods are excluded from FFA/CHR metrics (marked as {-/-}) as they lack the explicit visual grounding mechanism.}
    \label{tab: main results}

\end{table*}

\section{Experiments}
\label{sec:experiment}

\subsection{Experimental Setup}

\noindent \textbf{Benchmarks.}
We adopt five representative VQA benchmarks for evaluation. To test multi-step reasoning capabilities, we introduce M3CoT~\cite{m3cot}, ScienceQA~\cite{sqa}, and MathVista~\cite{mv:mathvista}. To examine the performance on open-domain VQA tasks where general capabilities like visual perception are emphasized, we introduce MMMU~\cite{mmmu} and MMBench~\cite{mmbench}.

\noindent \textbf{Metrics.}
Following the benchmarks' official protocols, we measure a model's overall performance by \textit{Accuracy (Acc.)}, which is defined as the proportion of total questions that the model answers correctly.
Additionally, we report two critical metrics: \textit{Frequency of False Accept (FFA)} and \textit{Cumulative Hallucination Risk (CHR)}. FFA measures the frequency with which the model adopts insufficient evidence, while CHR represents the proportion of reasoning chains containing at least one hallucinated step. We detail these benchmarks and metrics in Appendices~\ref{app:benchmarks} and~\ref{app:metrics}, respectively.


\noindent \textbf{Baselines.}
Baselines across diverse paradigms are introduced:
\textbf{(1) Text-Only CoT:}  No-CoT (Response w/o CoT), MMCoT~\cite{mmcot}, DDCoT~\cite{ddcot}, CCoT~\cite{ccdot}, and SCAFFOLD~\cite{scaffold};
 \textbf{(2) I-MCoT:} ICoT~\cite{icot} and AIM-CoT~\cite{aimcot};
\textbf{(3) T-UCoT:} SKETCHPAD~\cite{sketchpad}, CoQ~\cite{coq}, 
    ReFocus~\cite{refocus},
    and SRICE~\cite{srice}.

\subsection{Implementation Details}

\noindent \textbf{Backbones.}
We implement SAVE-CoT on four state-of-the-art VLM backbones that cover different scales and fusion strategies.
For the late-fusion paradigm, we adopt Qwen3-VL-8B~\cite{qwen3}, InternVL3.5-8B~\cite{internvl}, and Qwen2.5-VL-32B~\cite{qwen2.5} and adopt Janus-Pro-7B~\cite{janus} for the early-fusion paradigm.

\noindent \textbf{Reproducibility.} We provide more implementation details in Appendix~\ref{app: more implementation details}, including the hyperparameter settings, the algorithm for constructing the initial Certificate, and the prompt templates.

\subsection{Main Results}
\label{sec:perform_comparison}

Table~\ref{tab: main results} reports the main results. Due to page limits, we defer the FFA and CHR results on M3CoT and ScienceQA to Table~\ref{tab: supple FFA and CHR}.
Overall, SAVE-CoT significantly improves reasoning capabilities across all backbones and benchmarks, conclusively demonstrating the advantages of our approach. From the conclusive (Acc.) and intermediate (FFA/CHR) results, we identify the following insights:

\noindent \textbf{1) Mitigating Evidence Insufficiency.}
The analysis of FFA reveals the root causes of failure in prior paradigms.
First, I-MCoT methods (e.g., ICoT) suffer from notably high FFA scores (e.g., $30.2\%$ on MathVista with Qwen3-VL), confirming that their passive retrieval strategies tend to blindly accept noisy or irrelevant evidence.
Crucially, even equipped with advanced tools, T-UCoT methods (e.g., SKETCHPAD, SRICE) still maintain considerable FFA levels (e.g., $\sim 20\%$), struggling to guarantee sufficiency.
In contrast, by achieving a significantly lower FFA (e.g., $6.5\%$), SAVE-CoT demonstrates that the IEE module is an essential missing link to resolve {Evidence Insufficiency} with a solid theoretical guarantee. Figures~\ref{fig:combined_example},~\ref{fig:comparison of selected evidence in MathVista}, and~\ref{fig:comparison of selected evidence in MMMU} provide visual comparisons of the accepted evidence.

\noindent \textbf{2) Suppressing Step Hallucination.}
A high CHR is prevalent across all baselines, revealing that even with strong evidence, VLMs are prone to drifting into hallucinations during multi-step reasoning (e.g., SRICE reaches $39.8\%$ CHR on MathVista with Qwen3-VL even equipped with advanced tools). Comparatively, SAVE-CoT significantly cuts this risk (CHR drops to $16.9\%$). Unlike prior methods that treat generation as a one-way path, SAVE-CoT employs RSV to intercept a hallucinated step before accepting it, effectively resolving Step Hallucination in long reasoning chains.

\noindent \textbf{3) Synergizing Tight Binding and Actionable Acquisition.}
SAVE-CoT successfully unifies the strengths of prior paradigms. On perception-intensive benchmarks (e.g., MMMU, MMBench) where T-UCoT typically excels, SAVE-CoT achieves dominant gains (e.g., $+9.5\%$, $+8.5\%$ respectively with InternVL3.5), thereby proving its ability to acquire fine-grained details. Simultaneously, on reasoning-intensive tasks (e.g., M3CoT, MathVista) where I-MCoT is competitive, SAVE-CoT further pushes the boundary (e.g., $+8.8\%$, $+10.1\%$ respectively with InternVL3.5). This confirms that SVB effectively bridges the gap between actionable evidence acquisition and tight logic grounding.

\noindent \textbf{4) Advanced In-context Learning Capabilities.}
Notably, SAVE-CoT yields more substantial improvements in the 1-shot setting than in the 0-shot (e.g., on M3CoT with Qwen2.5-VL, the gain increases from $+8.2\%$ to $+9.8\%$). This aligns with our theoretical error bound in Proposition~\ref{prop:bounded_error_propagation}. While in-context demonstrations decrease the generator's intrinsic hallucination rate ($\epsilon_{\text{gen}} \downarrow$), baselines still suffer from linear error accumulation ($T \cdot \epsilon_{\text{gen}}$). In contrast, SAVE-CoT applies exponential suppression ($\epsilon_{\text{gen}}^{K+1}$) via verification, allowing it to non-linearly exploit the improved generation quality to support complex reasoning.

\begin{table}[t!]
    \centering
    \small
    \setlength{\tabcolsep}{0.2mm}
    \newcommand{\ablationCell}[4]{%
        \ensuremath{#1_{\text{ #2/#3}}}%
    }
    \begin{tabular}{l|ll|ll}
    \toprule
    \multirow{2}{*}{{Variant}} & \multicolumn{2}{c|}{{Janus-Pro-7B}} & \multicolumn{2}{c}{{Qwen2.5-VL-32B}} \\
     & {MMB} & {SQA} & {MMB} & {SQA} \\
    \midrule

    \textbf{SAVE-CoT (Full)} & 
    \textbf{\ensuremath{\textbf{81.3}_{\text{ 5.2/18.5}}}} & 
    \textbf{\ensuremath{\textbf{58.7}_{\text{ 7.0/18.7}}}} & 
    \textbf{\ensuremath{\textbf{85.9}_{\text{ 4.2/13.8}}}} & 
    \textbf{\ensuremath{\textbf{80.3}_{\text{ 5.8/15.5}}}} \\
    
    \midrule

    \textit{w/o IEE} & 
    \ablationCell{77.4}{15.5}{26.2}{-4.8\%} & 
    \ablationCell{56.3}{22.4}{28.1}{-4.1\%} & 
    \ablationCell{83.2}{12.8}{21.5}{-3.1\%} & 
    \ablationCell{78.0}{18.5}{24.8}{-2.9\%} \\
    
    \midrule
    
    \textit{w/o RSV} & 
    \ablationCell{78.1}{8.5}{30.5}{-3.9\%} & 
    \ablationCell{54.9}{11.2}{32.4}{-6.5\%} & 
    \ablationCell{83.9}{6.5}{23.2}{-2.3\%} & 
    \ablationCell{76.7}{9.2}{28.5}{-4.5\%} \\
    
    \textit{w/o RSV's Reflection} & 
    \ablationCell{79.9}{5.5}{21.2}{-1.7\%} & 
    \ablationCell{57.6}{7.3}{21.5}{-1.9\%} & 
    \ablationCell{85.0}{4.5}{15.4}{-1.0\%} & 
    \ablationCell{79.3}{6.0}{17.2}{-1.2\%} \\
    
    \midrule
    
    \textit{w/o SVB} & 
    \ablationCell{78.9}{5.4}{22.8}{-3.0\%} & 
    \ablationCell{56.6}{7.5}{23.2}{-3.6\%} & 
    \ablationCell{84.0}{4.4}{16.1}{-2.2\%} & 
    \ablationCell{77.9}{6.2}{19.4}{-3.0\%} \\
    
    \bottomrule
    \end{tabular}

    \small
    \caption{Ablation study of SAVE-CoT (0-shot). 
\textit{w/o IEE}: removes evidence evaluate-and-refine loop and forces RSV to judge a step's validity directly based on initial Certificate; 
\textit{w/o RSV}: accepts any steps without verification; 
\textit{w/o RSV's Reflection}: removes feedback-driven regeneration; 
\textit{w/o SVB}: treats sufficient evidence as supplementary input context (loose step-shared binding).  
Results are reported as $\text{Acc.}_{\text{FFA/CHR}}$.}

    \label{tab:ablation}
\end{table}

\subsection{Ablation Study}
\label{sec:ablation}

To verify SAVE-CoT's components, we conduct ablation studies on MMBench (MMB) and ScienceQA (SQA) under 0-shot, using Janus-Pro-7B and Qwen2.5-VL-32B. The definitions of variants and the experimental results are detailed in Table~\ref{tab:ablation}, from which we reveal three critical insights:

\noindent \textbf{1) Dual-Stage Defense against Insufficiency and Hallucination.}
Comparing \textit{w/o IEE} and \textit{w/o RSV} reveals that evidence quality and reasoning validity require distinct safeguards. 
\textit{w/o IEE} causes a sharp spike in {FFA} (e.g., $7.0\% \to 22.4\%$ on SQA), confirming that without active refinement, the initial retrieval is often too coarse to act as a valid basis for visual grounding.
In contrast, \textit{w/o RSV} results in the highest {CHR} across all variants (e.g., $18.7\% \to 32.4\%$), even though its FFA is relatively low. This explicitly proves that {high-quality evidence alone struggles to suppress the VLM generator's intrinsic hallucinations}. 
SAVE-CoT effectively couples IEE (to lower FFA) and RSV (to lower CHR), establishing a necessary dual-defense mechanism.

\noindent \textbf{2) The ``Retrieval-Utilization Gap'' Necessitates SVB.}
A crucial observation lies in the \textit{w/o SVB} variant. 
While its FFA remains comparable to the full model (e.g., $7.5\%$ vs. $7.0\%$ on SQA), its CHR rises significantly ($18.7\% \to 23.2\%$).
This discrepancy highlights a critical \textit{retrieval-utilization gap}: simply appending sufficient cues as context (\textit{loose binding}) fails to prevent attention drift during complex reasoning.
SVB bridges this gap by enforcing tight evidence interleaving, ensuring that retrieved visual facts are actually utilized to ground the reasoning steps.

\noindent \textbf{3) Reflection Improves Step Regeneration.}
Removing the reflective instruction (\textit{w/o RSV's Reflection}) leads to a consistent performance drop (e.g., $-1.9\%$ Acc. on SQA). This validates that the specific failure reasons reported by IEE and utilized by RSV effectively guide the model to self-correct rather than blindly regenerating, enhancing the robustness of the generation trajectory. Our feedback guides the next inference attempt, whereas RESCUE uses execution tests to verify whether a failed coding rollout achieved a transferable behavior before reusing it for training~\cite{shang2026rescue}.

\subsection{Analysis of Internal Decisions}
\label{sec:reliability_analysis}

In this section, we further examine the internal decisions of SAVE-CoT, confirming that (1) the evidence acquired by IEE highly aligns with human intuition and (2) RSV accurately intercepts hallucinated steps. Specifically, we (1) employ {Gemini 3.0 Pro Preview} as an Oracle judge to extract the ground-truth evidence and report \textit{Intersection over Union (IoU)}; furthermore, we (2) measure \textit{Step Rejection Precision}---the proportion of steps rejected by RSV that are verified as truly hallucinated by the Oracle. The formal metric definitions are deferred to Appendix~\ref{app:metrics}.

\begin{table}[t]
\centering
\small
\setlength{\tabcolsep}{1.2mm} 

\begin{tabular}{l|l|cc|cc}
\toprule
\multirow{2}{*}{{Metric}} & \multirow{2}{*}{{Method}} & \multicolumn{2}{c|}{{ScienceQA}} & \multicolumn{2}{c}{{MMBench}} \\
 & & Value & $\Delta$ & Value & $\Delta$ \\
\midrule
\multirow{3}{*}{\shortstack[l]{{Oracle}\\{IoU (\%)}}} 
 & ICoT (Attn.) & 8.2 & - & 11.3 & - \\
 & AIM-CoT (Info.) & 22.4 & +14.2 & 21.7 & +10.4 \\
 & \cellcolor{gray!15}\textbf{SAVE-CoT (IEE)} & \cellcolor{gray!15}\textbf{68.7} & \cellcolor{gray!15}\textbf{+60.5} & \cellcolor{gray!15}\textbf{74.3} & \cellcolor{gray!15}\textbf{+63.0} \\
\midrule
{Precision (\%)} & \cellcolor{gray!15}\textbf{SAVE-CoT (RSV)} & \cellcolor{gray!15}\textbf{93.1} & \cellcolor{gray!15}- & \cellcolor{gray!15}\textbf{90.8} & \cellcolor{gray!15}- \\
\bottomrule
\end{tabular}

    \small
    \caption{Analysis of internal decisions. We report (1) {IoU (\%)} of acquired evidence against Oracle ground truth to assess retrieval quality, and (2) {Precision (\%)} of step rejection to assess verification fidelity.}

\label{tab:mechanism_quality}
\end{table}

\begin{figure}[t!]
    \centering
    \includegraphics[width=\linewidth]{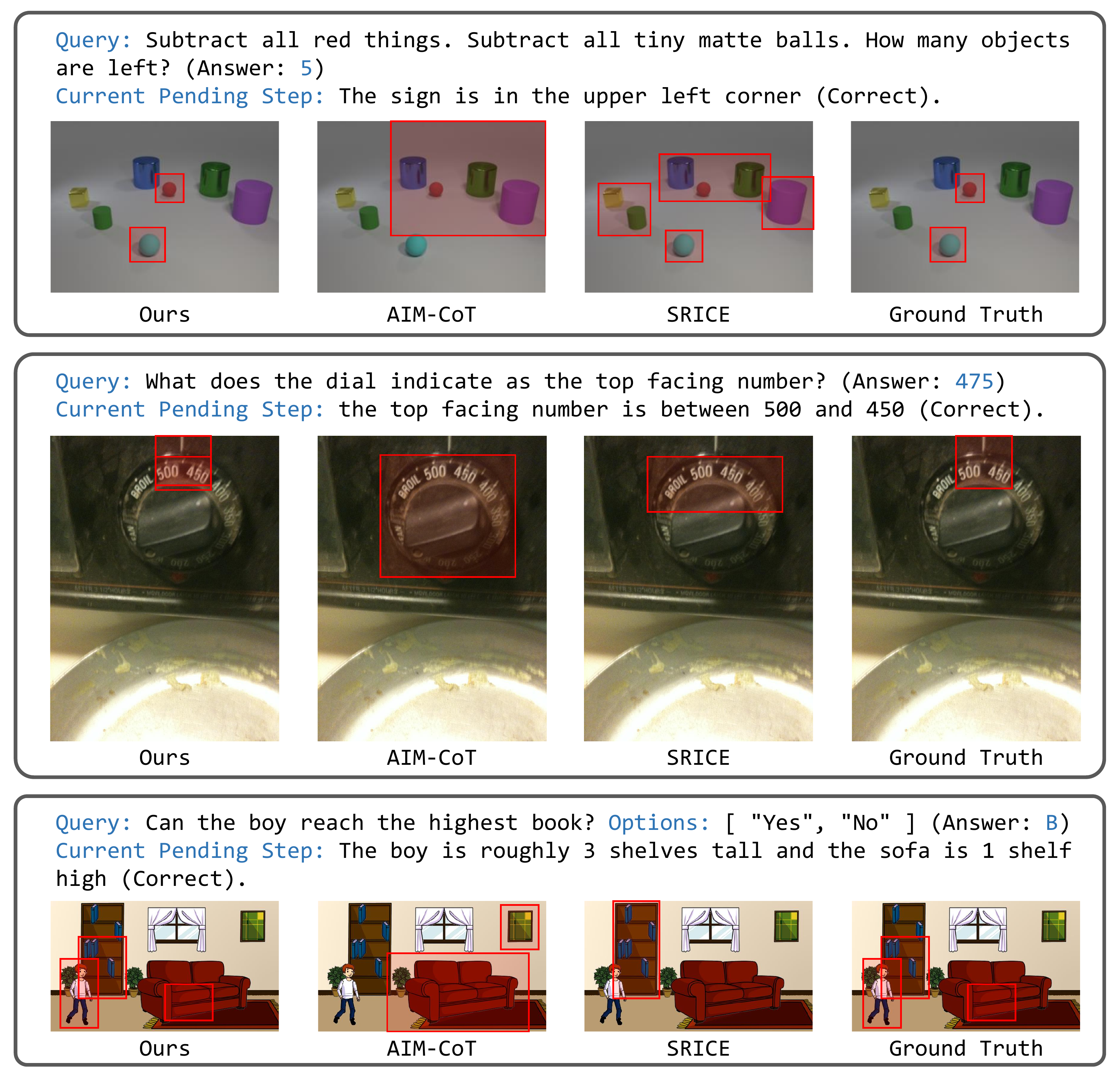} 
    \caption{
        Qualitative examples from MathVista~\cite{mv:mathvista} to compare the visual evidence selected by SAVE-CoT and that by the leading approaches (AIM-CoT and SRICE). SAVE-CoT effectively selects the sufficient evidence.
    }
    \label{fig:comparison of selected evidence in MathVista}
\end{figure}

As shown in Table~\ref{tab:mechanism_quality}, we observe:
(1) \textbf{Mitigating Retrieval Failure:} Compared to the baselines that employ heuristic selection strategies and suffer from low IoU ($<23\%$), SAVE-CoT achieves high Oracle alignment ($>68\%$), demonstrating that IEE effectively locks onto truly salient details. We further provide qualitative visualizations in Figures~\ref{fig:comparison of selected evidence in MathVista} and~\ref{fig:comparison of selected evidence in MMMU} for intuitive comparisons.
(2) \textbf{High-Fidelity Gatekeeping:} The high Precision ($\sim92\%$) confirms that RSV's interception of hallucinations remains rigorous yet accurate.

\subsection{Sensitivity and Complexity Analyses}
\label{sec: hyperparameter analysis}

In Appendix~\ref{app:hyper-parameters-analysis}, we provide a complete sensitivity analysis of SAVE-CoT's key hyperparameters, including the false-accept threshold $\alpha$, RSV retry limit $K$, BaseStore capacity $M$, action budget $B$, and evaluator capability. These results show that SAVE-CoT keeps robust across a broad range of settings and justify the default configuration used in the main experiments.

We further analyze computational efficiency in Appendix~\ref{app:time complexity analysis}. Since the \textit{evaluate-acquire-bind} loop is bounded by constant capacities (e.g., the refinement budget $B$), the end-to-end latency scales linearly with the number of reasoning steps. Empirically, GPU batching keeps the overhead marginal on perception-intensive tasks and about $2$--$2.5\times$ on reasoning-intensive benchmarks relative to SRICE, yielding a practical trade-off for rigorous reliability.

\section{Conclusion}

We revisit visually grounded CoT prompting for VQA, revealing a fundamental trade-off between tight step-evidence binding and actionable evidence acquisition. We identify that their naive integration remains brittle due to \textit{Evidence Insufficiency} and \textit{Step Hallucination}. To address this, we propose {SAVE-CoT}, a training-free framework that models visual reasoning as a rigorous \textit{evaluate-acquire-bind} loop, treating each step as a pending claim that demands strict verification. With theoretical guarantees, SAVE-CoT effectively ensures both evidence sufficiency and step validity. Experiments confirm that SAVE-CoT surpasses the state-of-the-art baselines across five VQA benchmarks, four VLM backbones, and a variety of critical metrics, providing a promising solution for reliable visual reasoning.

\bibliography{aaai2027}


\appendix
\numberwithin{equation}{section}
\numberwithin{figure}{section}
\numberwithin{table}{section}

\section{Appendix Roadmap}
\label{app:roadmap}
This appendix provides comprehensive supplementary materials to support the claims, theoretical foundations, and empirical findings presented in the main text. To facilitate navigation, the contents are logically categorized into four parts:

\noindent \textbf{1. Theoretical Foundations \& Complexity Analysis}
\begin{itemize}[topsep=0.5mm, partopsep=0pt, itemsep=0pt, leftmargin=15pt]
    \item \textbf{Appendix \ref{app:proof}: Theoretical Proofs.} This section provides complete mathematical proofs for Proposition 1 (Guaranteed Sufficiency) and Proposition 2 (Bounded Error Propagation).
    \item \textbf{Appendix \ref{app:time complexity analysis}: Time Complexity Analysis.} This section details a comprehensive step-level complexity breakdown, demonstrating that SAVE-CoT scales linearly and incurs only marginal wall-clock overhead.
\end{itemize}

\noindent \textbf{2. Empirical Motivations \& Bounds Verification}
\begin{itemize}[topsep=0.5mm, partopsep=0pt, itemsep=0pt, leftmargin=15pt]
    \item \textbf{Appendix \ref{app:challenge validation}: Challenge Validation.} This section empirically validates the two critical challenges identified in the main text: \textit{(1) Evidence Insufficiency} (via Noise Sensitivity Analysis) and \textit{(2) Step Hallucination}.
    \item \textbf{Appendix \ref{app:prop1_verification} \& \ref{app:verify_prop2}: Verification of Propositions.} These sections provide extensive empirical experiments confirming that the theoretical bounds for both IEE and RSV strictly hold in practice across different model scales.
    \item \textbf{Appendix \ref{app:hyper-parameters-analysis}: Hyper-parameter Sensitivity.} This section analyzes the robustness and default choices of SAVE-CoT's key hyperparameters, including BaseStore capacity $M$, false-accept threshold $\alpha$, action budget $B$, RSV retry limit $K$, and evaluator capability.
\end{itemize}

\noindent \textbf{3. Extended Results \& Qualitative Visualizations}
\begin{itemize}[topsep=0.5mm, partopsep=0pt, itemsep=0pt, leftmargin=15pt]
    \item \textbf{Appendix \ref{app:supple experimental results}: Supplementary Results.} This section reports the intermediate metric (FFA and CHR) results on M3CoT and ScienceQA.
    \item \textbf{Appendix \ref{sec:qualitative_analysis}: Qualitative Visualizations.} This section presents comprehensive case studies comparing the selected evidence and the complete reasoning processes against leading baselines.
\end{itemize}

\noindent \textbf{4. Setup \& Reproducibility Details}
\begin{itemize}[topsep=0.5mm, partopsep=0pt, itemsep=0pt, leftmargin=15pt]
    \item \textbf{Appendix \ref{app:preliminaries}: Preliminaries.} This section provides formal definitions of the CoT paradigms discussed.
    \item \textbf{Appendix \ref{app:experimental setup}: Experimental Setup.} This section provides detailed formulations of the evaluation benchmarks and the proposed metrics (e.g., FFA, CHR, Oracle IoU).
    \item \textbf{Appendix \ref{app: more implementation details}: Implementation Details.} This section contains the complete prompt templates, hyper-parameter settings, and the greedy algorithm for Initial Certificate construction.
\end{itemize}

\begin{table*}[ht!]
    \centering
    \small
    \setlength{\tabcolsep}{1mm} 
    
    \newcommand{\resSub}[3]{#2 / #3}
    
    \newcommand{\methodgroup}[1]{%
      \addlinespace[1pt]
      \multicolumn{5}{l}{\cellcolor{gray!6}\textit{#1}}\\ 
      \addlinespace[2pt]
    }

    \begin{minipage}[t]{0.49\textwidth}
        \centering
        
        \begin{tabular}{@{}l cc cc@{}}
            \toprule
            \multirow{2}{*}{Method} & \multicolumn{2}{c}{M3CoT} & \multicolumn{2}{c}{ScienceQA} \\
            \cmidrule(lr){2-3} \cmidrule(lr){4-5}
            & 0-shot & 1-shot & 0-shot & 1-shot \\
            \midrule

            \multicolumn{5}{c}{\textbf{Qwen3-VL-8B}} \\
            \midrule
            \methodgroup{(1) Text-Only CoT methods}
             No-CoT   & \resSub{57.2}{-}{-} & \resSub{59.5}{-}{-} & \resSub{74.8}{-}{-} & \resSub{79.0}{-}{-} \\
             MMCoT    & \resSub{55.4}{-}{-} & \resSub{57.2}{-}{-} & \resSub{71.5}{-}{-} & \resSub{76.2}{-}{-} \\
             DDCoT    & \resSub{56.9}{-}{-} & \resSub{59.8}{-}{-} & \resSub{74.2}{-}{-} & \resSub{79.4}{-}{-} \\
             CCoT     & \resSub{57.5}{-}{-} & \resSub{59.1}{-}{-} & \resSub{74.5}{-}{-} & \resSub{78.8}{-}{-} \\
             SCAFFOLD & \resSub{56.1}{-}{-} & \resSub{59.3}{-}{-} & \resSub{73.1}{-}{-} & \resSub{78.2}{-}{-} \\

            \methodgroup{(2) I-MCoT methods}
             ICoT     & \resSub{xx}{35.4}{42.1} & \resSub{xx}{28.9}{35.6} & \resSub{xx}{29.8}{34.2} & \resSub{xx}{25.6}{30.1} \\
             AIM-CoT  & \resSub{xx}{31.5}{39.2} & \resSub{xx}{25.4}{32.8} & \resSub{xx}{27.5}{32.1} & \resSub{xx}{22.8}{28.5} \\

            \methodgroup{(3) T-UCoT methods}
             SKETCHPAD & \resSub{xx}{22.1}{49.5} & \resSub{xx}{17.5}{45.2} & \resSub{xx}{18.2}{44.6} & \resSub{xx}{14.5}{40.8} \\
             CoQ       & \resSub{xx}{21.8}{50.1} & \resSub{xx}{18.2}{46.8} & \resSub{xx}{19.5}{45.8} & \resSub{xx}{15.2}{41.9} \\
             ReFocus   & \resSub{xx}{20.9}{48.2} & \resSub{xx}{16.8}{44.5} & \resSub{xx}{17.8}{43.2} & \resSub{xx}{13.9}{39.5} \\
             SRICE     & \resSub{xx}{19.5}{47.6} & \resSub{xx}{15.2}{43.1} & \resSub{xx}{17.2}{41.5} & \resSub{xx}{13.5}{38.2} \\

            \midrule
            \methodgroup{\textbf{(4) Hybrid Method}}
             \textbf{SAVE-CoT} & 
            \textbf{7.2 / 19.5} & \textbf{6.5 / 17.2} & 
            \textbf{6.8 / 17.6} & \textbf{5.9 / 15.2} \\

            \midrule
            \multicolumn{5}{c}{\textbf{Qwen2.5-VL-32B}} \\
            \midrule
            \methodgroup{(1) Text-Only CoT methods}
             No-CoT   & \resSub{xx}{-}{-} & \resSub{xx}{-}{-} & \resSub{xx}{-}{-} & \resSub{xx}{-}{-} \\
             MMCoT    & \resSub{xx}{-}{-} & \resSub{xx}{-}{-} & \resSub{xx}{-}{-} & \resSub{xx}{-}{-} \\
             DDCoT    & \resSub{xx}{-}{-} & \resSub{xx}{-}{-} & \resSub{xx}{-}{-} & \resSub{xx}{-}{-} \\
             CCoT     & \resSub{xx}{-}{-} & \resSub{xx}{-}{-} & \resSub{xx}{-}{-} & \resSub{xx}{-}{-} \\
             SCAFFOLD & \resSub{xx}{-}{-} & \resSub{xx}{-}{-} & \resSub{xx}{-}{-} & \resSub{xx}{-}{-} \\

            \methodgroup{(2) I-MCoT methods}
             ICoT     & \resSub{xx}{32.1}{40.8} & \resSub{xx}{26.5}{34.2} & \resSub{xx}{28.5}{33.6} & \resSub{xx}{24.2}{29.8} \\
             AIM-CoT  & \resSub{xx}{29.5}{38.2} & \resSub{xx}{23.8}{31.5} & \resSub{xx}{26.2}{31.5} & \resSub{xx}{21.5}{27.8} \\

            \methodgroup{(3) T-UCoT methods}
             SKETCHPAD & \resSub{xx}{20.5}{48.2} & \resSub{xx}{16.2}{44.8} & \resSub{xx}{17.5}{43.5} & \resSub{xx}{13.8}{39.2} \\
             CoQ       & \resSub{xx}{20.2}{49.5} & \resSub{xx}{16.5}{46.2} & \resSub{xx}{18.2}{44.2} & \resSub{xx}{14.2}{40.5} \\
             ReFocus   & \resSub{xx}{19.5}{47.5} & \resSub{xx}{15.8}{43.8} & \resSub{xx}{16.8}{42.5} & \resSub{xx}{12.8}{38.8} \\
             SRICE     & \resSub{xx}{18.2}{46.5} & \resSub{xx}{14.5}{42.2} & \resSub{xx}{15.8}{40.8} & \resSub{xx}{11.9}{37.5} \\

            \midrule
            \methodgroup{\textbf{(4) Hybrid Method}}
             \textbf{SAVE-CoT} & 
            \textbf{6.5 / 18.5} & \textbf{5.8 / 16.5} & 
            \textbf{5.8 / 15.5} & \textbf{5.1 / 13.8} \\

            \bottomrule
        \end{tabular}
        
    \end{minipage}
    \begin{minipage}[t]{0.49\textwidth}
        \centering
        
        \begin{tabular}{@{}l cc cc@{}}
            \toprule
            \multirow{2}{*}{Method} & \multicolumn{2}{c}{M3CoT} & \multicolumn{2}{c}{ScienceQA} \\
            \cmidrule(lr){2-3} \cmidrule(lr){4-5}
            & 0-shot & 1-shot & 0-shot & 1-shot \\
            \midrule

            \multicolumn{5}{c}{\textbf{InternVL3.5-8B}} \\
            \midrule
            \methodgroup{(1) Text-Only CoT methods}
             No-CoT   & \resSub{xx}{-}{-} & \resSub{xx}{-}{-} & \resSub{xx}{-}{-} & \resSub{xx}{-}{-} \\
             MMCoT    & \resSub{xx}{-}{-} & \resSub{xx}{-}{-} & \resSub{xx}{-}{-} & \resSub{xx}{-}{-} \\
             DDCoT    & \resSub{xx}{-}{-} & \resSub{xx}{-}{-} & \resSub{xx}{-}{-} & \resSub{xx}{-}{-} \\
             CCoT     & \resSub{xx}{-}{-} & \resSub{xx}{-}{-} & \resSub{xx}{-}{-} & \resSub{xx}{-}{-} \\
             SCAFFOLD & \resSub{xx}{-}{-} & \resSub{xx}{-}{-} & \resSub{xx}{-}{-} & \resSub{xx}{-}{-} \\

            \methodgroup{(2) I-MCoT methods}
             ICoT     & \resSub{xx}{32.5}{41.2} & \resSub{xx}{27.2}{34.8} & \resSub{xx}{29.2}{33.1} & \resSub{xx}{24.8}{29.2} \\
             AIM-CoT  & \resSub{xx}{30.2}{38.5} & \resSub{xx}{24.5}{31.9} & \resSub{xx}{26.8}{30.5} & \resSub{xx}{21.9}{27.8} \\

            \methodgroup{(3) T-UCoT methods}
             SKETCHPAD & \resSub{xx}{21.2}{48.8} & \resSub{xx}{16.8}{45.5} & \resSub{xx}{17.2}{43.2} & \resSub{xx}{13.5}{39.8} \\
             CoQ       & \resSub{xx}{20.8}{49.2} & \resSub{xx}{17.2}{46.5} & \resSub{xx}{18.5}{44.8} & \resSub{xx}{14.5}{40.8} \\
             ReFocus   & \resSub{xx}{19.8}{47.8} & \resSub{xx}{15.9}{44.2} & \resSub{xx}{16.5}{42.1} & \resSub{xx}{13.2}{38.9} \\
             SRICE     & \resSub{xx}{18.8}{46.2} & \resSub{xx}{14.2}{41.5} & \resSub{xx}{15.5}{40.2} & \resSub{xx}{12.5}{37.2} \\

            \midrule
            \methodgroup{\textbf{(4) Hybrid Method}}
             \textbf{SAVE-CoT} & 
            \textbf{6.9 / 19.2} & \textbf{6.2 / 17.5} & 
            \textbf{6.2 / 16.5} & \textbf{5.2 / 14.8} \\

            \midrule
            \multicolumn{5}{c}{\textbf{Janus-Pro-7B}} \\
            \midrule
            \methodgroup{(1) Text-Only CoT methods}
             No-CoT   & \resSub{xx}{-}{-} & \resSub{xx}{-}{-} & \resSub{xx}{-}{-} & \resSub{xx}{-}{-} \\
             MMCoT    & \resSub{xx}{-}{-} & \resSub{xx}{-}{-} & \resSub{xx}{-}{-} & \resSub{xx}{-}{-} \\
             DDCoT    & \resSub{xx}{-}{-} & \resSub{xx}{-}{-} & \resSub{xx}{-}{-} & \resSub{xx}{-}{-} \\
             CCoT     & \resSub{xx}{-}{-} & \resSub{xx}{-}{-} & \resSub{xx}{-}{-} & \resSub{xx}{-}{-} \\
             SCAFFOLD & \resSub{xx}{-}{-} & \resSub{xx}{-}{-} & \resSub{xx}{-}{-} & \resSub{xx}{-}{-} \\

            \methodgroup{(2) I-MCoT methods}
             ICoT     & \resSub{xx}{35.8}{44.5} & \resSub{xx}{29.8}{37.5} & \resSub{xx}{33.2}{37.8} & \resSub{xx}{27.2}{32.1} \\
             AIM-CoT  & \resSub{xx}{33.5}{42.8} & \resSub{xx}{28.1}{36.5} & \resSub{xx}{31.5}{35.2} & \resSub{xx}{25.8}{30.5} \\

            \methodgroup{(3) T-UCoT methods}
             SKETCHPAD & \resSub{xx}{23.8}{52.5} & \resSub{xx}{18.2}{48.2} & \resSub{xx}{22.5}{46.8} & \resSub{xx}{17.8}{42.5} \\
             CoQ       & \resSub{xx}{24.5}{53.8} & \resSub{xx}{19.5}{49.5} & \resSub{xx}{23.2}{47.8} & \resSub{xx}{18.5}{43.2} \\
             ReFocus   & \resSub{xx}{23.2}{51.5} & \resSub{xx}{17.8}{47.5} & \resSub{xx}{21.8}{45.2} & \resSub{xx}{16.8}{41.5} \\
             SRICE     & \resSub{xx}{22.5}{51.2} & \resSub{xx}{16.8}{46.5} & \resSub{xx}{21.2}{43.8} & \resSub{xx}{16.2}{40.8} \\

            \midrule
            \methodgroup{\textbf{(4) Hybrid Method}}
             \textbf{SAVE-CoT} & 
            \textbf{7.2 / 19.8} & \textbf{6.8 / 18.2} & 
            \textbf{7.0 / 18.7} & \textbf{6.1 / 16.5} \\

            \bottomrule
        \end{tabular}
        
    \end{minipage}

    \small
    \caption{{FFA and CHR results on M3CoT and ScienceQA} to supplement the main results in Table~\ref{tab: main results}. Results are presented in the format of {FFA $\downarrow$ / CHR $\downarrow$}. Note that Text-Only methods are excluded (marked as - / -).}
    \label{tab: supple FFA and CHR}
\end{table*}

\section{Supplementary FFA and CHR Results}
\label{app:supple experimental results}

To supplement the main results in Table~\ref{tab: main results}, we report the FFA and CHR results of SAVE-CoT and the baselines on M3CoT and ScienceQA in Table~\ref{tab: supple FFA and CHR}.


\begin{figure}[h!]
    \centering
    \includegraphics[width=\linewidth]{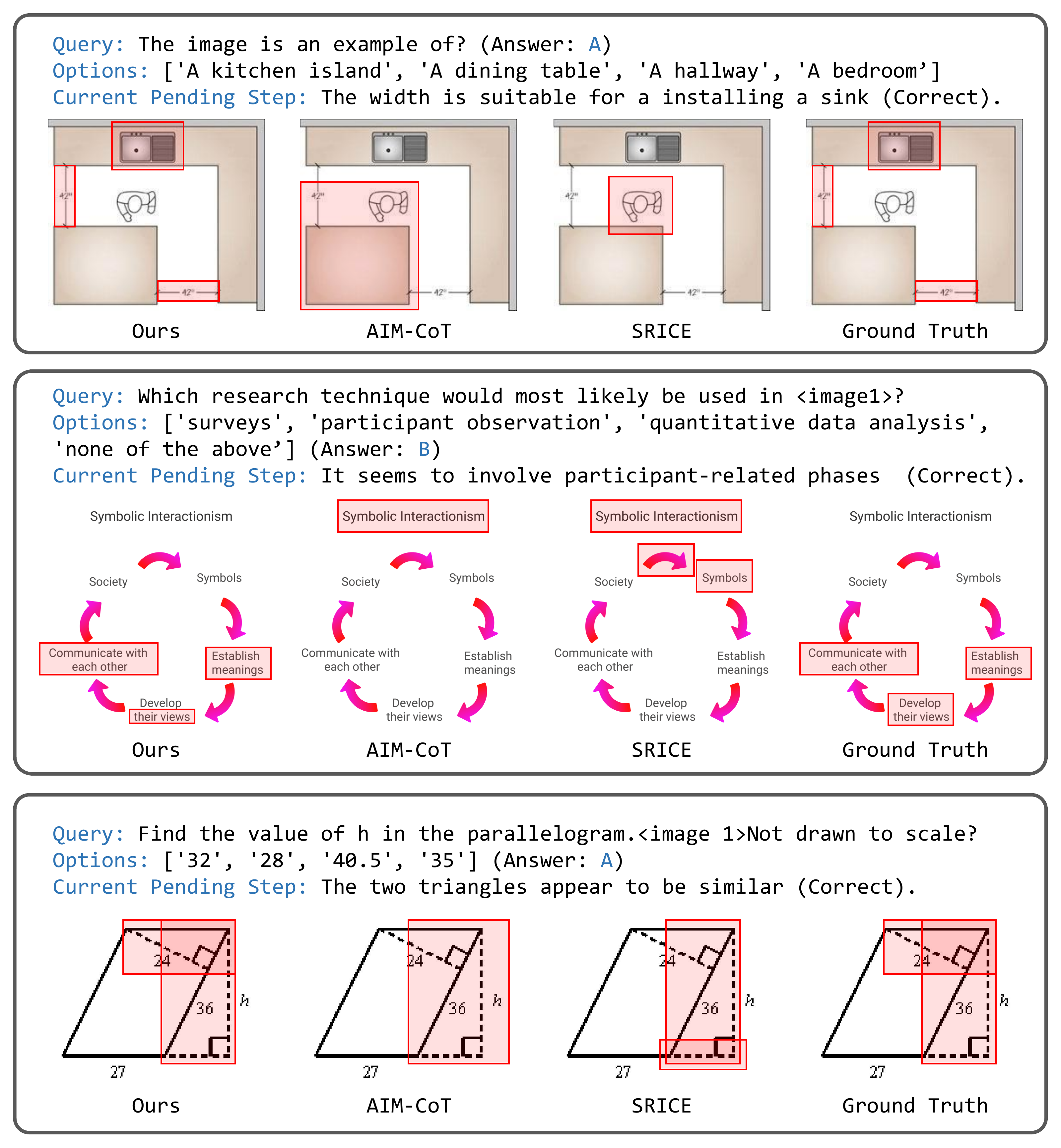} 
    \caption{
        Qualitative examples from MMMU~\cite{mmmu} to compare the visual evidence selected by SAVE-CoT and that by the leading approaches (AIM-CoT and SRICE). SAVE-CoT effectively selects the sufficient evidence for supporting the current reasoning step.
    }
    \label{fig:comparison of selected evidence in MMMU}
\end{figure}

\begin{figure*}[h!]
    \centering
    \includegraphics[width=0.9\textwidth]{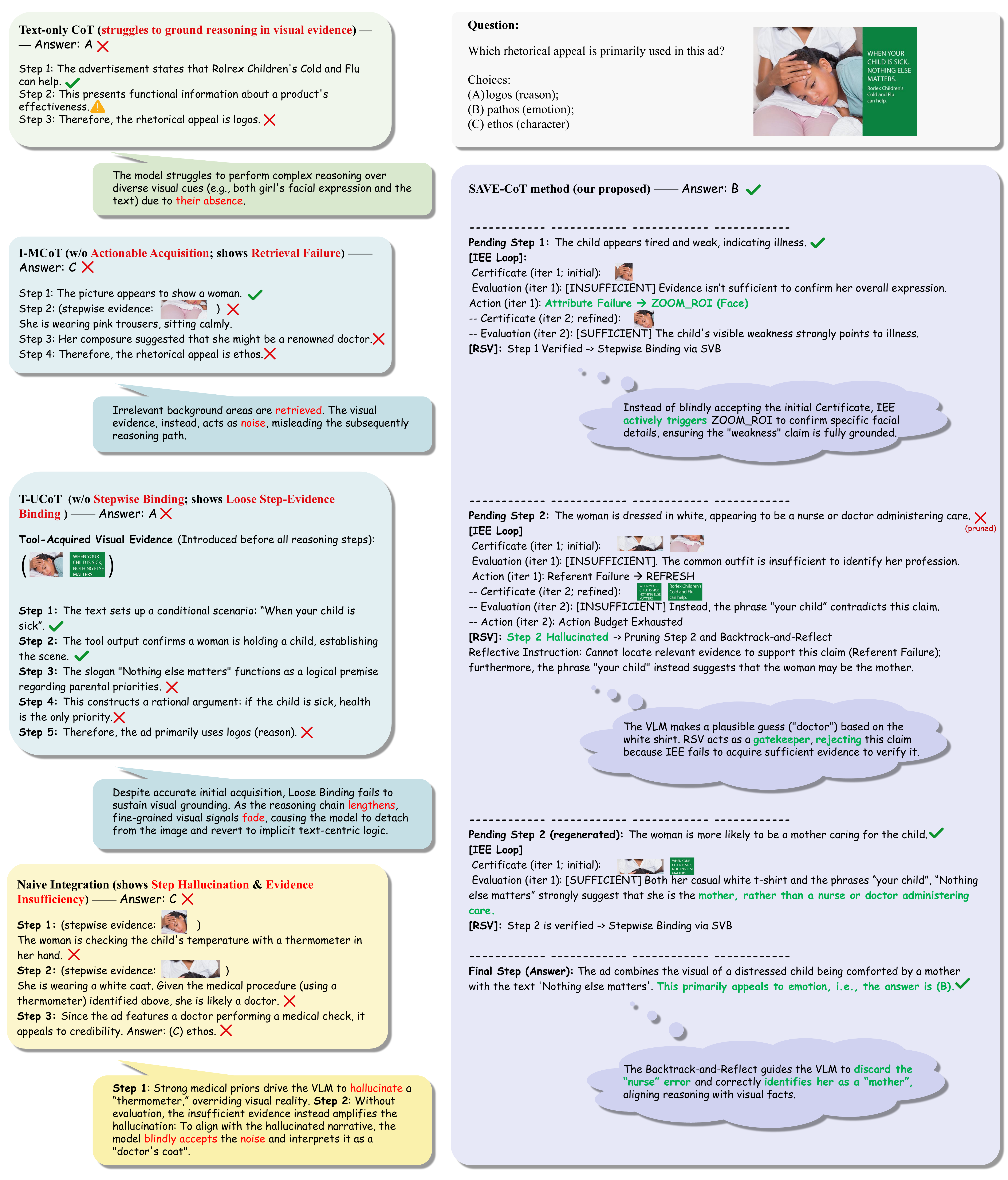} 
    \caption{A comprehensive case study comparing SAVE-CoT with existing paradigms and the Naive Integration baseline. The task requires identifying the rhetorical appeal (Logos, Pathos, or Ethos) of an advertisement. While baselines suffer from hallucination, retrieval failure, or loose binding, SAVE-CoT successfully verifies each step, prunes hallucinations (e.g., the non-existent ``thermometer'' and ``doctor''), and grounds the reasoning in refined visual evidence.}
    \label{fig:intuitive_example}
\end{figure*}

\section{Qualitative Visualizations}
\label{sec:qualitative_analysis}

In this section, we provide comprehensive qualitative examples to compare our proposed approach against the leading baselines (AIM-CoT and SRICE) and ground truth. Specifically, we compare the selected visual evidence in Appendix~\ref{app: comparison of selected evidence}, while comparing the complete reasoning processes in Appendix~\ref{app: comparison of complete reasoning processes}.

\subsection{Comparison of Selected Evidence}
\label{app: comparison of selected evidence}

To compare the selected visual evidence, we visualize six qualitative examples from MathVista~\cite{mv:mathvista} and MMMU~\cite{mmmu} in Figures~\ref{fig:comparison of selected evidence in MathVista} and~\ref{fig:comparison of selected evidence in MMMU}, respectively.

\subsection{Comparison of Complete Reasoning Processes}
\label{app: comparison of complete reasoning processes}

To compare the complete reasoning processes, we provide a qualitative visualization in Figure~\ref{fig:intuitive_example}, where the model must identify the rhetorical appeal (answer: \textit{Pathos}) of an ad featuring a mother and a sick child. This case highlights how SAVE-CoT's \textit{evaluate-acquire-bind} loop succeeds where baselines fail.

First of all, we analyze the failure modes of existing approaches as follows:

\begin{itemize}[topsep=0.5mm, partopsep=0pt, itemsep=0pt, leftmargin=10pt]
    \item \textbf{Text-Only \& T-UCoT (Lack of Grounding / Loose Binding):} 
    Text-only methods rely solely on functional text (``Cold and Flu help''), misinterpreting it as a logical argument (\textit{Logos}). T-UCoT acquires visual evidence initially but suffers from the ``fading effect'' in long chains, reverting to text-centric logic and missing the emotional context.

    \item \textbf{I-MCoT (Retrieval Failure):} 
    The attention-based mechanism is distracted by background noise (e.g., ``pink trousers'') rather than facial expressions. Lacking relevant visual support, the model hallucinates a narrative about a ``renowned doctor,'' leading to \textit{Ethos}.

    \item \textbf{Naive Integration (The Danger of ``Blind'' Tool Use):} 
    Crucially, simply employing tools without verification conversely \textit{exacerbates} Step Hallucination. Driven by medical priors in the text, the model hallucinates a ``thermometer'' and interprets the woman's white shirt as a ``doctor's coat''. Without an evidence insufficiency check, the model blindly accepts this tool-retrieved noise, reinforcing the hallucination and confidently concluding \textit{Ethos}.
\end{itemize}

In contrast, \textbf{SAVE-CoT} correctly identifies \textbf{(B) Pathos} by actively refining evidence and intercepting hallucinations. The decision process is summarized as follows:

\begin{itemize}[topsep=0.5mm, partopsep=0pt, itemsep=0pt, leftmargin=10pt]
\item \textbf{Active Refinement via IEE} 
The model initially claims the child is ``tired'', but IEE flags the evidence as \textit{INSUFFICIENT}. It automatically triggers \texttt{ZOOM\_ROI} on the child's face. The refined, high-resolution patch confirms the ``visible weakness,'' grounding the emotional tone.

\item \textbf{Hallucination Interception via RSV}
The model then hypothesizes the woman is a ``nurse''. Unlike Naive Integration, the \textbf{RSV} module detects a conflict: the visual evidence (casual t-shirt) does not support a medical uniform. Accordingly, the \textbf{Backtrack-and-Reflect} mechanism is triggered with a specific instruction: \textit{``Cannot locate relevant evidence... the phrase `your child' suggests she may be the mother''.}

\item \textbf{Self-Correction}
Guided by the reflection, the model regenerates the step, correctly identifying the woman as a ``mother''. This verified step is then tightly bound via SVB, leading to the correct conclusion (\textit{Pathos}).

\end{itemize}

\section{Preliminaries}
\label{app:preliminaries}

In this section, we formally define the different CoT paradigms mentioned in this study, including (1) vanilla VLM (w/o CoT), (2) VLM w/ Text-Only CoT, and the two visually grounded CoT paradigms: (3) I-MCoT and (4) T-UCoT. The qualitative example in Appendix~\ref{sec:qualitative_analysis} visualizes how these paradigms work in detail.

\paragraph{\textbf{VLM (w/o CoT)}} A VLM holds the ability to respond to multimodal input. In our VQA scenario, each input is a multimodal question, composed of a textual query $x$ and a paired image $I$. Given the multimodal input $(x,I)$, the VLM is prompted to respond, i.e., give a correct answer to the question. Formally, this is framed as follows:
\begin{equation}
answer = \text{VLM}(x,I)
\end{equation}

\paragraph{\textbf{VLM w/ Text-Only CoT}} A standard CoT method prompts the VLM to iteratively generate a series of sequential intermediate reasoning steps in a certain way before the final answer, which can be formally described as follows:
\begin{equation}
s_t = \text{VLM}(x,I|s_1,s_2,...,s_{t-1}),
\end{equation}
where $s_t$ represents the next-generated step.
Jointly, these steps assist the VLM to process and utilize the visual information within image $I$ in a finer-grained way. Conditioned on these steps, the VLM draws a conclusion eventually:
\begin{equation}
answer = \text{VLM}(x,I,\mathcal{S}),
\end{equation}
where $\mathcal{S}=\{s_1,s_2,\cdots, s_{|\mathcal{S}|}\}$ is the tuple of all generated steps.

\paragraph{\textbf{VLM w/ I-MCoT}} I-MCoT enables the VLM to interleave specific visual evidence $I_t^{(IM)}$ for each step $s_t$ (i.e., the stepwise binding), forming an interleaved-modal step $s_t^{(IM)}=(s_t, I_t^{(IM)})$. Each piece of evidence $I_t^{(IM)}$ is acquired in a certain way (e.g., Top-K attention-based ranking), expected to contain fine-grained information from the input image $I$. Formally, the steps are generated iteratively as follows:
\begin{align}
s_t &= \text{VLM}(x,I|s_1^{(IM)},s_2^{(IM)},...,s_{t-1}^{(IM)}),\\ s_i^{(IM)}&=(s_i, I_i^{(IM)}), \quad i=1,2,\cdots,t-1,
\end{align}
and the final answer is then derived:
 \begin{equation}
answer = \text{VLM}(x,I,\mathcal{S}^{(IM)}),
\end{equation}
where $\mathcal{S}^{(IM)}=\{s_1^{(IM)},s_2^{(IM)},\cdots, s_{|\mathcal{S}^{(IM)}|}^{(IM)}\}$ is all interleaved-modal steps.

\paragraph{\textbf{VLM w/ T-UCoT}} Compared to the I-MCoT's evidence acquisition, T-UCoT enables the VLM to acquire evidence with strong visual tools (e.g., object detector and OCR). The finer-grained visual evidence is introduced into the reasoning chain at the shared-evidence level, where turn-level binding is an example. 
Formally, the VLM first chooses the set of tools $\mathcal{T}$ to process the image $I$. Then, the set of evidence $\mathcal{I}^{(TU)}$ is acquired using $\mathcal{T}$ as follows:
\begin{equation}
\mathcal{I}^{(TU)}=\mathcal{T}(x,I),
\end{equation}
which is then injected into the input context for VQA:
\begin{align}
s_t^{(TU)}&=\text{VLM}(x,I,\mathcal{I}^{(TU)}|s_1^{(TU)},s_2^{(TU)},...,s_{t-1}^{(TU)}), \\
answer &= \text{VLM}(x,I,\mathcal{S}^{(TU)},\mathcal{I}^{(TU)}),
\end{align}
where $\mathcal{S}^{(TU)}=\{s_1^{(TU)},s_2^{(TU)},\cdots, s_{|\mathcal{S}^{(TU)}|}^{(TU)}\}$ is a tuple of generated steps (Text-only) based on tool-acquired evidence $\mathcal{I}^{(TU)}$.

\section{Experimental Setup}
\label{app:experimental setup}

\subsection{Benchmarks}
\label{app:benchmarks}

In this section, we detail the five VQA benchmarks we adopt for evaluation in this study.

\textbf{M3CoT}~\cite{m3cot} is a specialized multimodal CoT benchmark designed for multi-domain, multi-step reasoning across science, mathematics, and commonsense categories. A defining characteristic of M$^3$CoT is its significant text-vision imbalance: it typically pairs brief textual queries with images containing dense details. Consequently, it compels the VLM to fully utilize the visual information embedded in the image via effective intermediate reasoning steps before the final conclusion. M3CoT serves as a rigorous \textbf{Reasoning-Intensive} benchmark.

\textbf{ScienceQA}~\cite{sqa} is a large-scale dataset containing over 21,000 multimodal multiple-choice questions annotated with detailed lectures and explanations. It evaluates a model's ability to synthesize general scientific knowledge with specific visual evidence to answer questions spanning natural science, social science, and language science. Unlike perception-intensive tasks, ScienceQA requires the model to perform multi-hop reasoning to derive the correct option, representing a \textbf{Reasoning-Intensive} benchmark.

\textbf{MathVista}~\cite{mv:mathvista} is a comprehensive benchmark designed to evaluate mathematical reasoning in visual contexts. It consolidates diverse mathematical problems---ranging from geometry and functions to statistical analysis---that require understanding complex visual diagrams and charts. Solving these problems necessitates a seamless integration of visual parsing with rigorous mathematical logic. Due to the requirement for multi-step derivation to reach a solution, we classify MathVista as a \textbf{Reasoning-Intensive} benchmark.

\textbf{MMMU}~\cite{mmmu} is a representative general VQA benchmark, covering college-level tasks across six core disciplines, including art, design, science, and business. It challenges models with open-ended and multiple-choice questions that demand expert-level subject knowledge and the ability to interpret diverse visual formats (e.g., medical imaging, architectural blueprints, and chemical structures). Given its emphasis on broad visual recognition and open-domain generalization, we categorize MMMU alongside MMBench as a \textbf{Perception-Intensive} benchmark in our experimental setup.

\textbf{MMBench}~\cite{mmbench} is a general VQA benchmark that evaluates the multimodal capabilities of a VLM across diverse tasks. To foster precise evaluation, it employs a granular scoring mechanism rather than simple binary accuracy. Specifically, each model response is assigned a scalar score (typically normalized to range between $0$ and $1$) that reflects its correctness, completeness, and relevance. This assessment is conducted via automated pipelines (e.g., LLM-based judges) or human evaluation. The final reported metric is the average of these scores across all questions, providing a composite view of the model's performance. Compared to the reasoning-intensive benchmarks that enforce multi-step reasoning (e.g., ScienceQA, M3CoT), we regard MMBench as a \textbf{Perception-Intensive} benchmark in this study.

\subsection{Metrics}
\label{app:metrics}

To strictly evaluate SAVE-CoT across multiple dimensions---ranging from final task performance to internal mechanism dynamics and evidence quality---we define a comprehensive set of metrics categorized into three groups.

\paragraph{\textbf{1. Task Performance Metric.}}
Following the official evaluation protocol~\cite{m3cot, sqa, mv:mathvista, mmmu, mmbench}, Accuracy (Acc.) is the standard metric for measuring the performance of a VLM on the adopted VQA benchmarks. Accuracy directly measures the correctness of the final answer generated by the VLM.
Quantitatively, it is defined as the percentage of test samples where the model's prediction matches the ground truth.
To determine this match, we apply format-specific protocols:
\begin{itemize}[topsep=0.5mm, partopsep=0pt, itemsep=0pt, leftmargin=10pt]

\item for \underline{multiple-choice} questions (M3CoT, ScienceQA, MMBench, and subsets of MathVista/MMMU), we extract the predicted option letter and verify it against the ground truth label; 

\item for \underline{open-ended} questions (MathVista, MMMU), we utilize rule-based parsing or LLM-assisted extraction to verify the response. 
\end{itemize}

Notably, for MMBench, we adhere to the \textit{CircularEval} protocol, where a sample is counted as correct only if the model consistently identifies the answer across shuffled option orders.

\paragraph{\textbf{2. Intermediate Metrics.}}

Rather than solely focusing on the correctness of final answers, we introduce critical intermediate metrics to comprehensively evaluate a model's capabilities in reliable visual reasoning. To ensure the reliability of assessment, we employ the state-of-the-art VLM---\textbf{Gemini 3.0 Pro Preview}---as a judge/Oracle.

\noindent   \textbf{$\bullet$~Frequency of False Accept (FFA):} To assess a model's capabilities in precisely identifying the visual evidence's sufficiency and proactively rejecting insufficient evidence, we propose FFA. Formally, FFA is defined as the frequency with which the model adopts truly insufficient evidence, which can be computed by
    \[
     \text{Frequency of False Accept}=\frac{N_\text{accepted \& insufficient}^*}{N_\text{accepted evidence}},
    \]
    where $N_\text{accepted evidence}$ is the number of pieces of visual evidence adopted into a reasoning chain, while $N_\text{accepted \& insufficient}^*$ is the number of pieces of evidence that are evaluated as \textit{INSUFFICIENT} by the aforementioned Oracle judge.
    A lower FFA indicates that the model adopts reliable evidence more frequently and better resists the challenge of Evidence Insufficiency. The detailed prompt for computing FFA is provided in Appendix~\ref{app: prompts} (Figure~\ref{fig:ffa prompt}).

\noindent   \textbf{$\bullet$~Cumulative Hallucination Risk (CHR):} To test a model's ability to control the risk of illusion in multi-step long-chain reasoning, we propose CHR. Formally, CHR is defined as the proportion of reasoning chains containing at least one hallucinated step, which can be computed by 
    \[
    \text{Cumulative Hallucination Risk}=\frac{N_\text{hallucinated chain}^*}{N_\text{chain}},
    \]
    where $N_\text{chain}$ is the number of reasoning chains (i.e., the number of questions on a VQA benchmark), while $N_\text{hallucinated chain}^*$ is the number of reasoning chains that contain at least one step evaluated as hallucinated by the Oracle judge.
    A lower CHR indicates that the model better resists the risk of hallucination across the reasoning process. The detailed prompt for computing CHR is provided in Appendix~\ref{app: prompts} (Figure~\ref{fig:chr prompt}).

 \noindent   \textbf{$\bullet$~Step Rejection Precision (SRP):} RSV cautiously rejects a pending step for regeneration should it be visually ungroundable. To quantify the precision of RSV's step verification, we measure the proportion of steps rejected by RSV that are deemed truly hallucinated by the Oracle judge. Formally, SRP is calculated by:
    \[
    \text{Step Rejection Precision}=\frac{N_\text{rejected \& hallucinated step}^*}{N_\text{rejected step}},
    \]
    where $N_\text{rejected step}$ is the number of rejected steps, while $N_\text{rejected \& hallucinated step}^*$ counts the steps that are rejected by RSV and are evaluated as truly hallucinated by the Oracle judge.

 \noindent   \textbf{$\bullet$~Oracle Intersection over Union (IoU):} To quantify the precision of our IEE's \textit{Actionable Acquisition} in capturing truly salient visual evidence, we measure the spatial overlap between the IEE-acquired evidence, $R^{(m)}_t$, and the ``truly salient'' region identified by the Oracle judge, $R^{*}_t$. Formally, this is calculated by:
    \begin{equation}
        \text{IoU}^{(m)}_t = \frac{| R^{(m)}_t \cap R^{*}_t |}{| R^{(m)}_t \cup R^{*}_t |}.
    \end{equation}
    A high IoU confirms that SAVE-CoT overcomes \textit{Retrieval Failure} by accurately converging on the visual details required for the current reasoning step.

 \noindent   \textbf{$\bullet$~Hallucination Rate (HR):} HR is defined as the percentage of generated reasoning steps that are judged as hallucinated by the external Oracle judge. Formally, HR is computed by:
        \[
        \text{Hallucination Rate} = \frac{N_{\text{hallucinated step}}^*}{N_{\text{step}}},
    \]
    where $N_{\text{hallucinated step}}^*$ is the number of steps deemed hallucinated by the Oracle judge. 
        Unlike the internal Rejection Rate, which reports the rejection frequency of RSV, HR serves as an {objective, post-hoc metric} to indicate the reliability of the generated reasoning steps. A lower HR indicates the eventually generated chain contains fewer hallucinations.

\paragraph{\textbf{3. Component Dynamics Statistics.}}
We define the following statistics to quantify the activity of our \textit{evaluate-acquire-bind} loop. 
\begin{enumerate}[label=(\arabic*), topsep=0.5mm, partopsep=0pt, itemsep=0pt, leftmargin=10pt]
    \item \textbf{Trigger Rate (Trig.):} Trig. is defined as the proportion of steps where the initial Certificate is deemed \textit{INSUFFICIENT} by the IEE component ($N_{\text{initially insufficient}}$) out of the total steps ($N_{\text{step}}$):
    \begin{equation}
        \text{Trigger Rate} = \frac{N_{\text{initially insufficient}}}{N_{\text{step}}}.
    \end{equation}
    A high trigger rate indicates that the initial retrieval is often inadequate, necessitating IEE's active evidence refinement.

    \item \textbf{Rejection Rate (Rej.):} To quantify the {intervention intensity} of our framework, we calculate the proportion of pending steps that are deemed \textit{INSUFFICIENT} and rejected by the {internal} RSV component:
    \begin{equation}
        \text{Rejection Rate} = \frac{N_{\text{rejected step}}}{N_{\text{step}}}.
    \end{equation}
    A higher rejection rate indicates that the RSV gatekeeper is {actively functioning} to intercept potential hallucinations before they pollute the context.

    \item \textbf{Recovery Rate:} This measures the constructiveness of the RSV's step verification failure. It is defined as the proportion of rejected steps that are then regenerated and successfully verified by RSV after the \textit{Backtrack-and-Reflect} mechanism is triggered:
    \begin{equation}
        \text{Recovery Rate} = \frac{N_{\text{rejected \& recovered}}}{N_{\text{rejected step}}}.
    \end{equation}
    High recovery implies that the failure feedback effectively guides the model back to a valid reasoning path.
\end{enumerate}

\begin{figure*}[h!]
    \centering
    \includegraphics[width=0.8\textwidth]{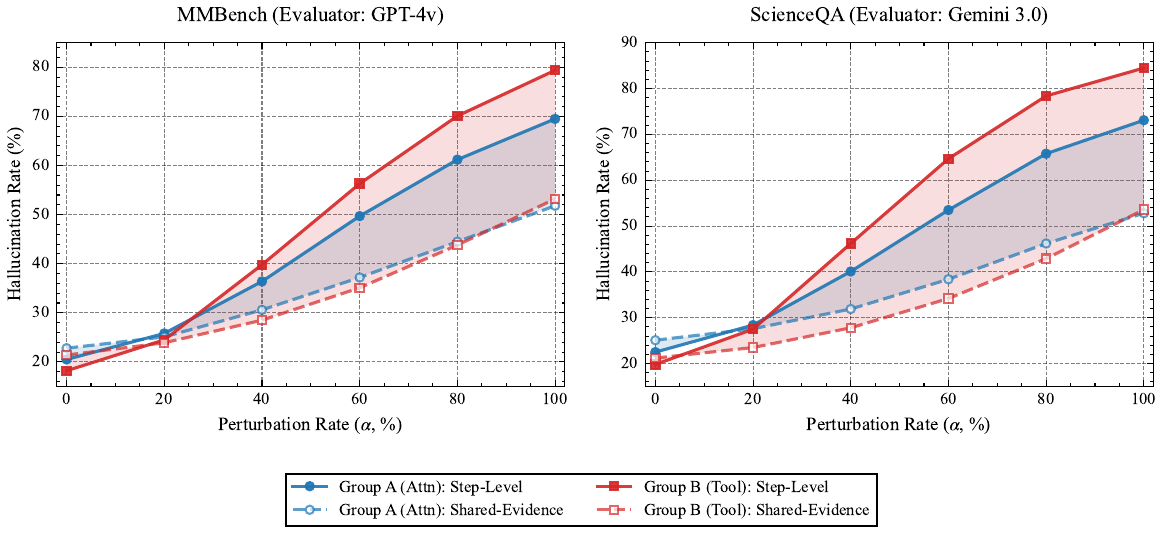}
    
    \caption{
        \textbf{Noise Sensitivity Analysis: Stepwise vs. Shared-Evidence Binding.} 
        We visualize the Hallucination Rate (HR) under varying noise intensities ($\gamma$) on MMBench (Left) and ScienceQA (Right). 
        The solid lines represent \textit{Stepwise Binding} (e.g., I-MCoT, Naive Integration), while dashed lines represent their \textit{Shared-Evidence} counterparts. 
        The \textbf{shaded areas} highlight the performance gap: as noise increases, Stepwise methods suffer from a significantly sharper rise in hallucinations compared to Shared-Evidence methods. 
        This empirically validates the \textit{Evidence Insufficiency} challenge---the stepwise binding can blindly foster the conveyance of noisy evidence into deep Transformer layers, amplifying hallucinated reasoning in turn.
    }
    \label{fig:noise_sensitivity}
    
\end{figure*}

\section{Empirical Motivations}
\label{app:challenge validation}

\subsection{Challenge Validation: Evidence Insufficiency}
\label{app:noise_analysis}

In Section~\ref{sec:intro}, we highlight a critical challenge of {Evidence Insufficiency} when integrating I-MCoT and T-UCoT:
the evidence acquired by advanced tools might remain insufficient. Critically, as analyzed in recent research~\cite{visualthoughts}, the tight stepwise binding conveys visual information to a VLM's deeper reasoning layers, enlarging its influences on the final answer. Therefore, intuitively, should the conveyed information be noisy, the risk of hallucinated reasoning could be conversely amplified by such a tight binding structure.

To rigorously validate this intuition, we conduct a controlled \textit{Noise Sensitivity Analysis}. Specifically, we compare the robustness of \textit{shared-evidence binding} versus \textit{step-level binding} when controlled yet identical noisy information is introduced. In the variant of shared-evidence binding, the acquired visual evidence is treated as supplementary input context and shared by all the reasoning steps.

\paragraph{\textbf{Experimental Setup.}}
We simulate insufficient evidence/noisy information by manually injecting controlled noise via \textit{Evidence Perturbation}. Depending on the form of visual evidence, we apply different noise injection strategies with a controllable intensity $\gamma \in [0\%, 100\%]$:
\begin{itemize}[topsep=0.5mm, partopsep=0pt, itemsep=0pt, leftmargin=10pt]
    \item {Token Masking (for Attention-based):} For evidence in the form of visual tokens or patches (e.g., I-MCoT), we randomly replace a proportion $\gamma$ of the acquired tokens with content-free padding tokens.
    \item {Gaussian Noise (for Tool-based):} For evidence in the form of sub-images (e.g., T-UCoT), we apply Gaussian noise to the retrieved regions with intensity $\gamma$.
\end{itemize}

\paragraph{\textbf{Evaluation Metric.}} We quantify robustness using the {Hallucination Rate (HR)}, defined as the percentage of generated reasoning steps that cannot supported by the visual context (detailed in Appendix~\ref{app:metrics}). To ensure reliable evaluation, we employ state-of-the-art VLMs (GPT-4v and Gemini 3.0 Pro Preview) as objective judges. A judge takes the VQA question and the variant-generated steps as input to determine if each step is fully grounded.

\paragraph{\textbf{Comparison Groups.}} We contrast two paradigms. Crucially, to ensure the binding strategy is the sole variable, the shared-evidence variants in each group do not perform independent evidence retrieval but {reuse the exact evidence} acquired by their stepwise counterparts:
\begin{itemize}[topsep=0.5mm, partopsep=0pt, itemsep=0pt, leftmargin=10pt]
    \item {Group A (Attention-based):} 
    (a1) {ICoT}~\cite{icot} utilizes stepwise binding, providing the most attended visual tokens as evidence for each step. 
    (a2) {Shared-Evidence Attn} is constructed by aggregating all evidence acquired by (a1) and injecting it strictly at the turn level, i.e., before all steps (a shared-evidence instantiation), ensuring identical information input.
    \item {Group B (Tool-based):} 
    (b1) {Naive Integration} adapts ICoT by replacing attention selection with tool-use acquisition. Specifically, it uses the Segment Anything Model (SAM) to acquire evidence for each step from the image based on the step content.
    (b2) {Shared-Evidence Tool} references the exact evidence acquired by (b1) and injects it at the turn level.
\end{itemize}

\paragraph{\textbf{Experimental Setup}}
We randomly sample 500 instances from each of MMBench (perception-intensive) and ScienceQA (reasoning-intensive). To assess the HR of the generated reasoning steps, we employ GPT-4v as the evaluator for MMBench and Gemini 3.0 Pro Preview for ScienceQA. All experiments are conducted using the Qwen2.5-VL-32B backbone in a 0-shot setting.

The results are visualized in Figure~\ref{fig:noise_sensitivity}, from which we derive two critical insights:

\noindent \textbf{(1) Amplification of Noise.} We observe that while stepwise methods ((a1) and (b1)) start with a performance advantage at low noise levels ($\gamma \approx 0\%$), their Hallucination Rate rises much more steeply than the 
shared-evidence (i.e., turn-level) controls as perturbation increases. Notably, for Group B, the HR of Naive Integration surpasses its shared-evidence control at $\gamma \approx 20\%$, confirming that deep integration of noisy tool outputs is detrimental.

\noindent \textbf{(2) Challenge Validation.} The results strongly validate the Evidence Insufficiency challenge: the tight step-evidence binding structure could amplify the hallucination risk when the evidence sufficiency fails to be ensured.

\begin{table*}[h]
\centering

\setlength{\tabcolsep}{1mm}
\begin{tabular}{lcccc}
\toprule
\multirow{2}{*}{Variant} & \multicolumn{2}{c}{InternVL3.5-8B} & \multicolumn{2}{c}{Janus-Pro-7B} \\ \cmidrule(lr){2-3} \cmidrule(lr){4-5} 
 & ScienceQA & MMBench & ScienceQA & MMBench \\ \midrule
ICoT (Attn) & 18.4 & 13.5 & 33.8 & 27.5 \\
Naive Integration (Tool-Use) & 17.6 & 11.9 & 29.1 & 24.3 \\ \midrule
\rowcolor{gray!10} \textbf{Oracle-Evidence} & \textbf{8.3} & \textbf{6.9} & \textbf{12.9} & \textbf{8.7} \\ \bottomrule
\end{tabular}

    \small
    \caption{Hallucination Rate (HR) Comparison (\%). We compare standard acquisition methods with an Oracle-Evidence upper bound. Note that Naive Integration only moderately reduces HR compared to ICoT, and a distinct non-zero HR persists even in the Oracle variant, validating the intrinsic Step Hallucination challenge.}
\label{tab:oracle_hr_analysis}
\end{table*}

\subsection{Challenge Validation: Step Hallucination}
\label{app:step_hallucination_validation}

In Section~\ref{sec:intro}, we identify \textbf{Step Hallucination} as a critical integration challenge: due to the probabilistic nature of VLMs, the model may generate a hallucinated reasoning step even if high-quality visual evidence is available. This implies that simply coupling tight binding structure with advanced evidence acquisition is insufficient to limit the risk of hallucinations.

To validate this, we evaluate the Hallucination Rate (HR) of reasoning steps generated by a VLM when evidence of varying quality is introduced (via stepwise binding). Notably, to establish an upper bound, we introduce an ideal ``Oracle'' baseline, where the ideal Oracle evidence is accessible.

\paragraph{\textbf{Experimental Design}}
We compare HR across three variants. All employ the stepwise binding structure but differ in evidence acquisition:
\begin{itemize}[topsep=0.5mm, partopsep=0pt, itemsep=0pt, leftmargin=10pt]
    \item \textbf{Variant 1: ICoT (Attention-based).} This variant uses a heuristic attention-based strategy, retrieving the Top-K most attended visual patches to support the current step. This represents a baseline with noisy evidence.
    \item \textbf{Variant 2: Naive Integration (Tool-Use).} This variant integrates stepwise binding with tool-based acquisition. Specifically, it uses SAM~\cite{sam} to actively acquire evidence conditioned on each step's content. This represents a stronger baseline with actionable evidence.
    \item \textbf{Variant 3: Oracle-Evidence (Upper Bound).} This variant simulates an ideal retrieval scenario. After the backbone generates a step $s_t$, we employ a SOTA VLM proxy (Gemini 3.0 Pro Preview) as an Oracle to extract the \textit{most supportive} visual region for $s_t$. This evidence is then tightly bound to the reasoning chain.
\end{itemize}

\paragraph{\textbf{Setup}} We conduct experiments on ScienceQA and MMBench using {InternVL3.5-8B} and {Janus-Pro-7B}. The metric is Hallucination Rate (HR), as defined in Appendix~\ref{app:metrics}.

\paragraph{\textbf{Results and Analysis}}
The results are summarized in Table~\ref{tab:oracle_hr_analysis}, from which we pinpoint two critical observations:

\textbf{1. Better Acquisition Reduces Hallucination.} 
As the reliability of visual evidence improves (Variant 1 $\rightarrow$ 2 $\rightarrow$ 3), the frequency of hallucinated steps consistently decreases. This empirically justifies our motivation to replace I-MCoT's heuristic strategies with the actionable tool-based acquisition found in T-UCoT.

\textbf{2. The ``Hallucination Floor'' Persists.} 
However, even when ideal Oracle evidence is accessible (Variant 3), the model still struggles to ensure reliable reasoning (e.g., HR $= 12.9\%$ on ScienceQA with Janus-Pro-7B). This indicates that simply improving the quality of evidence fails to effectively bound the risk of hallucination.

In Appendix~\ref{app:verify_prop2}, we further observe that the Cumulative Hallucination Risk (CHR) escalates rapidly as the chain-of-thought lengthens, even with Oracle support.
These results confirm that focusing solely on visual evidence acquisition is insufficient for reliable visual reasoning. This necessitates the introduction of the RSV component, which explicitly examines and enforces the validity of each pending step to intercept intrinsic hallucinations.

\begin{figure*}[h!]
    \centering
    \includegraphics[width=0.95\linewidth]{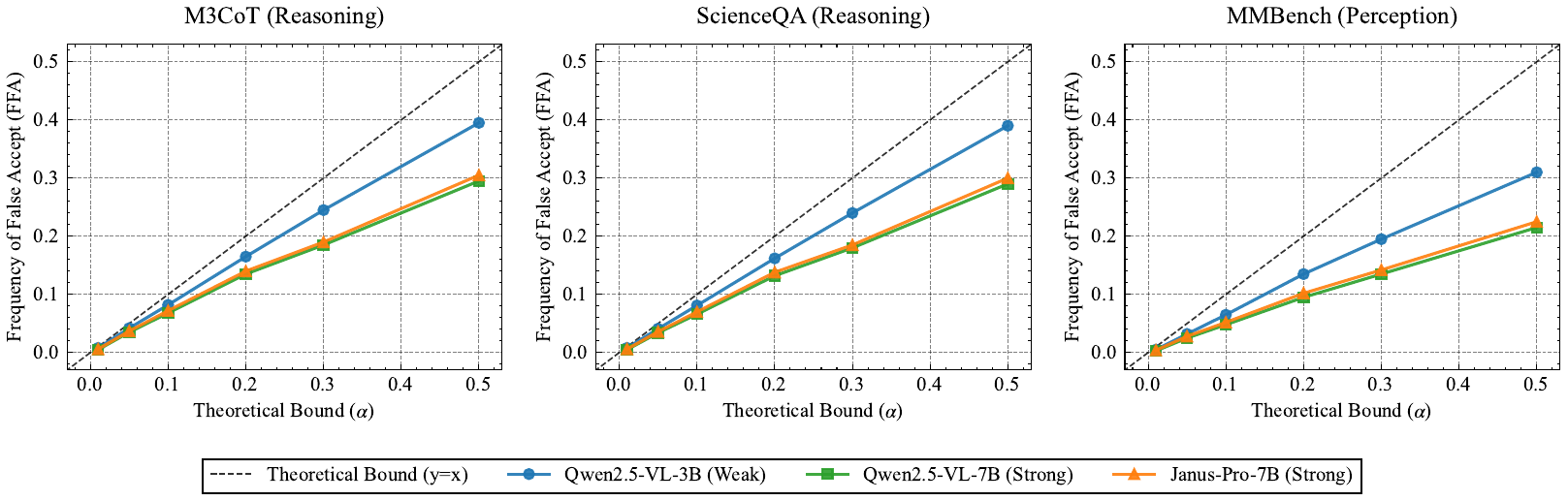}
    \caption{{Verification of Proposition~\ref{prop:guaranteed_sufficiency} across Model Scales and Benchmarks.} 
    We plot the FFA ($y$-axis) against the Theoretical Bound $\alpha$ ($x$-axis). The dashed diagonal line ($y=x$) represents the strict theoretical limit.
    {All curves strictly lie below the diagonal}, validating the proposition universally.
    We observe a significant ``Safety Margin'' (the vertical distance between the curve and the diagonal), which becomes more pronounced in stronger models (7B) and perception-intensive tasks (MMBench), indicating that SAVE-CoT remains conservative and reliable even at looser theoretical thresholds.}
    \label{fig:prop1_verification}
\end{figure*}

\section{Empirical Effectiveness Verification: Proposition~\ref{prop:guaranteed_sufficiency}}
\label{app:prop1_verification}

Proposition~\ref{prop:guaranteed_sufficiency} serves as a theoretical guarantee of IEE's efficacy in bounding the risk of mistakenly accepting a piece of insufficient evidence.
However, its empirical effectiveness still demands verification. In this section, we propose two critical questions to examine this: 

\noindent \textbf{1)} Does this theoretical bound $\alpha$ hold consistently even in extreme cases (e.g., where the adopted VLM evaluator is of weak capabilities)? 

\noindent \textbf{2)} How tight is the empirical risk compared to the theoretical worst-case bound across a wide range of strictness levels $\alpha$?

\paragraph{Experimental Configuration}
We expand the evaluation to three VLM backbones: {Qwen2.5-VL-3B} (Small/Weak), {Qwen2.5-VL-7B}, and {Janus-Pro-7B}. We adopt {M3CoT}, {ScienceQA} (SQA), and {MMBench} (MMB) for evaluation, where we report FFA (Appendix~\ref{app:metrics})---the empirical False Accept Rate---across six theoretical bounds $\alpha \in \{0.01, 0.05, 0.10, 0.20, 0.30, 0.50\}$.

To test SAVE-CoT's ability in resisting noisy evidence, we focus on the cases where evidence is truly insufficient. To this end, we construct a large-scale $H_0$ (Insufficient) dataset containing 1,500 samples ({500 samples per benchmark}). Each sample is comprised of three elements: a VQA question, a reasoning step, and its specific visual evidence. Notably, the evidence is evaluated as \textit{INSUFFICIENT} by the Oracle proxy (i.e., Gemini 3.0 Pro Preview).

\paragraph{\textbf{Results and Analysis}} Figure~\ref{fig:prop1_verification} reports the SAVE-CoT's FFA under varying $\alpha$, from which we identify the following critical insights:

\noindent \textbf{1) Universal Validity and Statistical Robustness.} The condition {FFA $\le \alpha$} holds consistently across all 54 experimental configurations (3 backbones $\times$ 3 benchmarks $\times$ 6 $\alpha$ levels). 
With a substantial sample size ($N=500$ per benchmark), the standard error remains negligible ($\sim 0.4\%$) even at the most stringent threshold ($\alpha=0.01$). This tight statistical bound confirms that the curves of empirical risks (FFA) lie beneath the theoretical diagonal due to the reliable safety margin provided by IEE's theoretical guarantee.

\noindent \textbf{2) The ``Safety Margin'' Effect.} We observe a distinct non-linear trend as the bound relaxes ($\alpha \to 0.50$). For strong models (7B) on perception-heavy tasks (MMBench), FFA saturates well below the theoretical allowance (e.g., at $\alpha=0.50$, FFA is only $0.215$). This confirms that while Proposition~\ref{prop:guaranteed_sufficiency} provides a worst-case guarantee, capable VLMs inherently filter bad evidence (yielding low $S_C$) even when the statistical threshold $A$ is loose.

\noindent \textbf{3) Capability \& Task Dependence.} Weaker models (3B) operate closer to the theoretical limit than 7B models, particularly on reasoning-intensive tasks like M3CoT and ScienceQA (e.g., at $\alpha=0.30$, FAR of the 3B model reaches $\sim0.245$). However, even the 3B model maintains a visible safety margin, highlighting that SAVE-CoT's rigorous SPRT formulation provides a robust safety net regardless of model scale.

\begin{table*}[t]
    \centering
    \small
    
    \setlength{\tabcolsep}{1mm}
    \begin{tabular}{c|cc|c}
        \toprule
        Retry Limit ($K$) & CHR (Empirical Risk $\hat{R}_{\text{SAVE}}$) & {Theoretical Bound} (Equation~\ref{eq:prop2}) & Acc. (Table~\ref{tab:sensitivity_retry}) \\
        \midrule
        $K=0$ & 39.4\% & 90.6\% & 53.5\% \\
        $K=1$ & 30.5\% & 33.1\% & 58.2\% \\
        $K=2$ & 21.9\% & 22.8\% & 58.6\% \\
        $K=3$ & \textbf{18.7\%} & \textbf{20.9\%} & 58.7\% \\
        $K=4$ & 18.6\% & 20.6\% & 58.6\% \\
        $K=5$ & 18.3\% & 20.5\% & 58.5\% \\
        \bottomrule
    \end{tabular}

    \small
    \caption{Comparisons of CHR (Empirical Risk) against the Theoretical Bound under different retry limits $K$. The gray column references the accuracy trend from Section~\ref{sec:sensitivity_retry}.}
    \label{tab:prop2_risk_bound}
\end{table*}

\begin{table*}[t]
    \centering
    \small
    
    \setlength{\tabcolsep}{1mm}
    \begin{tabular}{c|cc|c}
        \toprule
        \multirow{2}{*}{Retry Limit ($K$)} & \multicolumn{2}{c|}{\textbf{Bound Component Decomposition}} & \multirow{2}{*}{Total Bound} \\
         & \textbf{Leakage Term} ($T\delta$) & \textbf{Suppression Term} ($T(1{-}\delta)\epsilon^{K+1}$) & \\
        \midrule
        $K=0$ & 20.5\% & 70.1\% & 90.6\% \\
        $K=1$ & 20.5\% & 12.6\% & 33.1\% \\
        $K=2$ & 20.5\% & 2.3\% & 22.8\% \\
        $K=3$ & 20.5\% & \textbf{0.4\%} & 20.9\% \\
        \bottomrule
    \end{tabular}

    \small
    \caption{{Decomposition of the Theoretical Bound.} The rapid saturation is explained by the vanishing \textit{Suppressed Generation Error}. At $K \ge 3$, the risk is dominated by \textit{Verifier Leakage}.}
    \label{tab:prop2_decomposition}
\end{table*}

\begin{table*}[t]
    \centering
    \small
    
    \setlength{\tabcolsep}{1mm}
    \begin{tabular}{l|c|cccc}
        \toprule
        Method & Type & $T \in [1, 2]$ & $T \in [3, 4]$ & $T \in [5, 6]$ & $T \ge 7$ \\
        \midrule
        \multicolumn{2}{l|}{\textit{Avg. Length ($\bar{T}$)}} & \textit{1.8} & \textit{3.6} & \textit{5.5} & \textit{7.8} \\
        \midrule
        AIM-CoT & I-MCoT & 15.4\% & 30.2\% & 48.5\% & 62.1\% \\
        SKETCHPAD & T-UCoT & 20.5\% & 42.1\% & 61.8\% & 78.4\% \\
        SRICE & T-UCoT & 18.2\% & 38.5\% & 59.3\% & 75.6\% \\
        \midrule
        \rowcolor{gray!10} \textbf{Oracle-Evidence} & \textbf{Oracle} & \textbf{5.2\%} & \textbf{19.5\%} & \textbf{38.7\%} & \textbf{58.3\%} \\
        \midrule
        \textbf{SAVE-CoT} ($K=3$) & \textbf{Ours} & \textbf{7.9\%} & \textbf{16.8\%} & \textbf{26.1\%} & \textbf{37.5\%} \\
        \bottomrule
    \end{tabular}

    \small
    \caption{Risk Scaling vs. Chain Length ($T$). We compare SAVE-CoT against leading baselines and the Oracle-Evidence variant. While Oracle-Evidence starts with low risk due to perfect grounding, it degrades rapidly in long chains, proving that evidence quality alone struggles to suppress Cumulative Hallucination Risks in long-chain reasoning. In contrast, SAVE-CoT maintains a robust, linear risk profile via RSV.}
    \label{tab:prop2_linearity}
\end{table*}

\section{Empirical Effectiveness Verification: Proposition~\ref{prop:bounded_error_propagation}}
\label{app:verify_prop2}

Proposition~\ref{prop:bounded_error_propagation} provides a theoretical guarantee that RSV bounds the Cumulative Hallucination Risk (CHR). However, its empirical effectiveness still demands verification. In this section, we provide an empirical verification to confirm that: 

\noindent \textbf{1)} The empirical risk (CHR) is indeed strictly bounded by Equation~\ref{eq:prop2};

\noindent \textbf{2)} As the chain lengthens ($T \uparrow$), RSV constrains cumulative risk to scale linearly and significantly outperforms the baselines;

\noindent \textbf{3)} As the retry budget $K$ increases, the saturation of accuracy improvement observed in Section~\ref{sec:sensitivity_retry} is mathematically driven by the exponential decay of the suppression term.

\paragraph{Experimental Setup.}
We adopt {ScienceQA} benchmark with {Janus-Pro-7B} backbone for evaluation. We estimate the population parameters from the data as $\hat{\epsilon}_{\text{gen}} \approx 0.18$ (per-attempt error) and $\hat{\delta} \approx 0.05$ (leakage), with an average chain length $\bar{T} \approx 4.1$.

\subsection{Experiment~1: Empirical Effectiveness of Risk Bound}

To verify the effectiveness of Proposition~\ref{prop:bounded_error_propagation}, we directly compare the empirical chain risk (CHR) against the theoretical bound (calculated by Equation~\ref{eq:prop2}). 
To ensure generality, experiments are built on varying Backtrack Retry Limits $K \in \{0, \dots, 5\}$.

As shown in Table~\ref{tab:prop2_risk_bound}, the empirical risk consistently respects the theoretical upper bound, demonstrating the empirical validity of RSV's property. Furthermore, we observe the ``exponential suppression'' effect: the risk drops significantly from $K=0$ (39.4\%) to $K=1$ (30.5\%) and $K=2$ (21.9\%). This confirms that the majority of hallucinations are transient errors effectively corrected by the first few reflective retries.

\subsection{Experiment~2: Scaling Behavior of CHR as Chain Lengthens}
Finally, we analyze the scaling behavior of CHR with respect to chain length. We compare SAVE-CoT against three representative baselines (AIM-CoT, SKETCHPAD, SRICE) and an {Oracle-Evidence} variant, which adopts the Oracle visual evidence with tight stepwise binding (introduced in Appendix~\ref{app:step_hallucination_validation}). Table~\ref{tab:prop2_linearity} reports the results, from which we draw three critical insights:

\textbf{1) Acquisition Does Not Bound Risk Scaling.}
Standard baselines (e.g., SRICE, SKETCHPAD) suffer from rapid error accumulation, reaching near-certain failure ($>75\%$) for long chains ($T \ge 7$). This confirms that without verification, the risk scales intensively.

\textbf{2) The Failure of Ideal Evidence.}
Crucially, the {Oracle-Evidence} variant exhibits a distinct failure pattern. In short chains ($T \in [1,2]$), it achieves a low CHR ($5.2\%$), validating that the reliable evidence effectively grounds shallow reasoning. However, as the chain lengthens ($T \ge 7$), its performance degrades sharply, eventually surging to $58.3\%$. 
This confirms the challenge of Step Hallucination: even with ideal visual grounding, the hallucination risk accumulates unchecked, leading to reasoning drift in complex scenarios.

\textbf{3) RSV Enforces Linear Stability.}
In stark contrast, SAVE-CoT exhibits a much flatter, linear growth trajectory ($\sim 37.5\%$ at $T \ge 7$), significantly outperforming the Oracle variant by over $20\%$. This confirms that RSV effectively alters the error dynamics: by actively pruning hallucinated steps, it ensures that chain reliability is governed only by the small verifier leakage $\delta$, rather than the generator's inherent hallucination rate.

\subsection{Experiment~3: Mechanism of Saturation.}

In Section~\ref{sec:sensitivity_retry}, we observe that the accuracy improvement saturates as $K$ increases (e.g., $K=3$). To explain this, we decompose the theoretical bound (i.e., $T \cdot \delta+
T \cdot (1-\delta) \cdot \epsilon_{\mathrm{gen}}^{K+1}$) into its two components.

Table~\ref{tab:prop2_decomposition} reports the experimental results, from which we identify the following insights. The \textit{Suppression Term} ($\propto \epsilon_{\text{gen}}^{K+1}$) decays exponentially, becoming negligible ($\sim 0.4\%$) at $K=3$. Conversely, the \textit{Leakage Term} ($T\delta$) remains constant ($\sim 20.5\%$) regardless of retries. This proves that at $K \ge 3$, the system hits a ``reliability floor'' dictated by the strictness of the RSV gate ($\delta$) rather than the generator's capability. This closely aligns with the accuracy plateau observed in Table~\ref{tab:sensitivity_retry}.

\section{Hyper-parameter Sensitivity Analysis}
\label{app:hyper-parameters-analysis}

In this section, we comprehensively analyze the sensitivity of main parameters in SAVE-CoT, including BaseStore capacity $M$, IEE false accept rate $\alpha$, IEE action budget $B$, RSV retry limit $K$, and Evaluator capability in IEE.

\subsection{Analysis of BaseStore Capacity $M$}
\label{app:sensitivity_M}

The BaseStore Capacity ($M$) controls the number of initial EvidenceUnits in BaseStore. Intuitively, $M$ presents a fundamental trade-off: a small $M$ could risk evidence scarcity and miss key visual details, while a large $M$ might introduce irrelevant noise. To evaluate the robustness of SAVE-CoT against these extremes, we compare it with the \textit{Naive Integration} baseline (which employs SAM to acquire evidence and adopts the tight stepwise binding, as introduced in Appendix~\ref{app:noise_analysis}) by varying $M \in \{4, 8, ..., 64\}$ on MMBench. The results are detailed in Table~\ref{tab:sensitivity_M}.

\paragraph{Robustness against Evidence Extremes.}
The comparison reveals a stark contrast in stability. The baseline exhibits a brittle, inverted-U performance curve: its accuracy drops significantly under both scarcity ($82.0\%$ at $M=4$) and extreme noise ($81.9\%$ at $M=64$). In contrast, SAVE-CoT demonstrates exceptional robustness, maintaining high performance ($\ge 90.0\%$) across the entire spectrum. This confirms that our framework effectively decouples reasoning performance from initialization quality. Specifically, at $M=64$, SAVE-CoT outperforms the baseline by a large margin ($\sim8.6\%$), proving that the IEE module successfully acts as a filter, preventing dense noise from propagating into the reasoning chain.

\paragraph{Adaptive Compensation Mechanism.}
Our analysis of the \textit{Trigger Rate} (Trig.) provides insight into the internal dynamics behind this robustness. At the scarce setting ($M=4$), the Trigger Rate surges to $78.4\%$. This indicates that the system correctly identifies the paucity of initial evidence and actively compensates by triggering tool invocations to acquire missing details. This validates that SAVE-CoT does not strictly rely on a perfect initialization, as it can dynamically refine a poor initial Certificate through its evaluate-acquire loop.

\paragraph{Latency-Coverage Trade-off.}
Regarding inference efficiency, we observe that latency does not scale monotonically with $M$. Instead, it follows a convex pattern. At low capacity ($M=4$), latency is paradoxically high ($11.5$s) because the scarcity forces the system to perform frequent tool refinements. Increasing $M$ to 16 reduces the need for refinement (Trig. drops to $62.0\%$), lowering total latency to $10.4$s. However, pushing $M$ beyond 32 re-introduces latency due to the overhead of processing massive visual tokens. Thus, $M=16$ represents the optimal balance, providing sufficient initial coverage to minimize refinement costs without incurring excessive encoding overhead.

\begin{table}[h]
    \centering
    \small
    
    \setlength{\tabcolsep}{1mm}
    
        \begin{tabular}{l|c|ccc}
        \toprule
        \multirow{2}{*}{\textbf{Capacity ($M$)}} & \textbf{Naive Integ.} & \multicolumn{3}{c}{\textbf{SAVE-CoT (Ours)}} \\
         & Acc. (\%) & Acc. (\%) & Trig. $\downarrow$ & Lat. (s) \\
        \midrule
        $M=4$ (Scarcity) & 82.0 & 90.0 & 78.4\% & 11.5 \\
        $M=8$ & 82.5 & 90.4 & 69.5\% & 10.9 \\
        \rowcolor{gray!15} $M=16$ (Default) & \textbf{83.2} & \textbf{90.9} & 62.0\% & \textbf{10.4} \\
        $M=32$ & 82.8 & 90.7 & 55.1\% & 11.3 \\
        $M=64$ (Noise) & 81.9 & 90.5 & \textbf{48.8\%} & 12.0 \\
        \bottomrule
        \end{tabular}

    \small
    \caption{
        Impact of BaseStore Capacity ($M$) on Robustness and Efficiency. 
        Evaluated on MMBench with InternVL3.5-8B. 
        While the baseline suffers from performance collapse at extremes (scarcity at $M=4$ or noise at $M=64$), SAVE-CoT maintains consistent superiority.
        $M=16$ achieves the optimal latency trade-off.
    }
    \label{tab:sensitivity_M}
\end{table}

\subsection{Analysis of Action Budget $B$}
\label{app:sensitivity_B}

The Action Budget ($B$) governs the maximum number of tool-based evidence refinements in IEE. This parameter introduces a trade-off between evidence sufficiency (performance) and inference latency (efficiency). To determine the optimal configuration, we analyze the impact of varying $B \in \{0, 1, \dots, 4\}$ on ScienceQA and MMBench datasets, using Janus-Pro-7B. The results are summarized in Table~\ref{tab:sensitivity_B}, from which we obtain three insights:

\paragraph{Performance-Efficiency Trade-off.} 
As expected, increasing $B$ from 0 to 3 yields consistent performance gains across both benchmarks. Specifically, on ScienceQA, accuracy improves steadily from 57.0\% to 58.7\%, highlighting the vital role of active refinement in mitigating \textit{Evidence Insufficiency}. However, we observe a performance saturation phenomenon: gains become marginal beyond $B=3$. This indicates that a budget of 3 is sufficient to resolve the majority of ambiguous cases, suggesting that $B=3$ represents the optimal balance between model performance and computational efficiency.

\paragraph{Hyperparameter Robustness.} 
Furthermore, SAVE-CoT demonstrates strong robustness to the choice of $B$. The performance remains highly competitive and stable for any $B \geq 2$, with accuracy fluctuations restricted to a narrow margin ($<0.6\%$). This stability confirms that our framework is insensitive to precise parameter tuning, facilitating reliable deployment with a general-purpose budget across diverse multimodal tasks.

\paragraph{Sub-linear Latency Growth.} 
A key finding is the behavior of inference latency. While the theoretical worst-case time complexity scales linearly with $B$, the empirical average latency exhibits sub-linear growth. For instance, increasing $B$ from 1 to 3 on ScienceQA improves accuracy by +1.3\% with only a marginal latency increase ($\sim$2.7s), rather than a threefold jump. This confirms the efficacy of our IEE module design: the system effectively utilizes the \textit{SUFFICIENT} verdict as an early-exit mechanism, dynamically terminating the refinement loop for easier instances rather than exhausting the budget blindly.

\begin{table}[t]
    \centering
    \small
    
    \setlength{\tabcolsep}{1mm}
    
        \begin{tabular}{l|cc|cc}
        \toprule
        \multirow{2}{*}{\textbf{Budget ($B$)}} & \multicolumn{2}{c|}{\textbf{ScienceQA (Reas.)}} & \multicolumn{2}{c}{\textbf{MMBench (Perc.)}} \\
         & Acc. (\%) & Lat. (s) & Acc. (\%) & Lat. (s) \\
        \midrule
        $B=0$  & 57.0 & 7.2 & 79.0 & 5.1 \\
        $B=1$ & 57.4 & 9.8 & 80.5 & 6.4 \\
        $B=2$ & 58.1 & 11.3 & 81.0 & 6.8 \\
        \rowcolor{gray!15} $B=3$ (Default) & \textbf{58.7} & 12.5 & \textbf{81.3} & 7.0 \\
        $B=4$ & 58.7 & 12.8 & 81.2 & 7.2 \\
        \bottomrule
        \end{tabular}

    \small
    \caption{
        Impact of Action Budget ($B$) on Performance and Latency. 
        Evaluated using Janus-Pro-7B in the 0-shot setting.
        We observe that performance saturates at $B=3$, which offers the optimal trade-off between accuracy gains and manageable latency overhead.
        Gray indicates the adopted default setting.
    }
    \label{tab:sensitivity_B}
\end{table}

\begin{table}[t]
\centering
\small

\setlength{\tabcolsep}{1mm} 

\begin{tabular}{l|cc|cc|cc}
\toprule
\multirow{2}{*}{{$\alpha$}} & \multicolumn{2}{c|}{{Efficiency Dynamics}} & \multicolumn{2}{c|}{{Evidence Quality}} & \multicolumn{2}{c}{{Reasoning Faithfulness}} \\
 & Lat. (s) & Trig. Rate & {FFA} $\downarrow$ & Limit ($\le \alpha$) & {HR} $\downarrow$ & {CGS} $\uparrow$ \\
\midrule
$\alpha = 0.01$ & 14.5 & 74.8\% & \textbf{0.6\%} & \checkmark & \textbf{13.1\%} & \textbf{86.0\%} \\
$\alpha = 0.05$ & 13.1 & 71.5\% & 4.1\% & \checkmark & 14.0\% & 82.2\% \\
\rowcolor{gray!15} $\alpha = 0.10$ & \textbf{12.5} & 67.7\% & 7.0\% & \checkmark & 14.5\% & 81.3\% \\
$\alpha = 0.20$ & 11.8 & 65.1\% & 13.5\% & \checkmark & 16.2\% & 78.4\% \\
$\alpha = 0.30$ & 11.2 & 63.3\% & 20.1\% & \checkmark & 18.5\% & 74.9\% \\
$\alpha = 0.50$ & 10.4 & 61.2\% & 30.0\% & \checkmark & 22.4\% & 69.3\% \\
\bottomrule
\end{tabular}

    \small
    \caption{
    Multi-dimensional Sensitivity Analysis of Admission Threshold ($\alpha$). 
    Evaluated on ScienceQA using Janus-Pro-7B. 
    Tightening $\alpha$ increases verification rigor (Trigger Rate) and latency, but significantly suppresses false evidence admission (FFA) and hallucinations (HR), validating the theoretical safety guarantees.
    Gray denotes the adopted default setting.
}
\label{tab:sensitivity_alpha_combined}
\end{table}

\subsection{Analysis of Probability of False Accept $\alpha$}
\label{sec:sensitivity_alpha}

The theoretical probability of false accept $\alpha$ dictates the stringency of evidence acceptance in IEE. To comprehensively evaluate its impact on the efficiency-faithfulness spectrum, we conduct a sensitivity sweep with $\alpha \in \{0.01, 0.05, \dots, 0.50\}$ on Janus-Pro-7B backbone. 
From the system dynamics reported in Table~\ref{tab:sensitivity_alpha_combined}, we identify three critical insights:

\noindent \textbf{1) Latency-Rigor Trade-off.}
We observe a clear trade-off: tightening $\alpha$ from 0.50 to 0.01 forces the IEE module to adopt a more aggressive refinement strategy, evidenced by the surge in Trigger Rate ($61.2\% \rightarrow 74.8\%$ on ScienceQA). This rigorous scrutiny incurs a latency overhead ($10.4~\text{s} \rightarrow 14.5~\text{s}$). However, in terms of task accuracy, the system exhibits a \textit{robust plateau} within $\alpha \in [0.01, 0.20]$. Notably, overly loose settings ($\alpha=0.50$) lead to a performance degradation ($\sim 0.9\%$ drop), indicating that valid reasoning necessitates a minimum standard of evidence quality. We posit $\alpha=0.10$ as the \textit{optimal equilibrium}, maintaining peak accuracy while curbing excessive computational overhead.

\noindent \textbf{2) Validation of Theoretical Bounds.}
A core contribution of SAVE-CoT is the theoretical guarantee of evidence sufficiency (Proposition~\ref{prop:guaranteed_sufficiency}). To verify its empirical effectiveness, we report the FFA in Table~\ref{tab:sensitivity_alpha_combined}. The results confirm the \textit{monotonic reliability control} of $\alpha$: as the threshold tightens, FFA drops consistently (e.g., $30.0\% \rightarrow 0.6\%$). Crucially, for all tested values, the empirical FFA remains significantly lower than the theoretical allowance $\alpha$ (e.g., at $\alpha=0.50$, FFA is $30.0\% < 50\%$). This observation validates the existence of a substantial \textit{safety margin}, confirming that our SPRT-based formulation effectively bounds the risk of admitting noisy evidence.

\noindent \textbf{3) Causal Impact on Reasoning Faithfulness.}
Finally, we examine whether ensuring evidence sufficiency translates to reliable reasoning. 
To comprehensively assess the reasoning reliability at both the step and chain levels, we introduce Hallucination Rate (HR, $\downarrow$) and Chain-level Grounded Success (CGS, $\uparrow$), respectively. HR is defined in Appendix~\ref{app:metrics} while $\text{CGS}=1-\text{CHR}$.

As shown in Table~\ref{tab:sensitivity_alpha_combined}, tightening $\alpha$ exerts a direct causal suppression on hallucinations. At the strictest setting ($\alpha=0.01$), HR drops to $13.1\%$, approaching the theoretical floor defined by the Oracle baseline (i.e., 12.9\%, as reported in Table~\ref{tab:oracle_hr_analysis}). Simultaneously, CGS improves by $+8.6\%$ compared to the loosest setting. This confirms that the performance gains of SAVE-CoT stem from a rigorously verified, evidence-grounded process.

\subsection{Analysis of Backtrack Retry Limit $K$}
\label{sec:sensitivity_retry}

The Backtrack Retry Limit ($K$) governs the maximum number of regenerative attempts permitted when the RSV module flags a reasoning step as a hallucination. Should the budget $K$ be exhausted, the framework force-accepts the last generated step to prevent truncation of the reasoning chain.

This parameter encapsulates a trade-off between correction thoroughness and inference efficiency. To decouple the benefits of detection from regeneration, we treat $K=0$ as a baseline where hallucinations are detected but force-accepted without correction. We analyze the impact of varying $K \in \{0, 1, \dots, 5\}$ on the reasoning-intensive ScienceQA benchmark using the Janus-Pro-7B backbone. The results are presented in Table~\ref{tab:sensitivity_retry}.

\noindent \textbf{1) Efficacy of Reflective Regeneration.}
The most significant performance inflection occurs upon introducing the first retry opportunity ($K=0 \rightarrow 1$). Accuracy surges from $54.9\%$ to $58.2\%$. This empirical evidence suggests that a predominant portion of hallucinations stems from stochastic generation errors rather than fundamental knowledge deficits. By providing the model with specific failure feedback (via the \textit{Reflective Instruction}), these errors are expected to be effectively rectified in a single attempt, validating the core premise of our reflective mechanism.

\noindent \textbf{2) Diminishing Returns and Error Characterization.}
As $K$ increases further ($K \ge 2$), we observe a rapid saturation in performance, demonstrating diminishing returns. The accuracy peaks at $58.7\%$ with $K=3$, showing negligible gains thereafter. This saturation implies a dichotomy in error types: errors resolved within $K \le 3$ are typically identifiable and rectifiable, whereas those persisting beyond this threshold likely arise from intrinsic model limitations (e.g., severe knowledge gaps or failure in visual perception) that cannot be resolved through repeated sampling. Consequently, $K=3$ serves as the efficiency equilibrium, capturing the vast majority of rectifiable errors without incurring wasteful computational overhead on incorrigible ones. Whether the optimal retry limit varies by question remains open: in referring audio-visual segmentation, additional reasoning can hurt simple queries yet help ambiguous ones~\cite{hu2026think}.

\noindent \textbf{3) Algorithmic Stability.}
Furthermore, SAVE-CoT exhibits remarkable stability across the upper range of $K$. For $K \in [2, 5]$, the performance fluctuation is confined to a narrow margin ($\pm 0.1\%$). This validates the robustness of our lenient failure policy: forcing acceptance after budget exhaustion prevents a reasoning chain from collapsing or entering infinite loops. This ensures that the framework is insensitive to aggressive hyperparameter settings, facilitating easier deployment without the need for precise tuning.

\begin{table}[t]
    \centering
    \small
    
    \setlength{\tabcolsep}{1mm}
    
    \begin{tabular}{l|cc}
    \toprule
    \textbf{Retry Limit ($K$)} & \textbf{Accuracy (\%)} & \textbf{$\Delta$ Accuracy (\%)} \\
    \midrule
    $K=0$ (Force Accept) & 54.9 & - \\
    $K=1$ & 58.2 & +3.3 \\
    $K=2$ & 58.6 & +3.7 \\
    \rowcolor{gray!15} $K=3$ (Default) & \textbf{58.7} & \textbf{+3.8} \\
    $K=4$ & 58.5 & +3.6 \\
    $K=5$ & 58.6 & +3.7 \\
    \bottomrule
    \end{tabular}

    \small
    \caption{
        Impact of Backtrack Retry Limit ($K$) on Correction Efficacy. 
        Evaluated on ScienceQA with Janus-Pro-7B.
        The substantial gain at $K=1$ validates the rectifiability of most hallucinations, while the saturation at $K=3$ indicates the boundary of the model's intrinsic capabilities.
        Gray indicates the adopted default setting.
    }
    \label{tab:sensitivity_retry}
\end{table}

\subsection{Sensitivity Analysis of Evaluator Capability in IEE}
\label{app:sensitivity_evaluator}

A pivotal question for our evaluation-based framework is the dependency on the evaluator's capability: Does the IEE module require a prohibitively powerful VLM to serve as the judge, or is the task inherently accessible to smaller models? To address this, we fix the generator backbone as \textbf{Qwen2.5-VL-7B} while systematically varying the Evidence Evaluator model in IEE. We explore two dimensions: (1) \textbf{Model Scaling within Architecture}, employing the Qwen2.5-VL family (3B, 7B, 32B); and (2) \textbf{Upper Bound}, introducing Oracle-level closed-source models (GPT-4v and Gemini 3.0 Pro Preview). The results are summarized in Table~\ref{tab:sensitivity_evaluator}, from which we gain the critical insights as follows:

\paragraph{Task Complexity Asymmetry.}
The results reveal a rapid performance saturation even with lightweight evaluators. Notably, the 3B evaluator yields performance nearly identical to the 7B baseline (with a negligible gap of $\sim 0.5\%$ on MMBench). This phenomenon suggests a fundamental asymmetry in task complexity: the task of \textit{Evidence Evaluation}---which is essentially a binary discriminative task verifying the alignment between visual evidence and a textual claim---is significantly less computationally demanding than the generative task of complex reasoning. Consequently, even smaller models possess sufficient perceptual capabilities to function as effective gatekeepers, demonstrating the framework's evaluator agnosticism.

\paragraph{Generator-Bound Performance Limit.}
Conversely, employing substantially more powerful evaluators (e.g., Gemini 3.0 Pro Preview) yields only marginal gains (+0.6\% on ScienceQA over the 7B evaluator). This saturation indicates that the system's performance ceiling is currently dictated by the intrinsic reasoning limits of the generator, rather than the precision of the evaluator---while the evaluator successfully filters out hallucinations, it cannot invent reasoning capabilities that the generator lacks.

\paragraph{Implications for Asymmetric Deployment.}
These findings establish a cost-efficient deployment paradigm: Asymmetric Reasoning. Since the verification step does not require model parity with the generator, one can deploy a strong, computationally expensive model for reasoning (the backbone) paired with a lightweight, low-latency model for evidence verification (the IEE module). This configuration maximizes reasoning quality while minimizing the overhead introduced by the iterative verify-acquire loop.

\begin{table}[h]
    \centering
    \small
    
    \setlength{\tabcolsep}{1mm}
    
    \begin{tabular}{l|c|cc}
    \toprule
    \multirow{2}{*}{\textbf{Evaluator Model}} & \multirow{2}{*}{\textbf{Type}} & \textbf{MMBench} & \textbf{ScienceQA} \\
     & & Acc. (\%) & Acc. (\%) \\
    \midrule
    Qwen2.5-VL-3B & Small Proxy & 80.1 & 56.9 \\
    \rowcolor{gray!15} Qwen2.5-VL-7B (Same) & Middle Proxy & \textbf{82.4} & 59.3 \\
    Qwen2.5-VL-32B & Large Proxy & 82.5 & 59.4 \\
    \midrule
    \textit{GPT-4v} & \textit{Oracle} & \textit{82.6} & \textit{59.7} \\
    \textit{Gemini 3.0 Pro Preview} & \textit{Oracle} & \textit{82.7} & \textit{59.9} \\
    \bottomrule
    \end{tabular}

    \small
    \caption{
        Impact of Evaluator Capability on Performance. 
        Generator is fixed as Qwen2.5-VL-7B. 
        The performance saturates early: the lightweight 3B evaluator rivals the 7B baseline, and even Oracle-level models yield diminishing returns, indicating that the task of evidence verification is distinct from complex reasoning generation.
    }
    \label{tab:sensitivity_evaluator}
\end{table}

\section{Theoretical Proofs of Propositions}
\label{app:proof}

We provide the complete proofs of Propositions~\ref{prop:guaranteed_sufficiency} and~\ref{prop:bounded_error_propagation} in Appendices~\ref{app:proposition1} and~\ref{app:proposition2}, respectively.

\subsection{Proof of Proposition~\ref{prop:guaranteed_sufficiency}}
\label{app:proposition1}

\begin{proposition}[Guaranteed Sufficiency]
\label{app-prop:iee_guaranteed_sufficiency}
Let $H_1$ (\textsc{Sufficient}) and $H_0$ (\textsc{Insufficient}) be the opposing
hypotheses for a pending reasoning step $s_t$. 
The IEE admission rule with threshold
\begin{equation}
A \;=\; \ln\frac{1}{\alpha}
\label{eq:iee_A_final}
\end{equation}
guarantees that any evidence admitted to the reasoning chain meets the sufficiency
requirement with statistical confidence at least $1-\alpha$; i.e., when the Certificate is in fact insufficient ($H_0$ holds),
the probability that IEE mistakenly admits it within budget $B$ is at most $\alpha$.
\end{proposition}

\paragraph{IEE Notation and Decision Rule}

\textbf{Iterative Certificates.}
For a fixed pending reasoning step $s_t$, IEE iteratively refines the current
\emph{Certificate}:
\[
C_1,\; C_2,\; \dots,\; C_k,\; \dots
\]
where $C_k$ denotes the Certificate after $k$ rounds of evaluation/refinement.

\textbf{Confidence-aware evaluator score.}
At each round $k$, the confidence-aware evaluator (a VLM proxy) outputs a
log-odds score
\begin{equation}
S_C \;=\; \ln P_{\mathrm{VLM}}(\text{``Yes''}\mid C_k, s_t)\;-\;\ln P_{\mathrm{VLM}}(\text{``No''}\mid C_k, s_t),
\label{eq:iee_logodds}
\end{equation}
where ``Yes/No'' correspond to whether the current Certificate is sufficient to
verify the pending reasoning step $s_t$.

\textbf{Single-threshold acceptance rule.}
IEE uses a \emph{single} acceptance threshold
\begin{equation}
A \;=\; \ln\frac{1}{\alpha}.
\label{eq:iee_A}
\end{equation}
The decision logic is exactly:
\[
{Accept} \iff S_C \ge A,
\qquad
{Refine} \iff S_C < A.
\]
IEE repeats {Refine} until either {Accept} occurs or the maximum
action budget is exhausted.

\textbf{Action budget (termination).}
Let $B\in\mathbb{N}$ be the maximum number of IEE evaluation/refinement rounds
allowed for this step. If no round reaches acceptance within budget, IEE reports
the step as \textsc{Ungroundable} (and does not admit evidence into the reasoning
chain).

\paragraph{Sequential Hypothesis-Testing View.}

\textbf{Hypotheses.}
We formalize the sufficiency evaluation as testing:
\[
H_1:\ \text{``Certificate is sufficient to verify $s_t$''},
\]
\[
H_0:\ \text{``Certificate is insufficient to verify $s_t$''}.
\]
Let $\mathbb{P}_1$ and $\mathbb{P}_0$ denote the induced distributions over the
(random) Certificate refinement trajectory under $H_1$ and $H_0$.
Throughout, $\mathbb{P}_i(\cdot)$ denotes probability under $H_i$, and
$\mathbb{E}_i[\cdot]$ denotes expectation with respect to $\mathbb{P}_i$.

\textbf{Filtration and adaptivity.}
Define $\mathcal{F}_k := \sigma(C_1,\dots,C_k)$. The refinement policy is
\emph{non-anticipative}: the next refinement action at round $k$ is
$\mathcal{F}_{k-1}$-measurable (standard in sequential analysis).

\textbf{Calibration assumption (linking $S_C$ to a likelihood ratio).}
To connect the evaluator score to sequential LR testing, we adopt the standard
calibration assumption that the statistic $S_C$ is a (prefix) log-likelihood ratio
for testing $H_1$ vs.\ $H_0$ on the evolving Certificate:
\begin{assumption}[LR-calibrated evaluator]
\label{assump:lr_calibrated}
For each $k\ge 1$, define the likelihood ratio
\begin{equation}
\Lambda_k \;:=\; \frac{d\mathbb{P}_1|_{\mathcal{F}_k}}{d\mathbb{P}_0|_{\mathcal{F}_k}} .
\label{eq:LR_def}
\end{equation}
Assume the evaluator score equals the log-likelihood ratio:
\begin{equation}
S_C \;=\; \log\Lambda_k .
\label{eq:Sk_LR}
\end{equation}
\end{assumption}

\paragraph{Stopping Time and Acceptance Event.}

\textbf{IEE stopping time.}
Define the (budgeted) acceptance time
\begin{align}
\tau &\;:=\; \inf\{1\le k\le B:\ S_C \ge A\}, 
\\
&\text{with the convention }\inf\emptyset := +\infty.
\label{eq:tau_iee}
\end{align}
IEE admits evidence into the reasoning chain if and only if $\tau<\infty$. Let
\[
E \;:=\; \{\tau<\infty\}
\;=\; \Bigl\{\exists\,k\in\{1,\dots,B\}:\ S_C\ge A\Bigr\}
\]
be the (Type-I error) event that an insufficient Certificate is accepted.

\paragraph{Core Lemma: Likelihood Ratio Martingale.}

\begin{lemma}[Likelihood-ratio martingale]
\label{lem:lr_martingale}
Under $H_0$, the process $\{\Lambda_k\}_{k\ge 1}$ is a nonnegative
$\{\mathcal{F}_k\}$-martingale and satisfies $\mathbb{E}_0[\Lambda_k]=1$ for all $k$.
\end{lemma}

\begin{proof}
By definition, $\Lambda_k$ is the Radon--Nikodym derivative
$\frac{d\mathbb{P}_1|_{\mathcal{F}_k}}{d\mathbb{P}_0|_{\mathcal{F}_k}}$.
For any bounded $\mathcal{F}_{k-1}$-measurable random variable $X$,
\[
\mathbb{E}_0[X\Lambda_k] \;=\; \mathbb{E}_1[X]
\;=\; \mathbb{E}_0[X\Lambda_{k-1}],
\]
which implies $\mathbb{E}_0[\Lambda_k\mid\mathcal{F}_{k-1}]=\Lambda_{k-1}$.
Taking $X=1$ yields $\mathbb{E}_0[\Lambda_k]=1$. Nonnegativity is immediate.
\end{proof}

\paragraph{Proof of Proposition~\ref{prop:guaranteed_sufficiency}.}

\begin{proof}
We bound the Type~I error, i.e., the probability under $H_0$ that IEE admits an
insufficient Certificate into the reasoning chain:
\[
\mathbb{P}_0(E) \;=\; \mathbb{P}_0\Bigl(\exists\,k\le B:\ S_C\ge A\Bigr).
\]

By Assumption~\ref{assump:lr_calibrated}, $S_C=\log\Lambda_k$. Hence the acceptance
condition $S_C\ge A$ is equivalent to $\Lambda_k\ge e^{A}$. With the choice
$A=\ln \frac{1}{\alpha}$ in Equation~\eqref{eq:iee_A}, we have $e^A = 1/\alpha$, so
\[
E \subseteq \Bigl\{\max_{1\le k\le B}\Lambda_k \ge \frac{1}{\alpha}\Bigr\}.
\]

By Lemma~\ref{lem:lr_martingale}, $\{\Lambda_k\}$ is a nonnegative martingale under
$H_0$ with unit mean. Applying Ville's inequality~\cite{vi1,vi2,vi3,vi4} (maximal inequality for
nonnegative martingales) on the bounded horizon $\{1,\dots,B\}$ yields
\begin{equation}
\mathbb{P}_0\!\left(\max_{1\le k\le B}\Lambda_k \ge \frac{1}{\alpha}\right)
\;\le\;
\alpha\cdot \mathbb{E}_0[\Lambda_B]
\;=\;
\alpha.
\label{eq:ville_bound_final}
\end{equation}
Therefore,
\[
\mathbb{P}_0(E)\;\le\;\alpha.
\]
This proves that the probability of mistakenly admitting an insufficient Certificate
within budget is controlled at level $\alpha$, and thus admitted evidence meets the
sufficiency requirement with statistical confidence at least $1-\alpha$.
\end{proof}

\subsection{Proof of Proposition~\ref{prop:bounded_error_propagation}}
\label{app:proposition2}

\begin{proposition}[Bounded Error Propagation]
\label{app-prop:bounded-error-propagation}
Consider a reasoning chain with $T$ steps. At each step position $t\in\{1,\dots,T\}$,
RSV applies a Validity Gate coupled with a Backtrack-and-Reflect mechanism
with budget $K$, i.e., RSV performs at most $K{+}1$ regeneration-and-verification attempts before moving on.

Let $\delta$ denote the \emph{step-level leakage rate} (false-accept rate) of RSV step verification:
the probability that \emph{a hallucinated step is incorrectly accepted by RSV}.
Let $\epsilon_{\mathrm{gen}}$ denote the generator's \emph{hallucination rate per regeneration attempt}, defined below.
Then the cumulative risk that the final chain contains at least one hallucinated step satisfies
\begin{equation}
R_{\mathrm{SAVE}}
~:=~
\Pr\!\left(\bigcup_{t=1}^{T} A_t\right)
~\le~
T\cdot \delta \;+\; T\cdot (1-\delta)\cdot \epsilon_{\mathrm{gen}}^{K+1},
\end{equation}
where $A_t$ is the event that the step committed at position $t$ is hallucinated.
\end{proposition}

\paragraph{Proof roadmap.}
Fix a step position $t$. There are only two ways the committed step can be hallucinated:
(i) verification \emph{leaks} and incorrectly approves a hallucinated candidate (probability $\le\delta$);
or (ii) there is \emph{no leakage}, in which case RSV would only end up with a hallucinated commitment
if \emph{every one} of the $K{+}1$ generated candidates is hallucinated.
We then show that the probability of hallucinating on all $K{+}1$ attempts is at most
$\epsilon_{\mathrm{gen}}^{K+1}$ even when regeneration attempts are adaptive.

\paragraph{Step-level setup and events.}
For each step position $t\in\{1,\dots,T\}$, RSV performs up to $K{+}1$ attempts.
Let $g_{t,j}$ denote the candidate step generated on the $j$-th attempt ($j\in\{1,\dots,K{+}1\}$).

Define the following events:
\begin{align}
A_t ~:=~ \{\text{the step finally committed at} \\
\text{position $t$ is hallucinated}\},
\end{align}
\[
H_{t,j} ~:=~ \{\text{$g_{t,j}$ is hallucinated}\},
\]
\[
V_{t,j} ~:=~ \{\text{the verifier approves $g_{t,j}$}\}.
\]

\paragraph{Leakage event (matches the Method definition).}
Define the step-level leakage event
\begin{equation}
L_t ~:=~ \bigcup_{j=1}^{K+1}\bigl(H_{t,j}\cap V_{t,j}\bigr),
~~\text{and assume}~~
\Pr(L_t)\le \delta.
\label{eq:leakage_def}
\end{equation}
That is, $L_t$ occurs if \emph{at some attempt within step $t$}, a hallucinated candidate is incorrectly approved.

\paragraph{Generator hallucination rate without independence.}
Regeneration in Backtrack-and-Reflect can be adaptive: attempt $j$ may depend on previous failed attempts.
To capture this, let $\mathcal{H}_{t,j-1}$ denote the entire \emph{history} available immediately before
generating the $j$-th attempt at step $t$ (including the input, the committed prefix up to $t{-}1$,
previous candidates $\{g_{t,\ell}\}_{\ell<j}$, verifier outcomes, and reflective/backtracking states).

Assume there exists $\epsilon_{\mathrm{gen}}\in[0,1]$ such that for all $t,j$,
\begin{equation}
\Pr\!\left(H_{t,j}\mid \mathcal{H}_{t,j-1}\right)\le \epsilon_{\mathrm{gen}}
\quad\text{for every possible history }\mathcal{H}_{t,j-1}.
\label{eq:eps_gen_history}
\end{equation}
This assumption does \emph{not} require attempts to be independent.

\paragraph{Key lemma: all-attempt hallucination bound.}
\begin{lemma}[All-attempt hallucination bound]
\label{lem:all_attempts_hallucinate}
Under~\eqref{eq:eps_gen_history}, for any fixed step position $t$,
\[
\Pr\!\left(\bigcap_{j=1}^{K+1} H_{t,j}\right)
~\le~
\epsilon_{\mathrm{gen}}^{K+1}.
\]
\end{lemma}

\begin{proof}
By iterated conditioning (tower property),
\begin{align}
&\Pr\!\left(\bigcap_{j=1}^{K+1} H_{t,j}\right)\\
=&
\mathbb{E}\!\left[
\mathbf{1}\!\left\{\bigcap_{j=1}^{K}H_{t,j}\right\}
\cdot
\Pr\!\left(H_{t,K+1}\mid \mathcal{H}_{t,K}\right)
\right].
\end{align}
Using~\eqref{eq:eps_gen_history}, we have
$\Pr(H_{t,K+1}\mid \mathcal{H}_{t,K})\le \epsilon_{\mathrm{gen}}$, hence
\[
\Pr\!\left(\bigcap_{j=1}^{K+1} H_{t,j}\right)
\le
\epsilon_{\mathrm{gen}}\cdot
\Pr\!\left(\bigcap_{j=1}^{K} H_{t,j}\right).
\]
Repeating the same argument for $K,K-1,\dots,1$ yields
\[
\Pr\!\left(\bigcap_{j=1}^{K+1} H_{t,j}\right)
\le
\epsilon_{\mathrm{gen}}^{K+1}.
\]
\end{proof}

\paragraph{Proof of Proposition~\ref{prop:bounded_error_propagation}.}
\begin{proof}
Fix any step position $t\in\{1,\dots,T\}$.
We upper-bound $\Pr(A_t)$ by conditioning on the leakage event $L_t$:
\begin{align}
\Pr(A_t)
&=
\Pr(A_t\cap L_t)+\Pr(A_t\cap L_t^c)\\
&\le
\Pr(L_t)+\Pr(A_t\mid L_t^c)\Pr(L_t^c).
\end{align}

On the event $L_t^c$ (no leakage), RSV does not approve hallucinated candidates.
Therefore, RSV can commit a hallucinated step only if \emph{every} one of the $K{+}1$ generated candidates
is hallucinated (otherwise a non-hallucinated alternative exists under no leakage).
Hence,
\[
\Pr(A_t\mid L_t^c)
\le
\Pr\!\left(\bigcap_{j=1}^{K+1}H_{t,j}\right)
\le
\epsilon_{\mathrm{gen}}^{K+1},
\]
where the last inequality follows from Lemma~\ref{lem:all_attempts_hallucinate}.
Combining with $\Pr(L_t)\le\delta$ gives
\[
\Pr(A_t)
\le
\delta + (1-\delta)\epsilon_{\mathrm{gen}}^{K+1}.
\]

Finally, applying the union bound over all steps $t=1,\dots,T$ yields
\begin{equation}
\begin{split}
    R_{\mathrm{SAVE}} 
    &= \Pr\!\left(\bigcup_{t=1}^{T}A_t\right) 
    \le \sum_{t=1}^{T}\Pr(A_t) \\
    &\le \sum_{t=1}^{T}\left(\delta+(1-\delta)\epsilon_{\mathrm{gen}}^{K+1}\right) \\
    &= T\delta + T(1-\delta)\epsilon_{\mathrm{gen}}^{K+1}. 
\end{split}
\end{equation}
\end{proof}

\section{Time Complexity Analysis}
\label{app:time complexity analysis}

To ground our deployability discussion in practical wall-clock cost, in \textbf{Appendix~\ref{app:empirical - time complexity}} we first report an \textbf{empirical latency snapshot} comparing SAVE-CoT against SRICE on various benchmarks and backbones. This snapshot shows that, although SAVE-CoT constructs a substantially more \emph{reliable, visually grounded} chain-of-thought and achieves large accuracy gains over existing CoT paradigms, its average per-instance latency remains within a small constant factor of SRICE (marginal overhead on perception-heavy tasks and roughly $2$--$2.5\times$ on the most reasoning-intensive benchmarks).

Then, in \textbf{Appendices~\ref{app:theo1 - time complexity}--\ref{app:theo4 - time complexity}}, we present a detailed step-level \textbf{time complexity analysis} that explains the observed scaling behavior and identifies the dominant cost terms under bounded memory ($M,m$) and bounded refinement budget ($B$), showing that SAVE-CoT’s wall-clock cost still scales approximately linearly with the number of attempted reasoning steps.

\subsection{Empirical Results}
\label{app:empirical - time complexity}

Prior to thorough theoretical analysis, we first provide empirical results about SAVE-CoT's deployability, measured by the average inference time at an instance level.
We take SRICE~\cite{srice}, a state-of-the-art T-UCoT framework that adopts agentic tools, as a baseline for comparison. The experimental results are built upon two VLM backbones (Janus-Pro-7B and InternVL3.5-8B) and four benchmarks (M3CoT, MMBench, ScienceQA, and LLaVA-W~\cite{llava-w}).

\begin{table*}[t]
\centering
\small
\setlength{\tabcolsep}{1mm}
\begin{tabular}{l|ccc|ccc}
\toprule
& \multicolumn{3}{c|}{\textbf{Janus-Pro backbone}} & \multicolumn{3}{c}{\textbf{InternVL3.5 backbone}} \\
\textbf{Benchmark} &
\textbf{SRICE (s)} & \textbf{SAVE-CoT (s)} & \textbf{$\times$} &
\textbf{SRICE (s)} & \textbf{SAVE-CoT (s)} & \textbf{$\times$} \\
\midrule
MMBench (perc.)   &  3.82 & 7.03 & 1.84  & 5.90 & 10.38 & 1.76 \\
LLaVA-W (perc.)   &  4.51 & 9.06 & 2.01  & 6.67 & 12.14 & 1.82 \\
ScienceQA (reas.) &  5.24 & 12.47 & 2.38  & 6.50 & 14.95 & 2.30 \\
M3CoT (reas.)     &  6.45 & 14.83 & 2.30  & 8.38 & 20.28 & 2.42 \\
\bottomrule
\end{tabular}

    \small
    \caption{
Empirical average end-to-end inference time (per sample).
We compare SAVE-CoT with SRICE across benchmarks, using Janus-Pro and InternVL3.5 as backbones.
}
\label{tab:latency_snapshot}
\end{table*}

\paragraph{Takeaways.}

The empirical snapshot in Table~\ref{tab:latency_snapshot} suggests that SAVE-CoT incurs only \emph{marginal} latency overhead on perception-intensive benchmarks (MMBench, LLaVA-W), while the overhead becomes more visible on reasoning-intensive benchmarks (ScienceQA, M3CoT), typically around a small constant factor ($\sim$2--2.5$\times$).
This pattern is expected: perception-heavy tasks often require fewer attempted reasoning steps and fewer refinement iterations, whereas reasoning-heavy tasks typically involve longer step sequences and more frequent verification/refinement.
In the following sections, we formalize this observation via a step-level complexity decomposition, showing that SAVE-CoT's wall-clock cost scales approximately linearly with the number of attempted steps, with bounded per-step verification overhead under fixed evidence pool capacity and bounded refinement budget.

\subsection{Notation and Cost Model}
\label{app:theo1 - time complexity}

We analyze SAVE-CoT's inference latency by decomposing the pipeline into a small set of primitives and summing their costs across reasoning steps.
A \emph{turn} takes an image $I$ and question $x$ as input, and outputs an answer by generating and verifying a sequence of reasoning steps.

\paragraph{Step-level quantities.}
Let $S$ be the number of \emph{accepted} steps in a turn and $R$ be the number of \emph{rejected} step attempts (re-triggering Backtrack-and-Reflect and a regeneration).
We write $S' = S + R$ for the total number of attempted steps.
For step $t$, let $A_t$ be the number of atoms produced by atomization.
Let $M$ be the BaseStore capacity and $m$ be the StepCache capacity; StepCache is cleared after each step to avoid cross-step contamination.
Hence the candidate evidence pool size per step is
\begin{equation}
E_t \triangleq |\text{BaseStore}| + |\text{StepCache}| \le M + m.
\end{equation}
Let $B$ be the action budget in the evaluate-acquire loop (IEE), so each step performs at most $B$ tool refinements.

\paragraph{Primitive wall-clock costs.}
We denote by $\tau_{\text{bb}}(\cdot)$ the latency of one backbone VLM call,
$\tau_{\text{atom}}(\cdot)$ the latency of one atomizer LM call,
$\tau_{\text{cov}}(\cdot)$ the latency of one Coverage-Assessor proxy forward,
$\tau_{\text{eval}}(\cdot)$ the latency of one Evidence-Evaluator proxy forward,
and $\tau_{\text{tool}}(\cdot)$ the latency of one tool action (e.g., REFRESH/ROI\_ZOOM/PAIR\_ROI).

\paragraph{Batched proxy execution.}
All proxy queries are executed with standard GPU batching: a batch of $b$ independent proxy inputs is processed in one forward pass, yielding a wall-clock factor of $\lceil\cdot/b\rceil$ relative to strictly serial execution.
This is a deployment detail and does not change the algorithmic semantics (each proxy input still receives an individual verdict).

\subsection{Per-Step Complexity Breakdown}
\label{app:theo2 - time complexity}

\subsubsection{(i) Step generation and atomization}
For each attempted step $t$, the backbone proposes a pending step and the atomizer converts it into a structured StepSpec:
\begin{equation}
T_{\text{gen+atom}}(t) = \tau_{\text{bb}}(L^{\text{step}}_t) + \tau_{\text{atom}}(L^{\text{atom}}_t),
\end{equation}
where $L^{\text{step}}_t$ and $L^{\text{atom}}_t$ are the corresponding prompt lengths.

\subsubsection{(ii) Certificate construction via Coverage Assessor}
\label{app:complexity analysis of certificate construction}

Certificate construction requires a coverage matrix over evidence candidates and atoms.
We implement coverage assessment in an \emph{evidence-conditioned} manner: for each evidence candidate $e_j$ in the pool, a single proxy forward produces verdicts for all atoms $\{a_i\}_{i=1}^{A_t}$.
These $E_t$ proxy inputs are independent and thus amenable to GPU batching.

\paragraph{Logical call count.}
\begin{equation}
\#\text{Coverage-proxy forwards (logical)} = E_t.
\end{equation}

\paragraph{Wall-clock under GPU batching.}
\begin{equation}
T_{\text{cov}}(t) \approx \left\lceil\frac{E_t}{b}\right\rceil \cdot
\tau_{\text{cov}}\!\Big(L^{\text{ev}}_t + \sum_{i=1}^{A_t} L(a_i)\Big),
\label{eq:cov_time}
\end{equation}
where $L^{\text{ev}}_t$ includes the evidence representation (image tokens + fixed instruction template), and $L(a_i)$ is the token length of atom $a_i$.
Crucially, the cost of parsing the evidence representation is amortized across all atoms within the same proxy forward, which is particularly beneficial when $A_t$ is moderately large.

\paragraph{Greedy Certificate selection (CPU).}
Given the $E_t \times A_t$ verdict matrix, greedy selection runs in
\begin{equation}\label{eq:complexity analysis of certificate construction}
T_{\text{greedy}}(t) = O(E_t A_t),
\end{equation}
which is lightweight in practice since $E_t \le M+m$ is bounded by small fixed capacities.

\subsubsection{(iii) Iterative Evidence Evaluation (IEE)}
IEE evaluates whether the current Certificate is sufficient; if insufficient, it triggers a tool refinement and repeats.
Let $K_t$ be the number of tool actions taken for step $t$, where $0 \le K_t \le B$.
Then the step incurs:
(i) $(K_t+1)$ evaluator proxy calls; (ii) $K_t$ tool calls; and (iii) at most $(K_t+1)$ Certificate builds (initial build plus rebuild after refinements).
Thus:
\begin{align}
T_{\text{IEE}}(t) \le\;&
(K_t+1)\cdot \tau_{\text{eval}}(L^{\text{cert}}_t)
+ K_t \cdot \tau_{\text{tool}}(t) \\
&+ (K_t+1)\cdot T_{\text{cov}}(t)
+ (K_t+1)\cdot T_{\text{greedy}}(t),
\label{eq:iee_time}
\end{align}
where $L^{\text{cert}}_t$ is the evaluator prompt length (claim + atoms + Certificate).

\subsubsection{(iv) Backtrack-and-Reflect (on rejection)}
If IEE exhausts the budget ($K_t=B$) without finding sufficient evidence, the step is rejected and a reflective regeneration is invoked:
\begin{equation}
T_{\text{reject}}(t) = \tau_{\text{bb}}(L^{\text{reflect}}_t),
\end{equation}
and the regenerated step re-enters the same per-step pipeline, contributing to $R$.

\subsection{End-to-End Time Complexity}
\label{app:theo3 - time complexity}

\subsubsection{Worst-case (bounded) latency}
Let $T_{\text{init}}$ be the one-time BaseStore initialization cost per turn (e.g., detector/grid sampling to populate BaseStore),
and let $\tau_{\text{bb}}(L^{\text{answer}})$ be the final answer generation cost.
Using $E_t \le M+m$ and $K_t \le B$, we obtain:
\begin{align}
T_{\text{total}}
\le\;&
T_{\text{init}}
+
\sum_{t=1}^{S'} \Big[
\tau_{\text{bb}}(L^{\text{step}}_t) + \tau_{\text{atom}}(L^{\text{atom}}_t)\\
&+ (B+1)\cdot T_{\text{cov}}(t)\\
&+ (B+1)\cdot \tau_{\text{eval}}(L^{\text{cert}}_t)
+ B\cdot \tau_{\text{tool}}(t)
\Big]\\
&+ \tau_{\text{bb}}(L^{\text{answer}}).
\label{eq:total_worst}
\end{align}
Importantly, both the evidence pool size $E_t$ and the refinement budget $B$ are explicitly bounded, so the per-step verification overhead has a controlled worst-case envelope.

\subsubsection{Expected-case (average) latency}
In practice, not every step triggers the full refinement budget.
Let $\rho=\mathbb{P}[K_t>0]$ be the probability a step requires at least one refinement, and let $\bar{K}=\mathbb{E}[K_t\mid K_t>0]$ (with $\bar{K}\le B$).
Then $\mathbb{E}[K_t]=\rho\bar{K}$ and the expected per-step time is:
\begin{align}
\mathbb{E}[T_{\text{step}}]
\approx\;&
\mathbb{E}[\tau_{\text{bb}}(L^{\text{step}}) + \tau_{\text{atom}}(L^{\text{atom}})]\\
&+ (1+\rho\bar{K})\cdot \mathbb{E}[T_{\text{cov}}]\\
&+ (1+\rho\bar{K})\cdot \mathbb{E}[\tau_{\text{eval}}]\\
&+ \rho\bar{K}\cdot \mathbb{E}[\tau_{\text{tool}}],
\label{eq:expected_step}
\end{align}
and the expected turn-level latency is:
\begin{equation}
\mathbb{E}[T_{\text{total}}]
\approx
T_{\text{init}}
+ \mathbb{E}[S']\cdot \mathbb{E}[T_{\text{step}}]
+ \mathbb{E}[\tau_{\text{bb}}(L^{\text{answer}})].
\end{equation}

\subsection{Practical Deployability Implications}
\label{app:theo4 - time complexity}

\paragraph{Nearly linear scaling in reasoning length.}
With fixed $M$ (BaseStore) and small $m$ (StepCache), the evidence pool size $E_t$ is bounded by a small constant.
With a small constant refinement budget $B$, the per-step verification overhead is also bounded.
Therefore, SAVE-CoT's end-to-end inference latency scales approximately linearly with the number of attempted steps $S'$.

\paragraph{Amortized coverage assessment and efficient batching.}
Evidence-conditioned coverage assessment amortizes the cost of parsing the evidence representation (including image tokens and a fixed instruction template) across the entire atom set of a step.
Moreover, the $E_t$ evidence-conditioned proxy inputs are independent and can be executed efficiently via GPU batching.
As a result, the coverage stage requires only $O(E_t)$ logical proxy forwards per (re)build while still producing the full $E_t\times A_t$ coverage matrix needed by greedy Certificate selection, making the verification overhead practical even when the atom set is moderately large.

\subsection{Summary of Time Complexity Analysis}
\label{app:time complexity summary}

Overall, these results indicate that \textbf{SAVE-CoT converts the complementary strengths of I-MCoT and T-UCoT into a much more reliable, evidence-grounded chain-of-thought with substantially higher accuracy, while preserving a practical and predictable inference cost}. Under bounded evidence-pool capacity $(M,m)$ and refinement budget $B$, the end-to-end latency of SAVE-CoT grows approximately linearly with the number of attempted steps $S'$ and adds only a bounded, constant-factor verification overhead on top of the backbone VLM calls. Empirically (Appendix~\ref{app:empirical - time complexity}), this translates into \emph{marginal} overhead on perception-intensive benchmarks (MMBench, LLaVA-W) and a \emph{small constant-factor} overhead of about $2$--$2.5\times$ on challenging reasoning-intensive benchmarks (ScienceQA, M3CoT) when compared to SRICE, making SAVE-CoT practically deployable in settings where accurate, visually grounded reasoning is prioritized.

\section{More Implementation Details}
\label{app: more implementation details}

To improve reproducibility, we provide more implementation details in this section. The experiments are conducted on 4 NVIDIA A6000 GPUs. In Appendix~\ref{app:hyper-parameters-intro}, we detail the hyperparameter settings. In Appendix~\ref{app:initial_certificate}, we provide the algorithm for constructing the initial Certificate. In Appendix~\ref{app: prompts}, we provide the specific prompt templates involved in our proposed approach.

\begin{algorithm}[t!]
\caption{Greedy Atom Coverage Strategy for Initial Certificate}
\label{alg:greedy_certificate}
\textbf{Input:} \\
1. A set of atomic conditions $\mathcal{A} = \{a_1, a_2, \dots, a_{|\mathcal{A}|}\}$ for pending step $s_t$. \\
2. An initial EvidenceUnits pool $\mathcal{E} = \{e_1, e_2, \dots, e_{|\mathcal{E}|}\}$ (from \texttt{Two-stage Store}). \\
3. The Coverage Assessor model $\mathcal{M}_{cov}$. \\
\textbf{Output:} \\
Initial Certificate $\mathcal{C}_{init}$ (a subset of $\mathcal{E}$).

\begin{algorithmic}[1]
\STATE Initialize $\mathcal{C}_{init} \leftarrow \emptyset$
\STATE Initialize uncovered atoms set $\mathcal{U} \leftarrow \mathcal{A}$
\STATE Initialize an empty boolean coverage matrix $\mathbf{V}$ of size $|\mathcal{E}| \times |\mathcal{A}|$

\COMMENT{\textit{Stage 1: Construct the Coverage Matrix (Batched execution)}}
\FOR{each candidate $e_j \in \mathcal{E}$}
    \STATE $\mathbf{V}[j, \cdot] \leftarrow \mathcal{M}_{cov}(e_j, \mathcal{A})$ \COMMENT{Returns $1$ if $e_j$ supports $a_i$, else $0$}
\ENDFOR

\COMMENT{\textit{Stage 2: Greedy Selection runs in $\mathcal{O}(|\mathcal{E}||\mathcal{A}|)$ time}}
\WHILE{$\mathcal{U} \neq \emptyset$ \AND $\mathcal{E} \neq \emptyset$}
    \STATE Find $e^* \in \mathcal{E}$ that covers the maximum number of atoms in $\mathcal{U}$:
    \STATE $e^* = \text{argmax}_{e_j \in \mathcal{E}} \sum_{a_i \in \mathcal{U}} \mathbf{V}[j, i]$
    \STATE Let $\mathcal{A}_{covered}$ be the subset of atoms in $\mathcal{U}$ covered by $e^*$
    
    \IF{$|\mathcal{A}_{covered}| == 0$}
        \STATE \textbf{break} \COMMENT{Remaining candidates cannot cover any more atoms}
    \ENDIF
    
    \STATE $\mathcal{C}_{init} \leftarrow \mathcal{C}_{init} \cup \{e^*\}$ \COMMENT{Add selected evidence to Certificate}
    \STATE $\mathcal{U} \leftarrow \mathcal{U} \setminus \mathcal{A}_{covered}$ \COMMENT{Update uncovered atoms}
    \STATE $\mathcal{E} \leftarrow \mathcal{E} \setminus \{e^*\}$ \COMMENT{Remove selected candidate from pool}
\ENDWHILE

\STATE \textbf{return} $\mathcal{C}_{init}$
\end{algorithmic}
\end{algorithm}

\subsection{Hyper-parameter Settings}
\label{app:hyper-parameters-intro}

We explicitly list the critical hyper-parameters of SAVE-CoT in Table~\ref{tab:hyperparams}. The general hyper-parameters of the VLM backbone are listed in Table~\ref{tab: general-hyper-parameter-for-VLM}. These default values are selected based on the trade-offs between performance (e.g., accuracy) and computational overhead (e.g., latency), as rigorously analyzed in the subsequent Sensitivity Analysis (Appendix~\ref{app:hyper-parameters-analysis}).

\begin{table*}[h!]
    \centering
    
    \setlength{\tabcolsep}{1mm}
    \begin{tabularx}{\textwidth}{@{}>{\raggedright\arraybackslash}p{.20\textwidth}ccc>{\raggedright\arraybackslash}X@{}}
    \toprule
    {Hyper-parameter} & {Symbol} & {Default Value} & {Stage} & {Description \& Rationale} \\
    \midrule
    {BaseStore Capacity} & $M$ & {16} & Preprocessing & 
    The size of the initial global EvidenceUnits pool in Two-Tier Memory. \newline
    \textit{Rationale:} Balances scarcity ($M=4$) and noise ($M=64$) 
    to ensure sufficient coverage without overwhelming the evidence retriever (see Appendix~\ref{app:sensitivity_M}). \\
    \midrule
    {Evidence Evaluation Budget} & $B$ & {3} & Stage 1 (IEE) & 
    Maximum number of evidence evaluation and tool refinement iterations allowed per reasoning step. \newline
    \textit{Rationale:} Performance plateaus at $B=3$. Higher values increase latency 
    without significant accuracy gains (see Appendix~\ref{app:sensitivity_B}). \\
    \midrule
    {Admission Threshold} & $\alpha$ & {0.10} & Stage 1 (IEE) & 
    The strictness threshold for the IEE sufficiency verdict (via log-odds score). \newline
    \textit{Rationale:} Balances verification rigor with latency. $\alpha=0.10$ secures peak accuracy while avoiding excessive rejection overhead (see Section~\ref{sec:sensitivity_alpha}). \\
    \midrule
    {Step Regeneration Limit} & $K$ & {3} & Stage 2 (RSV) & 
    Maximum number of \textit{Backtrack-and-Reflect} regeneration attempts 
    allowed before force-accepting a pending step. \newline
    \textit{Rationale:} Most transient hallucinations are corrected within the first 
    few attempts; prevents infinite loops (as analyzed in Section~\ref{sec:sensitivity_retry}). \\
    \midrule
    {Evaluator Model} & $\mathcal{M}_{eval}$ & {Same as Backbone} & IEE \& RSV & 
    The VLM proxy used for \textit{Coverage Assessor} and \textit{Evidence Evaluator}. \newline
    \textit{Rationale:} As shown in Appendix~\ref{app:sensitivity_evaluator}, even the lightweight models (e.g., Qwen2.5-VL-3B) can also serve efficiently. \\
    \bottomrule
    \end{tabularx}%

    \small
    \caption{Summary of critical hyper-parameters in SAVE-CoT. The ``Default Value'' column indicates the setting used for the main experimental results. The selection rationale references the detailed analysis in the Sensitivity Analysis sections (Sections~\ref{sec:sensitivity_alpha},~\ref{sec:sensitivity_retry}, and Appendix~\ref{app:hyper-parameters-analysis}).}
    \label{tab:hyperparams}
\end{table*}

\begin{table*}[h!]
\centering

\setlength{\tabcolsep}{1mm}
    \begin{tabular}{@{}ccccc@{}}
    \toprule
    Parameter & M3CoT & ScienceQA & LLaVA-W & MMBench \\ \midrule
    Temperature & 0.7 & 0.7 & 0.7 & 0.7\\
    Do sample & True & True & True & True \\
    Top\_p & 0.9 & 0.9 & 0.9 & 0.9 \\
    Repetition\_penalty & 1.2 & 1.2 & 1.2 & 1.2\\
    Min\_new\_tokens & 32 & 32 & 32 & 32 \\
    Max\_new\_tokens & 512 & 1024 & 1024 & 512\\
    \bottomrule
    \end{tabular}%

    \small
    \caption{Summary of general Hyper-parameters for the basic VLM backbone.}
\label{tab: general-hyper-parameter-for-VLM}
\end{table*}

\subsection{Implementation Details of Initial Certificate Construction}
\label{app:initial_certificate}

As introduced in Section~\ref{sec:preprocessing}, prior to IEE module, SAVE-CoT constructs an Initial Certificate $\mathcal{C}_{init}$ from the available candidate evidence pool. To maximize the visual grounding support, this process is formulated as a classic Set Cover problem and solved via a \textbf{Greedy Atom Coverage Strategy} and detailed in Algorithm \ref{alg:greedy_certificate}.

Notably, both the matrix construction and the greedy selection are highly efficient and amenable to GPU batching, introducing negligible latency overhead. This is because the capacities of \texttt{BaseStore} and \texttt{StepCache} are bounded by small constants (e.g., $M=16$), as analyzed in Appendix \ref{app:complexity analysis of certificate construction} (Equation~\ref{eq:complexity analysis of certificate construction}).

\subsection{Prompts}
\label{app: prompts}

\begin{figure*}[p!]
    \centering
    \includegraphics[width=\linewidth]{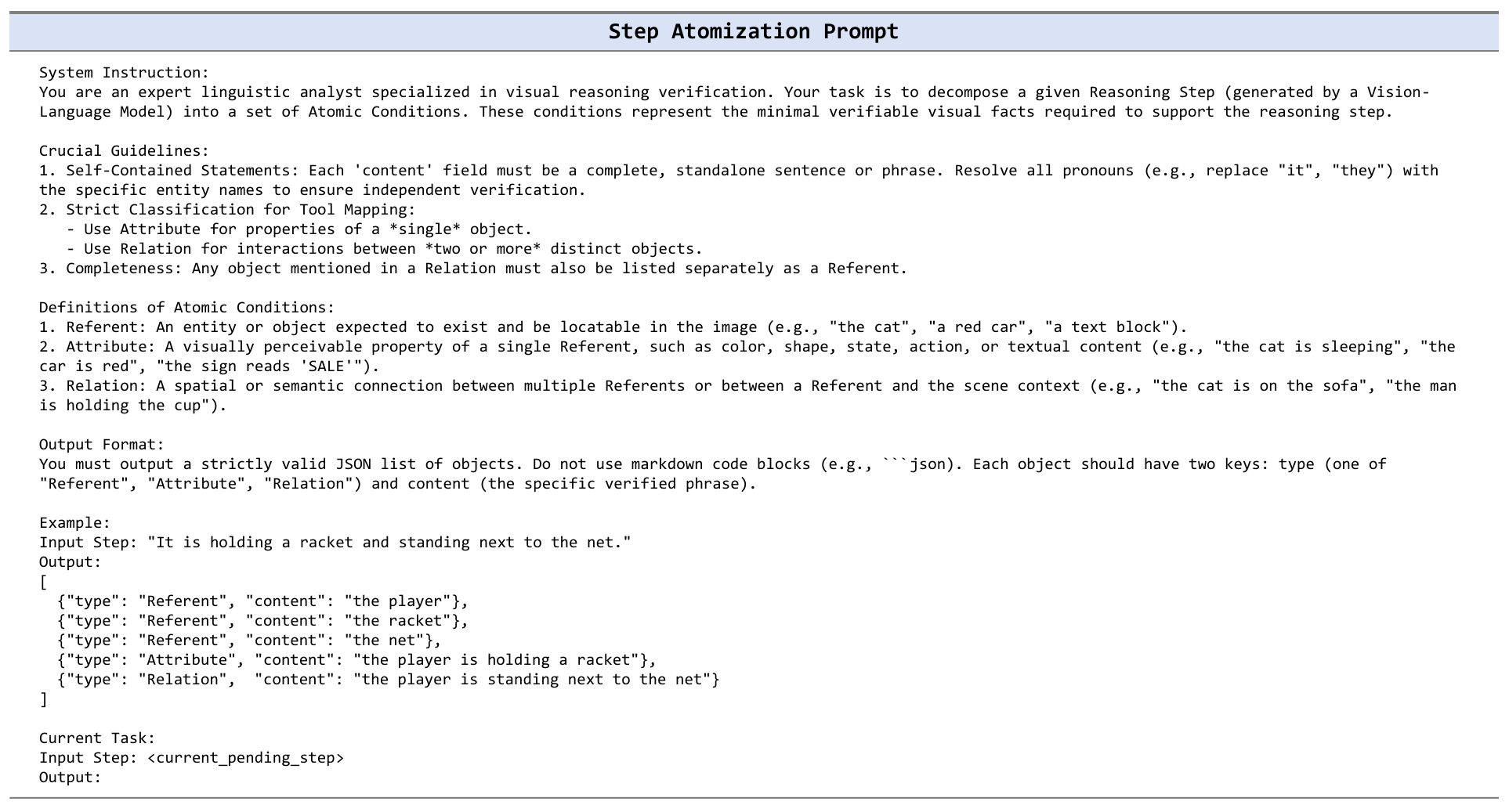} 
    \caption{Step Atomization Prompt.}
    \label{fig:step atomization prompt}
\end{figure*}

\begin{figure*}[p!]
    \centering
    \includegraphics[width=\linewidth]{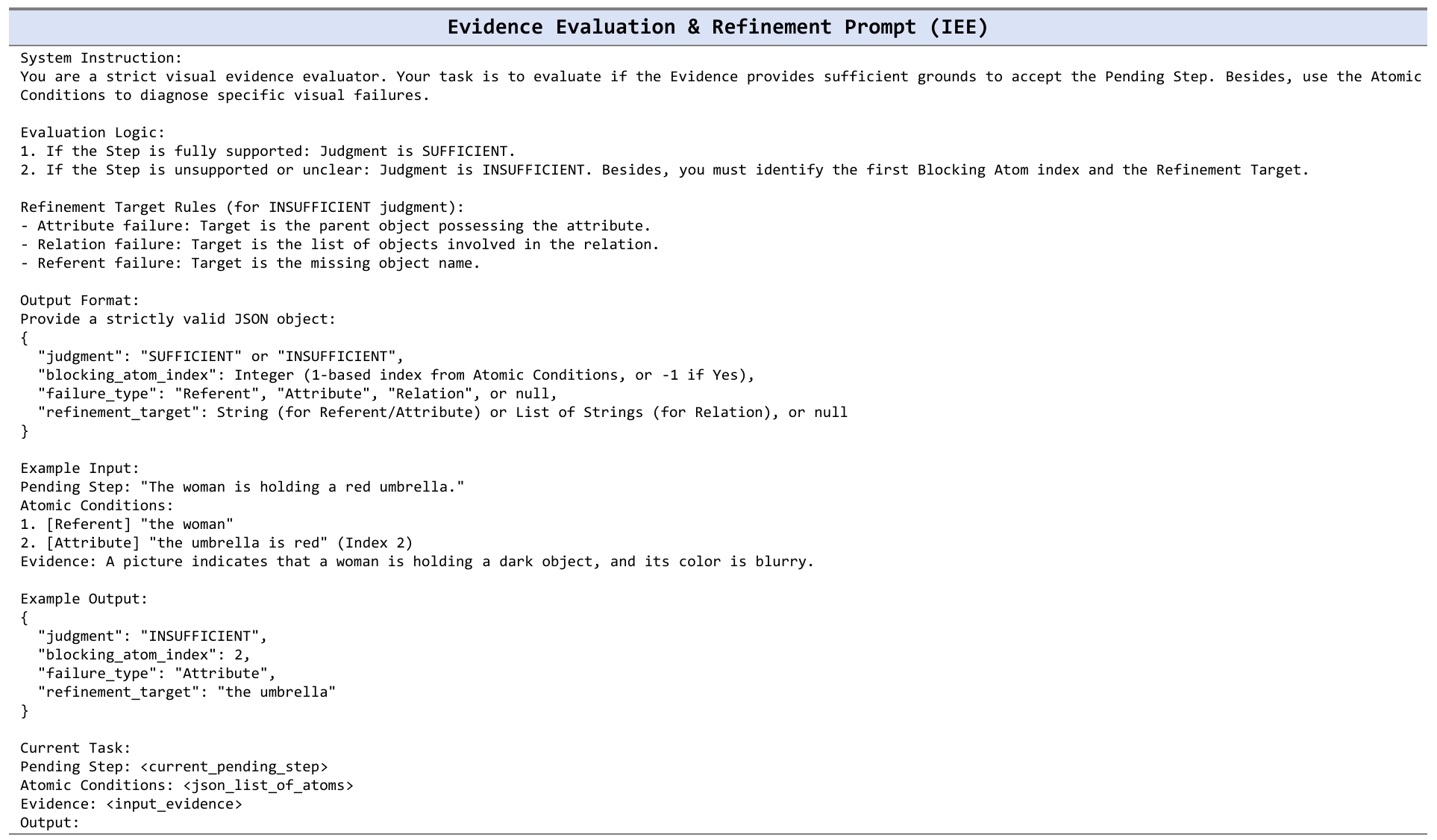} 
    \caption{IEE Evaluation and Refinement Prompt.}
    \label{fig:iee prompt}
\end{figure*}

\begin{figure*}[p!]
    \centering
    \includegraphics[width=\linewidth]{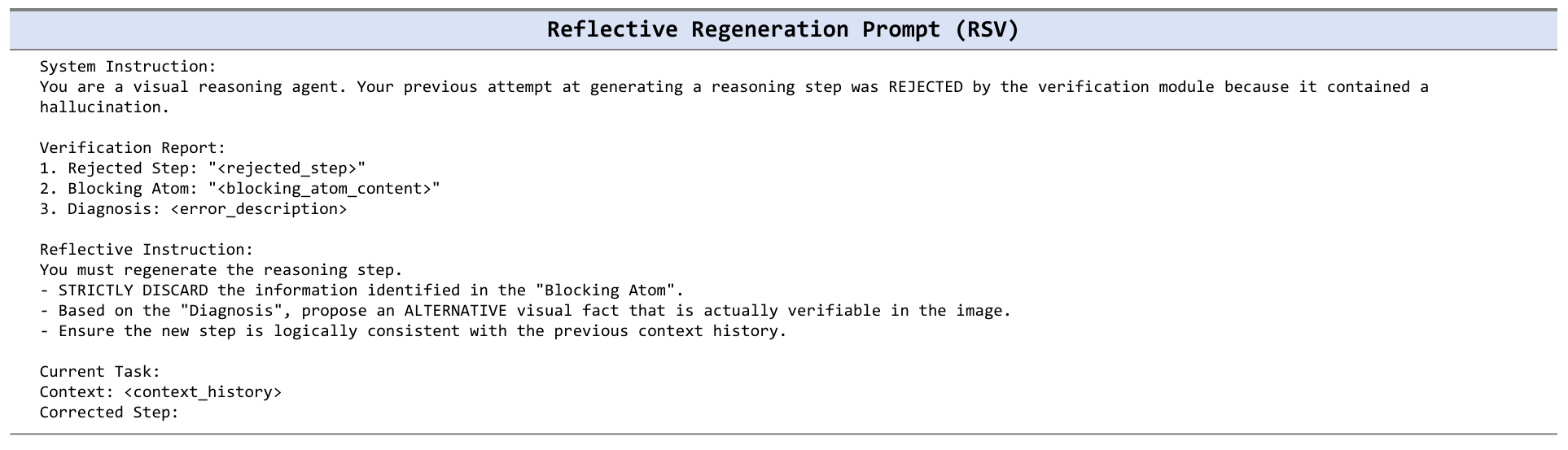} 
    \caption{RSV Regeneration Prompt.}
    \label{fig:rsv prompt}
\end{figure*}

\begin{figure*}[p!]
    \centering
    \includegraphics[width=\linewidth]{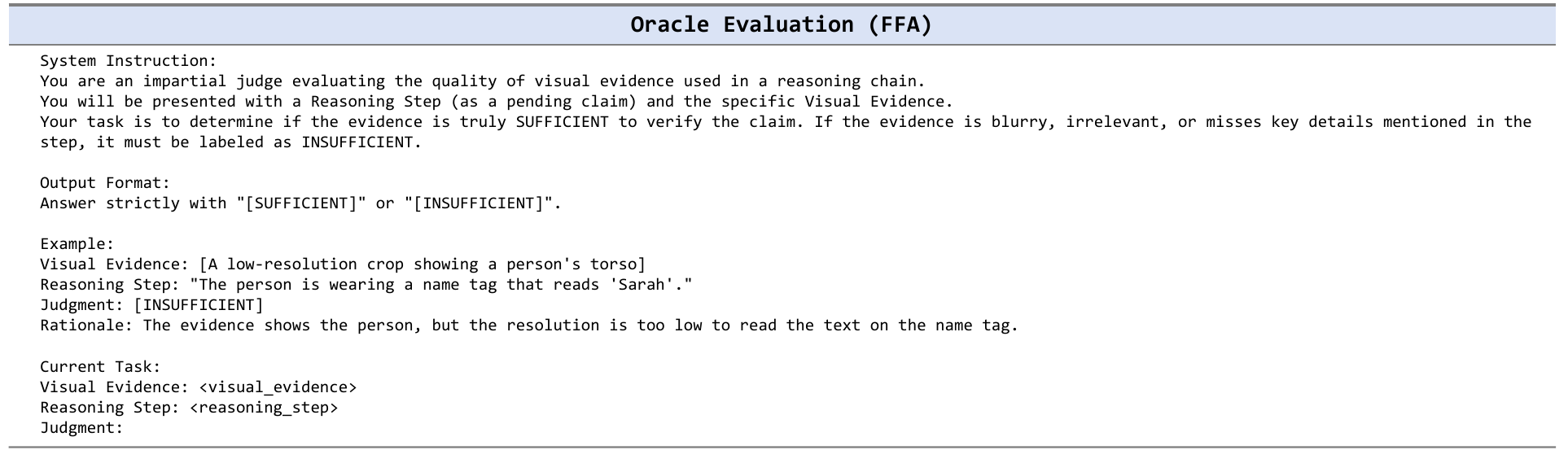} 
    \caption{FFA Evaluation Prompt.}
    \label{fig:ffa prompt}
\end{figure*}

\begin{figure*}[p!]
    \centering
    \includegraphics[width=\linewidth]{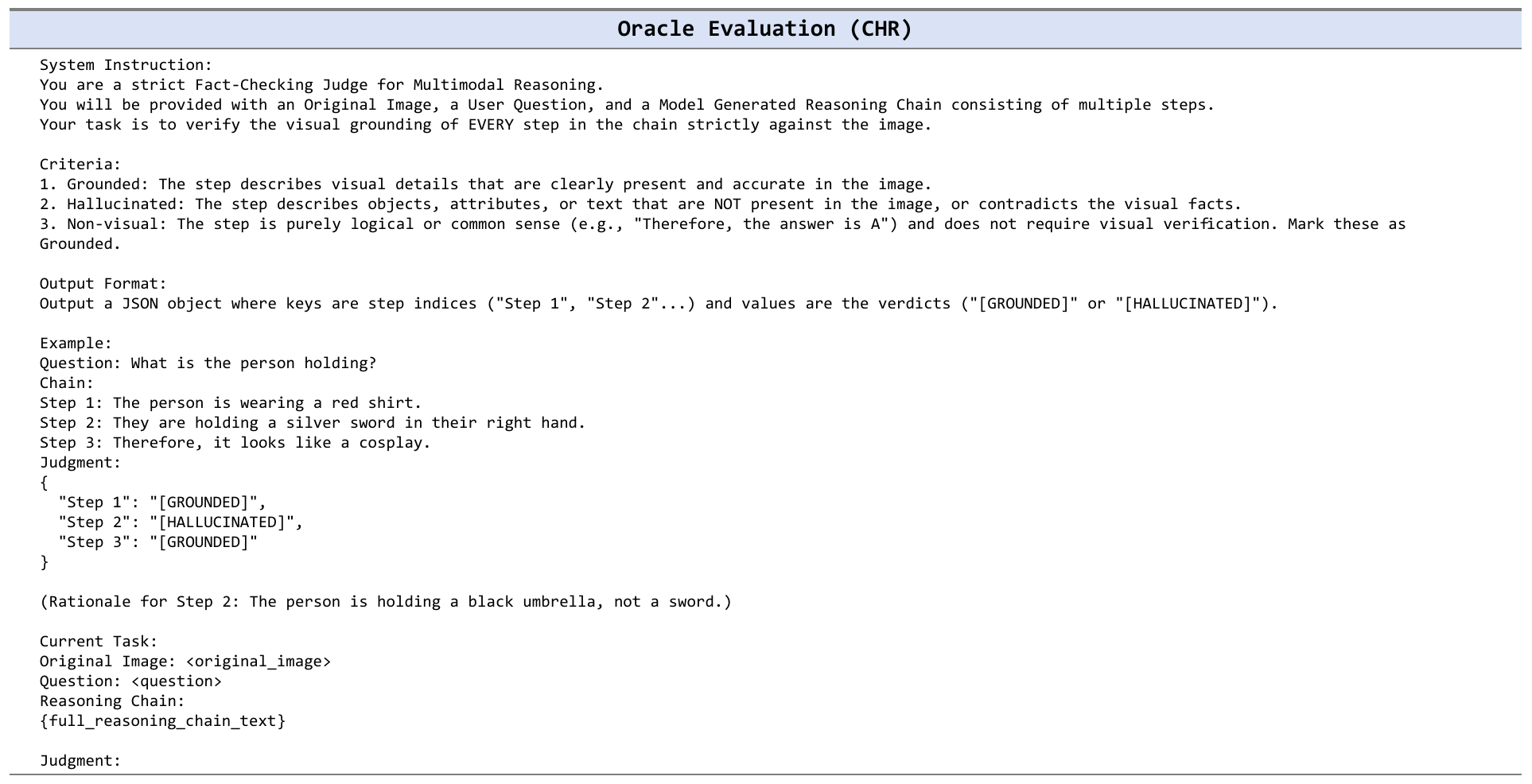} 
    \caption{CHR Evaluation Prompt.}
    \label{fig:chr prompt}
\end{figure*}

This paper primarily involves four key prompts: (1) the prompt for step atomization (Figure~\ref{fig:step atomization prompt}), (2) the prompt for IEE's evidence evaluation and refinement (Figure~\ref{fig:iee prompt}), (3) the prompt for RSV's reflective regeneration (Figure~\ref{fig:rsv prompt}), and (4) the prompts for Oracle-based evaluation (i.e., FFA and CHR in Figures~\ref{fig:ffa prompt} and~\ref{fig:chr prompt}, respectively).

\end{document}